\documentclass{article}

\usepackage[main, final]{neurips_2026}

\usepackage[utf8]{inputenc} 
\usepackage[T1]{fontenc}    
\usepackage{hyperref}       
\hypersetup{
  pdftitle={Scalable Supervised Optimal Transport of Gaussian Mixture Models},
  pdfauthor={Damin Kühn, Michael T. Schaub}
}
\usepackage{url}            
\usepackage{booktabs}       
\usepackage{amsfonts}       
\usepackage{nicefrac}       
\usepackage{microtype}      
\usepackage{xcolor}         

\usepackage{graphicx}       
\usepackage{caption}        
\usepackage[caption=false]{subfig}
\newenvironment{subtable}[1]{\begin{minipage}{#1}}{\end{minipage}}
\usepackage{wrapfig}

\usepackage{mathtools}
\usepackage{amsmath,amssymb,amsthm}
\usepackage{bm}
\usepackage{bbm}
\usepackage{array}
\usepackage{diagbox}
\usepackage{multirow}
\usepackage{float}
\usepackage{placeins}
\usepackage{chngcntr}
\usepackage[capitalize,noabbrev]{cleveref}
\newcommand{\appref}[1]{Appendix~\ref{#1}}

\usepackage{./notations}

\theoremstyle{plain}
\newtheorem{theorem}{Theorem}[section]

\theoremstyle{definition}

\theoremstyle{remark}
\newtheorem{remark}[theorem]{Remark}

\usepackage{thmtools}
\usepackage{thm-restate}

\newcommand{\TheoremBoundedGradients}{%
\begin{restatable}[Bounded gradients]{theorem}{thmBoundedGradients}
\label{th:bounded_gradients}
Let $\mathcal{X}_i,\mathcal{Y}_j$ be Gaussian components.
For any $\epsilon > 0$, consider the regularized \GBW{} metric
obtained by replacing each latent covariance $\bA\bSigma\bA^\top$ by
$\bA\bSigma\bA^\top + \epsilon \mathbf{I}_d$.
Then the map
\[
\bA \mapsto W^2(\mathcal{X}_i,\mathcal{Y}_j;\bA)
\]
is continuously differentiable. In particular, on every bounded set
$\{\bA : \|\bA\|_F \le R\}$ its gradient is uniformly bounded, and hence the
map is Lipschitz continuous there.
\end{restatable}
}

\newcommand{\TheoremRotationInvariance}{%
\begin{restatable}[Rotation invariance]{theorem}{thmRotationInvariance}
\label{th:rota_inv}
The \GBW{} metric is invariant to orthogonal transformations $\bQ$ of the latent space: $W^2(\mathcal{X}_i, \mathcal{Y}_j; \bQ\bA) = W^2(\mathcal{X}_i, \mathcal{Y}_j; \bA)$. Consequently, the Wasserstein-type distance $MW_2^2$ between GMMs induced by this ground metric inherits this invariance: $MW_2^2(\mathcal{X}, \mathcal{Y}; \bQ\bA) = MW_2^2(\mathcal{X}, \mathcal{Y}; \bA)$.
\end{restatable}
}

\newcommand{\TheoremDiagonalApproxErrorMI}{%
\begin{restatable}[Diagonal approximation error bound]{theorem}{thmDiagonalApproxErrorMI}
\label{th:diag_mi_bounds} Given two Gaussians $\mathcal{X}_i,\mathcal{X}_j$, the approximation error $\Delta$ of the Generalized Diagonal Bures-Wasserstein metric under the push-forward of the linear map $\mathbf{A}$ is bounded by:
\[
\Delta_{ij}(\mathbf{A}) := | W^2(\mathcal{X}_i, \mathcal{X}_j; \mathbf{A}) - \Wdiag^2(\mathcal{X}_i, \mathcal{X}_j; \mathbf{A}) | 
\;\le\;
C \; \|\mathbf{A}\|_{\text{F}}^2 \; \left(
\sqrt{\mathrm{MI}(\mathbf{A}_\#\mathcal{X}_i)} + \sqrt{\mathrm{MI}(\mathbf{A}_\#\mathcal{X}_j)}
\right)
\]
where the constant $C = 4\sqrt{2} \max\{\mathrm{tr}(\bSigma_i), \mathrm{tr}(\bSigma_j)\}$ depends only on the scale of the covariances of the source distributions $\mathcal{X}_i, \mathcal{X}_j$, and $\mathrm{MI}$ denotes the Mutual Information.
\end{restatable}
}

\usepackage[disable,textsize=tiny]{todonotes} 

\newcommand{\com}[1]{{\color{blue}{#1}}}
\renewcommand{\com}[1]{} 

\title{Scalable Supervised Optimal Transport of Gaussian Mixture Models}

\author{%
  Damin Kühn \\
  RWTH Aachen University \\
  \texttt{kuehn@cs.rwth-aachen.de} \\
  \And
  Michael T. Schaub \\
  RWTH Aachen University \\
}

\begin{document}

\maketitle

\begin{abstract}
Optimal Transport (OT) distances between probability distributions depend critically on the ground metric, which defines the cost of moving mass between observations.
In high-dimensional settings, fixed ground metrics like the Euclidean distance can make OT distances reflect task-irrelevant variation rather than low-dimensional class structure, limiting OT in tasks such as classification and clustering.
Supervised OT addresses this by learning a parameterized ground metric such that the induced OT distance reflects class structure.
However, existing approaches for point clouds scale quadratically to cubically with the number of observations.
We propose a scalable supervised OT framework for Gaussian Mixture Models (GMMs) that lifts ground metric learning from observations to mixture components, replacing large point-cloud OT problems with smaller component-level problems whose transport costs admit closed forms.
We define a learnable Wasserstein-type distance between GMMs whose ground metric is the Generalized Bures-Wasserstein (GBW) distance between Gaussian components, parameterized as a projection of the components into a low-dimensional latent space.
For additional scalability, we introduce a diagonal approximation of the GBW metric that reduces the cost of comparing component covariances from cubic to linear in the latent dimension.
We bound the resulting approximation error by the latent mutual information and the Frobenius norm of the learned map. Regularizing both terms controls this error, and the mutual information term reduces the rotational ambiguity of the latent axes, which supports interpretability.
Across synthetic and scRNA-seq benchmarks, our method with the diagonal approximation significantly improves classification and clustering over fixed-metric GMM-based OT and performs competitively with point-cloud baselines at substantially lower OT computation time.
\end{abstract}

\section{Introduction}
Optimal Transport (OT) is a natural way to compare probability distributions, with applications across computational biology \citep{schiebinger2019optimal,joodaki2024detection}, computer vision \citep{bonneel2023survey}, and language processing \citep{sato2022re}.
The OT distance depends critically on the ground metric, i.e., the cost of moving mass between individual points. 
In high-dimensional data, fixed metrics such as the Euclidean distance can perform poorly because they weight all dimensions equally and cannot separate low-dimensional signal from high-dimensional noise.
Supervised learning of task-specific metrics can address this \citep{flamary2018wasserstein, cuturi2014ground}, but current approaches scale poorly to large point clouds.

\begin{figure*}[b]
  \centering
  \captionsetup{position=top}
  \setlength{\tabcolsep}{1pt}
  \begin{tabular}{@{}cccc@{}}
    \subfloat[GMMs with class labels]{\includegraphics[trim=0.0cm 0.cm -0cm 0.0cm, clip, width=0.23\linewidth]{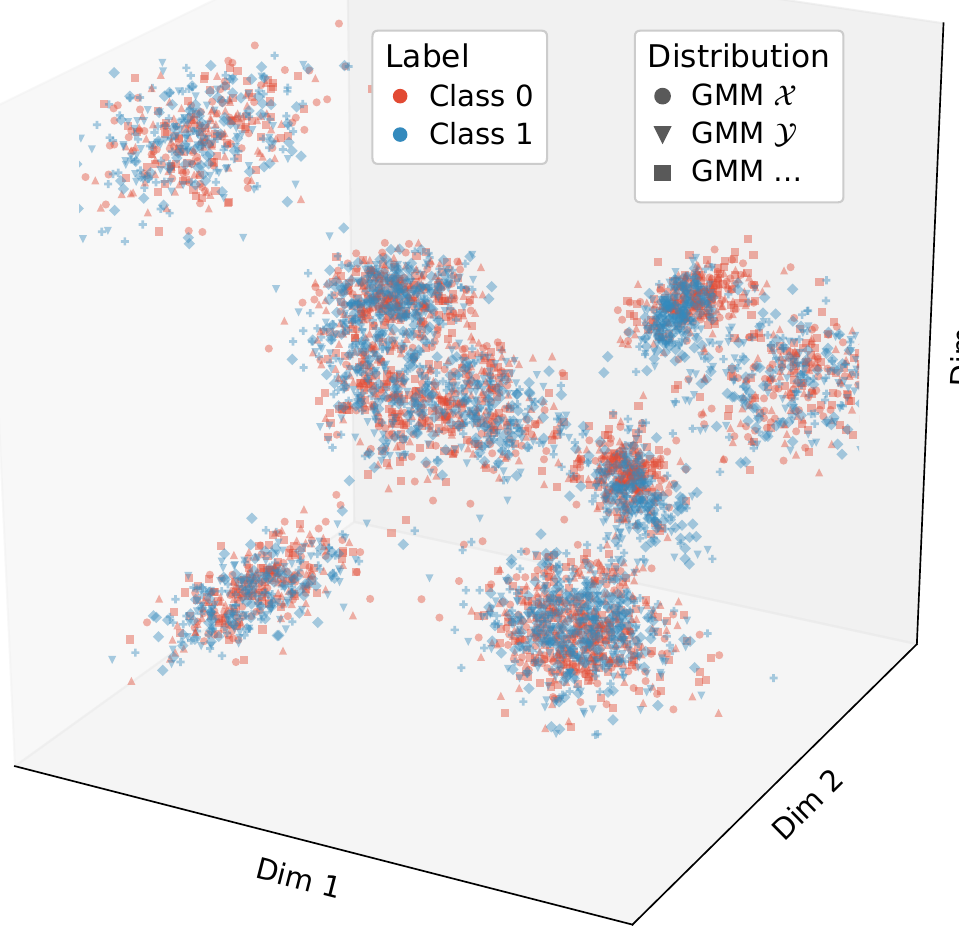} \label{fig:mixed_a}} &
    \subfloat[Low-dimensional Signal]{\includegraphics[trim=0.0cm 0.0cm -0cm 0.0cm, clip, width=0.23\linewidth]{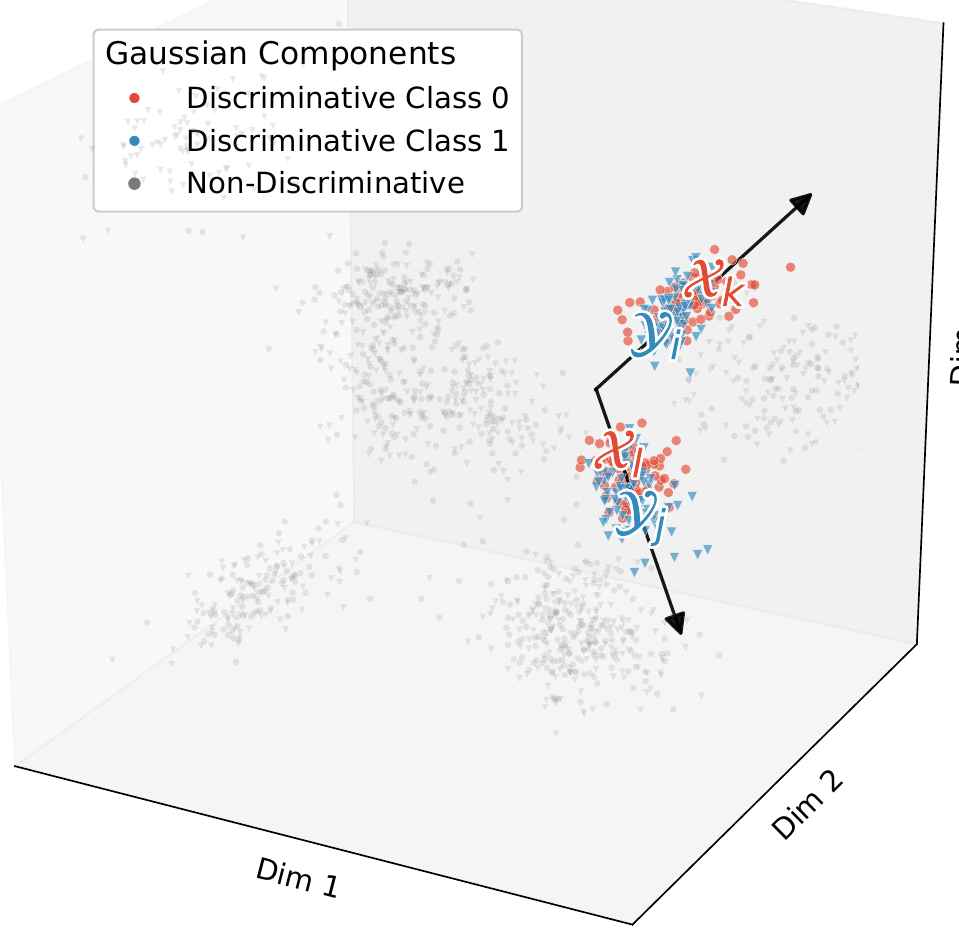} \label{fig:mixed_b}} &
    \subfloat[Learned Latent Space]{\includegraphics[width=0.24\linewidth]{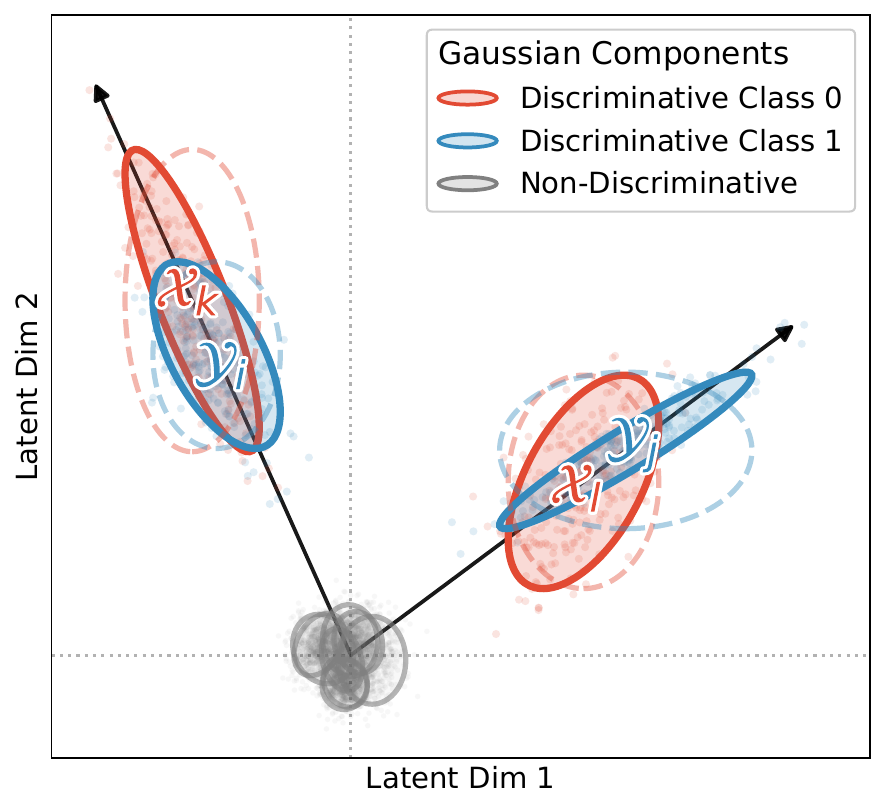} \label{fig:latent_c}} &
    \subfloat[Mutual Information Reg.]{\includegraphics[width=0.24\linewidth]{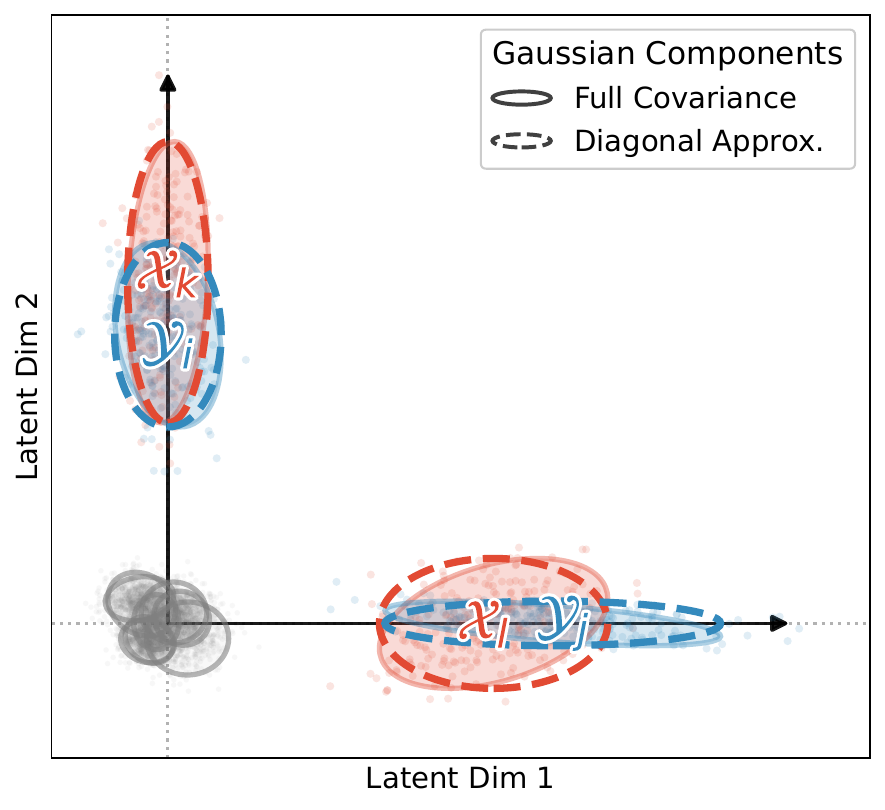} \label{fig:latent_d}}
  \end{tabular}
  \caption{(a) Distributions in high-dimensional space where the low-dimensional class structure (b) is obscured by noise.    Supervised OT of GMMs learns a projection into a (c) latent space where the Wasserstein distances capture class relations. (d) Mutual Information regularization promotes independence of latent variables within Gaussian components, enabling an efficient diagonal approximation.}
  \label{fig:overview}
\end{figure*}

We solve these issues by approximating the distributions under consideration via Gaussian Mixture Models (GMMs). GMMs are a parametric representation that can capture interpretable subpopulations, such as cell types in genomics \citep{yu2021scgmai}.
Our method proposes to learn the ground metric between mixture components instead of individual points.
This improves scalability in two ways: the size of the OT problem depends on the number of mixture components rather than the number of points, and the transport cost between two Gaussian components has a closed form.
Prior work on OT between GMMs \citep{chen2018optimal,delon2020wasserstein} uses the unsupervised Bures-Wasserstein distance between components. 
This inherits the same metric-selection problem as point-cloud approaches.
We address this by adapting the \GBW{} distance \citep{han2023learning} into a learnable ground metric between mixture components. Originally proposed as a Riemannian metric on SPD matrices, we leverage that the \GBW{} distance extends Mahalanobis metric learning from points to Gaussian distributions. Where the Mahalanobis distance is a Euclidean distance after a linear transformation, the \GBW{} distance is the Bures-Wasserstein distance after a linear transformation of Gaussian distributions (see \autoref{fig:overview}). Our supervised OT framework between GMMs uses class labels to learn such transformations of the Gaussian components that capture task-relevant structure and reduce noise under a Bures-Wasserstein ground metric.  

For scalability, we further introduce the Generalized Diagonal Bures-Wasserstein approximation of the \GBW{} distance. This reduces computational cost from $\mathcal{O}(d^3)$ to $\mathcal{O}(d)$ per component pair. We prove that the approximation error is controlled by two terms: the norm of the learned map and the latent mutual information. This motivates a principled regularization strategy, which both tightens the approximation error bound and partially resolves rotational ambiguity. We evaluate the full framework on classification, clustering, and embedding tasks across synthetic and single-cell RNA-seq datasets.

\textbf{Main contributions:}
(1)~We adopt the \GBW{} distance \citep{han2023learning} as a learnable supervised ground metric between Gaussian components, extending Mahalanobis metric learning from points to Gaussian distributions. Prior OT between GMMs uses a fixed Bures-Wasserstein ground metric \citep{chen2018optimal,delon2020wasserstein}, and existing ground metric learning methods operate on point clouds \citep{cuturi2014ground,pmlr-v258-kuhn25a}. We prove the regularity properties needed for gradient-based training and show that the resulting distance between GMMs is rotation-invariant.
(2)~We introduce a diagonal approximation that scales linearly in the latent dimension and prove that its error is bounded by the latent mutual information and the Frobenius norm of the learned map. Regularizing these two terms controls the approximation error, and the mutual-information term reduces the rotational ambiguity of the latent axes, which supports their interpretation.
(3)~Our method with the diagonal approximation significantly improves classification and clustering over fixed-metric GMM-based OT and performs competitively with point-cloud baselines at substantially lower OT distance computation time.\footnote{Code to reproduce all results is available at \url{https://github.com/DaminK/Supervised-OT-between-GMMs}.}

\section{Background}
\textbf{Notation.}
We denote vectors $\bx$ and matrices $\bA$ in bold, and probability distributions $\mathcal{X}$ as calligraphic. Metrics between vectors $\bx,\by$ are denoted by lowercase $d(\bx,\by)$; metrics between distributions $\mathcal{X},\mathcal{Y}$ by uppercase $D(\mathcal{X},\mathcal{Y})$.

\textbf{Optimal Transport (OT)}
For two distributions $\mathcal{X},\mathcal{Y}$, the Wasserstein-2 distance is defined as:
\begin{equation}
    \label{def:W2}
    W_2^2(\mathcal{X},\mathcal{Y}) = \inf_{\pi} \int\nolimits d(\bx,\by)^2 \, d\pi(\bx,\by)
    \quad
  \text{where} \; d(\bx,\by) = ||\bx - \by||
\end{equation}
Intuitively, the \emph{transport plan} $\pi(\bx,\by)$ specifies how much mass is moved from point $\bx$ to $\by$, and the \emph{ground metric} $d(\bx,\by)$ specifies the cost of moving it. The Wasserstein distance is the minimal total cost of transporting $\mathcal{X}$ to $\mathcal{Y}$.

\textbf{OT between Gaussians}
For multivariate normal distributions $\mathcal{X}_i \! \sim \! \Gauss{\bmu_i}{\bSigma_i}$, $\mathcal{Y}_j \! \sim \! \Gauss{\bmu_j}{\bSigma_j}$ with mean $\bmu_i,\bmu_j,$ and covariance matrices $\bSigma_i,\bSigma_j$, the Wasserstein-2 distance admits the closed-form:
\begin{equation}
\label{eq:wasserstein_bures}
W_2^2(\mathcal{X}_i,\mathcal{Y}_j) = ||\bmu_i - \bmu_j||^2 + \mathcal{B}^2(\bSigma_i,\bSigma_j)  \; 
\text{where} \;\mathcal{B}^2(\bSigma_i,\bSigma_j) = \tr(\bSigma_i \!+\! \bSigma_j - 2(\bSigma_i^{\frac{1}{2}}\bSigma_j\bSigma_i^{\frac{1}{2}})^{\frac{1}{2}})
\end{equation}
which we call the \emph{Bures-Wasserstein distance} \citep{dowson1982frechet,givens1984class,cooper2023applications}. The second part, the Bures metric $\mathcal{B}$, measures the cost of transforming the covariance ellipsoid $\bSigma_i$ into $\bSigma_j$.

\textbf{OT between Gaussian Mixture Models}
A Gaussian Mixture Model (GMM) is given by $\mathcal{X}= \sum_{i} w_i \mathcal{X}_i$, where components $\mathcal{X}_i = \Gauss{\bmu_i}{\bSigma_i}$ are Gaussian distributions with corresponding weights $w_i$.
\citet{chen2018optimal,delon2020wasserstein} introduce a Wasserstein-type distance between two GMMs $\mathcal{X}$ and $\mathcal{Y}$ as:
\begin{equation}
\label{eq:w_gmm}
MW_2^2(\mathcal{X},\mathcal{Y}) = \min_{\bpi} \sum\nolimits_{i,j} D(\mathcal{X}_i,\mathcal{Y}_j)  \bpi_{i,j}
\quad
\text{where} \; D(\mathcal{X}_i,\mathcal{Y}_j) = W_2^2(\mathcal{X}_i,\mathcal{Y}_j)
\end{equation}
Here, the transport plan $\bpi$ is not a coupling between points, but between Gaussian components of the two GMMs. Consequently, the ground metric $D(\mathcal{X}_i,\mathcal{Y}_j)$ is a distance between Gaussian distributions like the Bures-Wasserstein metric in \autoref{eq:wasserstein_bures}.

\textbf{Ground Metric Learning}
\label{par:ggml}
Using a parameterized metric $d(\bx_i,\by_j;\Theta)$ differentiable w.r.t.\ $\Theta$ as a ground metric induces a parameterized Wasserstein distance:
\[
W(\mathcal{X},\mathcal{Y};\Theta) = \min\limits_{\bpi} \sum\nolimits_{i,j}  d(\bx_i,\by_j;\Theta) \bpi_{i,j}
\]
Learning the ground metric corresponds to optimizing $\Theta$ such that $W(\mathcal{X},\mathcal{Y};\Theta)$ captures known relations between distributions, such as class labels \citep{cuturi2014ground}. A triplet loss enforces such relations as relative ordering constraints \citep{pmlr-v258-kuhn25a}.
A standard choice for a learnable metric is the generalized Mahalanobis distance which can be defined as $d(\bx_i,\by_j; \bA) = \lVert \bA\bx_i-\bA\by_j \rVert$ \citep{davis2007information}.
It corresponds to learning a linear map $\bA$ such that the Euclidean distances in the projected space capture the known relations. Consequently, the Wasserstein distance between distributions $\mathcal{X},\mathcal{Y}$ using the Mahalanobis ground metric corresponds to the Wasserstein distance between their push-forwards $\push{\bA}{\mathcal{X}},\push{\bA}{\mathcal{Y}}$ using the Euclidean ground metric.

\newcommand{\denseldots}{\mathinner{.\mkern-1.5mu.\mkern-1.5mu.}}
\section{Supervised Optimal Transport between Gaussian Mixture Models}
\label{sec:main}
\newcounter{mainsection}
\setcounter{mainsection}{\value{section}}

Consider labeled distributions $\{(\mathcal X, c_\mathcal{X}), (\mathcal Y, c_\mathcal{Y}), \ldots\}$, where each $\mathcal{X}$ is a GMM and $c_{\mathcal{X}}$ is its class.
Our goal is to learn a Wasserstein-type distance $MW_2^2$ between GMMs that reflects class relations.
More specifically, we adopt the Wasserstein-type distance from \autoref{eq:w_gmm} that restricts OT couplings between GMMs to the component level as:
\begin{equation}
\label{eq:gmm_ground}
MW_2^2(\mathcal{X},\mathcal{Y};\Theta) = \min_{\bpi}\sum\nolimits_{i,j} D(\mathcal{X}_i,\mathcal{Y}_j;\Theta) \bpi_{i,j}
\end{equation}
where $D(\mathcal{X}_i,\mathcal{Y}_j;\Theta)$ is a parameterized ground metric between Gaussian components.
We aim to learn the parameters $\Theta$ using a triplet loss objective such that $MW_2^2$ enforces a relative margin $\alpha$ between classes.  
Given a set of triplets $\mathcal{T}=\{(\mathcal{X}, \mathcal{Y}, \mathcal{Z}):c_{\mathcal{X}} = c_{\mathcal{Y}} \neq c_{\mathcal{Z}}\}$, where $\mathcal{X}$
is an anchor GMM that has the same class as the positive GMM $\mathcal{Y}$ and a different class from the negative GMM $\mathcal{Z}$, we optimize $\Theta$ to minimize the following triplet loss:
\begin{equation}
\label{eq:total_loss}
\mathcal{L}(\mathcal{T};\Theta) := \frac{1}{|\mathcal{T}|}\sum_{t \in \mathcal{T}}\max\!\big(MW_2^2(\mathcal{X},\mathcal{Y};\Theta) - MW_2^2(\mathcal{X},\mathcal{Z};\Theta)+\alpha,\, 0\big) +  R(\Theta) 
\end{equation}
where $R(\Theta)$ is a regularization term.
The triplet loss vanishes when all triplets are separated by at least the margin $\alpha$, and otherwise grows with the average margin violation.

\subsection{Ground Metric Learning between GMMs with Generalized Bures-Wasserstein}
\label{ssec:gbw_ground_metric}
Instead of treating the ground metric $D$ as an arbitrary function, we define it as a Wasserstein-2 distance between Gaussian components, induced by a parameterized point-level metric $d(x,y;\Theta)$.
To leverage the closed-form Bures-Wasserstein distance under this framework, we parameterize the point-level metric as the generalized Mahalanobis distance $d(\bx,\by;\bA)=\lVert \bA\bx-\bA\by \rVert$, where $\bA\in \mathbb{R}^{d \times D}$ is a learnable linear map.
For two Gaussians, the OT problem under this squared ground metric reduces to the Wasserstein-2 distance between the push-forwards $\push{\bA}{\mathcal{X}_i}=\Gauss{\bA\bmu_i}{\bA\bSigma_i\bA^\mathsf{T}}$ and $\push{\bA}{\mathcal{Y}_j}=\Gauss{\bA\bmu_j}{\bA\bSigma_j\bA^\mathsf{T}}$.
Applying \autoref{eq:wasserstein_bures} to them yields the closed-form \textit{\GBW{} distance}:
\begin{align}
\label{eq:closed_gem_wa}
W_2^2(\mathcal{X}_i,\mathcal{Y}_j;\bA)
&:= \min_{\pi \in \Pi(\mathcal{X}_i,\mathcal{Y}_j)}\int  \lVert \bA\bx-\bA\by \rVert^2 d\pi(\bx,\by) \nonumber \\
&= W_2^2(\push{\bA}{\mathcal{X}_i},\, \push{\bA}{\mathcal{Y}_j}) \: = \:  \|\bA\bmu_i - \bA\bmu_j\|^2 + \mathcal B^2(\covA{\bA}{\bSigma_i},\covA{\bA}{\bSigma_j})
\end{align}

This formulation generalizes the Mahalanobis distance from Euclidean space to the manifold of Gaussian distributions. While standard metric learning maps points into a subspace equipped with the Euclidean distance, our approach maps distributions into a subspace equipped with the Bures-Wasserstein distance. For square invertible $\bA$ and zero-mean Gaussians, this corresponds to the \GBW{} geometry of \citet{han2023learning} on SPD matrices with $\bM=(\bA^\top\bA)^{-1}$.
For Gaussians with identical covariances $\bSigma_i = \bSigma_j$, the Bures term vanishes and the \GBW{} distance reduces to the generalized Mahalanobis distance between the means.

\textbf{Regularity Properties for Gradient-Based Optimization.}
We establish basic regularity properties of the \GBW{} distance with respect to $\bA$.
Observe that projected covariances $\bA\bSigma\bA^\top$ can become singular when $\bA$ is rank-deficient, thus the matrix square root in the Bures term becomes not differentiable.
We account for this by using Tikhonov regularization $\bA\bSigma\bA^\top + \epsilon \mathbf{I}_d$ with $\epsilon > 0$.
This ensures strictly positive eigenvalues and gives:
\TheoremBoundedGradients

\textbf{Rotation Invariance and Identifiability.}
The distance is also invariant to latent rotations:
\TheoremRotationInvariance
This implies that the learning problem is underdetermined: multiple latent representations yield identical Wasserstein metrics and are indistinguishable under our optimization objective (\autoref{eq:total_loss}).
In the following section, we exploit this redundancy to rotate the latent representation into alignment with the coordinate axes, thereby minimizing the error of an efficient diagonal approximation without changing the exact Wasserstein geometry. All proofs are provided in \appref{sec:proof}.

\subsection{Generalized Diagonal Bures-Wasserstein Approximation}
\label{ssec:diagonal_approximation}
Evaluating $\mathcal{B}$ in the Generalized Bures-Wasserstein distance (\autoref{eq:closed_gem_wa}) requires matrix square roots at a cost of $\mathcal{O}(d^3)$ per component pair, which limits scalability.
To address this, we approximate the latent covariance term with its diagonal, retaining latent variances while discarding latent cross-covariances. The approximation is exact for independent latent Gaussian variables, whose covariances $\bSigma_1,\bSigma_2$ are diagonal. In this case, the Bures metric simplifies to
$\mathcal{B}(\diag(\bsigma_1),\diag(\bsigma_2)) = ||\sqrt{\bsigma_1}-\sqrt{\bsigma_2}||_2$
where vectors $\bsigma_1,\bsigma_2$ are the respective diagonal entries of $\bSigma_1,\bSigma_2$ \citep{cooper2023applications}. 
This reduces the cost to $\mathcal{O}(d)$.
We call the resulting approximation the \emph{Generalized Diagonal Bures-Wasserstein} metric $\Wdiag^2$.
For Gaussians with off-diagonal correlations in the latent space, this approximation is not exact, but its error $\Delta$ to the \GBW{} metric $W^2$ can be bounded as:
\TheoremDiagonalApproxErrorMI
\begin{wrapfigure}{r}{0.47\textwidth}
  \vspace{-0.6cm}
  \begin{minipage}{0.99\linewidth}
  \centering
  \setlength{\tabcolsep}{0pt}
  \begin{tabular}{@{}cc@{}}
    \multicolumn{2}{c}{\includegraphics[trim=0.0cm 11.cm 0.cm 0.8cm, clip, width=0.95\linewidth]{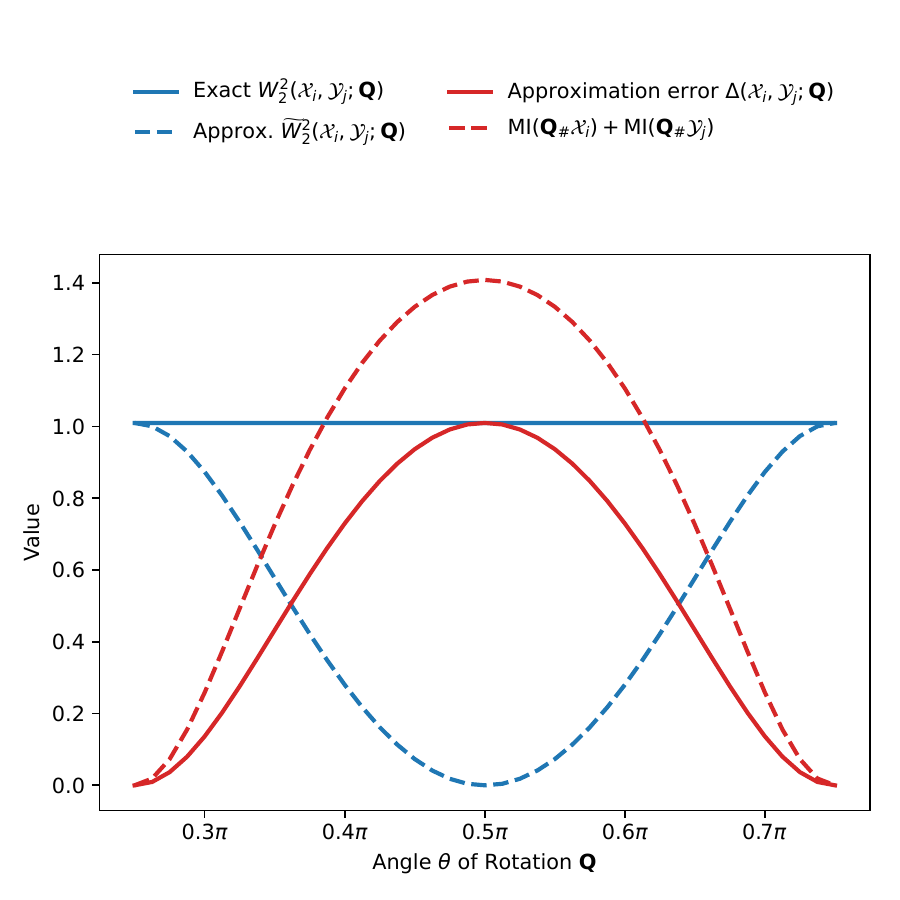}} \vspace{-1.2cm} \\
    \subfloat[Orthogonal Gaussians]{\includegraphics[trim=0.0cm 0.4cm 0.cm 3.35cm, clip, width=0.495\linewidth]{figures/rotation_bound/0.5pi/rotation_influence_2D_bounds.pdf}} &
    \subfloat[Non-ortho. Gaussians]{\includegraphics[trim=0.0cm 0.4cm 0.cm 3.35cm, clip, width=0.495\linewidth]{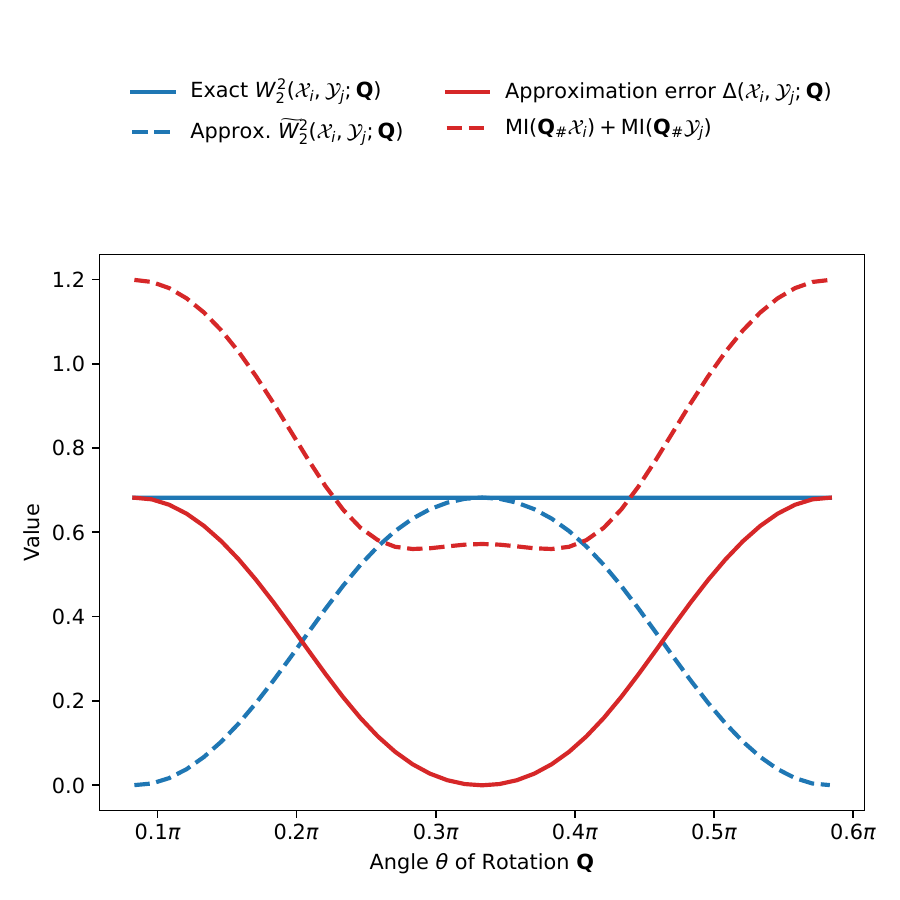}}
  \end{tabular}
  \end{minipage}
  \caption{The error $\Delta$ of the diagonal approximation $\Wdiag^2$ of $W^2$ is bounded by Mutual Information (MI). Learning a rotation $\bQ$ to minimize MI makes the approximation exact for (a) orthogonal Gaussians and (b) reduces the error in the non-orthogonal case.}
  \label{fig:rota_influence_2D}
\end{wrapfigure}
The bound identifies two controllable factors: the squared Frobenius norm of the learned map $\|\bA\|^2_F$, representing the total scale of the transformation, and the latent mutual information which measures latent dependence. We address the Frobenius factor by adding the regularizer $\mathcal{L}_F(\bA) := \|\bA\|_F^2$ to the training objective, weighted by a hyperparameter $\lambda_F$.
\autoref{fig:rota_influence_2D} illustrates the influence of the MI factor. For orthogonal Gaussians (a) there exists an orientation where the MI is zero and the diagonal approximation is exact. For non-orthogonal pairs (b) minimizing MI also reduces the error (extended analysis in \autoref{fig:kl_w_approx_rotation}). The MI factor motivates an MI regularization which we introduce in the next paragraph.
Finally, the input geometry influences the bound as constant $C$ depends on the trace of the input covariances. While fixed during training, this implies that prior data normalization minimizes the baseline scale of the error.
We derived the bound to separate the error into a constant and two controllable factors that are differentiable in $\bA$ and can be added to the training objective as closed-form regularizers. Obtaining this form requires deliberately loose upper-bounding steps (\autoref{sec:proof}), so the bound is loose in absolute scale but captures relative changes in the observed error during training, as shown in \autoref{fig:error_over_iter_vs_mi_reg}.

\textbf{Independent Latent Gaussian Variables}
Following \autoref{th:diag_mi_bounds}, we consider $\bA'=\bQ\bA$, where the orthogonal rotation $\bQ$ minimizes the latent mutual information while preserving the exact \GBW{} distance.
The MI regularization objective on GMMs is:
\begin{equation}
\label{eq:joint_mi_objective}
\min_{\bQ}
\mathcal{L}_{\text{MI}}(\bA')
\;=\;
\sum\nolimits_{\mathcal{X}} \sum\nolimits_{i}
\omega_i \,\mathrm{MI}\!\left(\push{(\bQ\bA)}{\mathcal{X}_i}
\right)
\end{equation}
where the outer sum runs over all GMMs $\mathcal{X}$, the inner sum over their components $\mathcal{X}_i$, and $\omega_i$ is a per-component weight. A natural choice is the mixture weight $w_i$. In practice, we weight by the norm of the latent mean $\|\bA\bmu_i\|$ to down-weight components projected near the origin.
We penalize $\MI$ directly rather than its square root, since the latter has a singular gradient at $\MI{=}0$, as squared $\ell_2$ regularization is preferred over unsquared.
Since $\bA$ is learned end-to-end and every rotated map $\bQ\bA$ is itself a map in $\mathbb{R}^{d \times D}$, we do not parameterize $\bQ$ separately but add $\mathcal{L}_{\text{MI}}$ to the training objective and minimize it over $\bA$.
\begin{remark}
For a Gaussian $\mathcal{X}_i$ and linear map $\bA$, the mutual information takes the closed form:
\begin{equation}
\label{eq:mi_definition}
\mathrm{MI}(\push{\bA}{\mathcal{X}_i})
:=
\frac12 \log\!
\frac{\det(\operatorname{diag}(\covA{\bA}{\bSigma_i}))}{\det(\covA{\bA}{\bSigma_i})}
\end{equation}
where $\operatorname{diag}(\cdot)$ constructs a diagonal matrix from the diagonal entries of the input.
\end{remark}
\textbf{Latent Axis Interpretability.}
As in classical linear metric learning, the latent space is identifiable only up to orthogonal transformations (\autoref{th:rota_inv}), so individual axes can be arbitrary linear combinations of the underlying factors of variation.
Our MI regularization partially resolves this ambiguity by favoring less statistically dependent latent axes (\autoref{fig:regularization_ablation}\subref{fig:reg_redundancy}), while the ground metric learning trains these axes to capture class-discriminative structure at the distribution level.
As the axes become less statistically dependent, individual axes are less likely to mix separate sources of variation, which can make them easier to interpret.
We illustrate the interpretation of the learned latent axes with single-cell data in \autoref{ssec:gene_enrich}.

\textbf{Computational Complexity.}
We compare our framework with supervised OT methods for point clouds, which also learn a linear map $\bA \in \mathbb{R}^{d \times D}$ with $d \ll D$ and compare all pairs of $n$ distributions.
For each pair, point-cloud methods with $N$ points per distribution evaluate the ground metric $N^2$ times and solve an OT problem that is cubic in $N$ for exact solvers. 
Our framework uses the same OT solver on GMMs with at most $m \ll N$ components, so both costs depend on $m$ instead of $N$. 
Each ground-metric evaluation between Gaussian components requires matrix square roots at $O(d^3)$ in the latent space instead of $O(D^3)$, which results in a cost of $O(n^2 m^2 d^3)$ for all pairs of distributions.
Our diagonal approximation $\Wdiag^2$ further reduces the cost to $O(d)$ per component pair, while the MI regularizer adds $O(d^3)$ per component. The total cost becomes $O(n^2 m^2 d + n m d^3)$, decoupling the quadratic pair count from the cubic dimensionality cost.

\section{Results}
\label{sec:experiments}

\textbf{Datasets.}
We benchmark on four single-cell RNA-seq datasets: COVID-19 \citep{stephenson2021}, Kidney Injury \citep{lake2023atlas}, Breast Cancer \citep{pal2021}, and Myocardial Infarction \citep{kuppe2022spatial}, spanning 191,795 to 714,331 cells across 29 to 126 patients (\autoref{tab:dataset_summary}).
We model each patient's cells as a full-covariance GMM \citep{leviyang2026metacell}, fitted by expectation-maximization on a $D\!=\!100$-dimensional PCA representation with a standard Scanpy preprocessing pipeline \citep{wolf2018scanpy} (\appref{app:gmm_fitting}).
The number of components (5 to 15) is selected per patient by the negative log-likelihood on a held-out half of the patient's cells (\appref{app:experimental_setup}).
We also benchmark on two synthetic datasets with known ground truth. Their GMMs ($D\!=\!20$) differ between classes only in two modes within a 2D subspace (Figure~\ref{fig:overview}\subref{fig:mixed_b}), while the remaining dimensions contain structured noise shared across all modes. A random orthogonal transformation mixes all dimensions (Figure~\ref{fig:overview}\subref{fig:mixed_a}), so a projection $\mathbf{A}$ must be learned to recover the signal subspace. In one dataset, the signal modes differ in mean and covariance, and in the other only in covariance.

\textbf{Baselines.}
To compare OT methods that operate on different patient representations on the same data, we derive three representations from each patient's GMM: point clouds sampled from the GMM, weighted centroids given by the component means and mixture weights, and the GMM itself.
On point clouds, we benchmark OT with fixed ground metrics ($L_2$, cosine) and with ground metrics learned by the discriminative subspace methods Fisher Discriminant Analysis (FDA) \citep{fisher1936use}, Wasserstein Discriminant Analysis (WDA) \citep{flamary2018wasserstein}, and Global Ground Metric Learning (GGML) \citep{pmlr-v258-kuhn25a}.
We limit point clouds to $N{=}250$ points per patient, because exact OT scales cubically with the number of points (\appref{app:experimental_setup}).
On weighted centroids, we benchmark OT with fixed $L_2$ and cosine ground metrics and our method trained on the means alone, \textbf{Ours (Mean only)}, which isolates the contribution of covariances and corresponds to GGML on weighted point clouds.
On GMMs, we benchmark OT with the Bures-Wasserstein distance and the KL divergence between components as fixed ground metrics and our methods, \textbf{Ours (Exact)} and \textbf{Ours (Diag.)}.

\begin{table}[b]
  \begin{minipage}[t]{0.558\linewidth}
    \caption{Classification (KNN), clustering (ARI) and silhouette width (Silh.) reported as mean$\pm$SD over six datasets with five train-test splits. OT $t$ and Train $t$ denote mean OT computation time and training time.}
    \label{tab:main_results}
  \end{minipage}\hfill
  \begin{minipage}[t]{0.426\linewidth}
    \caption{Single-cell OT methods with their fixed (Baseline) and our learned ground metric (Ours) on their representation, reported as mean$\pm$SD over four scRNA-seq cohorts with five train-test splits.}
    \label{tab:scrna_baselines}
  \end{minipage}\\[2pt]
  \begin{minipage}[t]{0.558\linewidth}
    \vspace{0pt}
  \begingroup
  \renewenvironment{table}[1][]{}{}%
  \renewcommand{\caption}[2][]{}%
  \renewcommand{\label}[1]{}%
  \begin{table}[t]
\centering
\caption{\textbf{Benchmark Performance.} Aggregated results. \textbf{Bold}=Best, \underline{Underline}=Second.}
\label{tab:main_results}
\resizebox{\linewidth}{!}{
\footnotesize
\setlength{\tabcolsep}{3.5pt}
\begin{tabular}{llccccc}
\toprule
\multicolumn{2}{l}{\textbf{Method}} & \textbf{KNN Acc.} $\uparrow$ & \textbf{ARI} $\uparrow$ & \textbf{Silh.} $\uparrow$ & \textbf{OT} $t$ $\downarrow$ & \textbf{Train} $t$ $\downarrow$ \\
\midrule
\multicolumn{7}{l}{\textsc{Point Clouds}} \\
& EMD ($L_2$) & $0.71 \pm 0.19$ & $0.10 \pm 0.23$ & $0.04 \pm 0.06$ & $31.7\,ms$ & $-$ \\
& EMD (Cosine) & $0.71 \pm 0.24$ & $0.16 \pm 0.31$ & $0.07 \pm 0.10$ & $29.4\,ms$ & $-$ \\
& Sinkhorn ($L_2$) & $0.63 \pm 0.18$ & $0.16 \pm 0.31$ & $0.02 \pm 0.04$ & $10.0\,ms$ & $-$ \\
& FDA & $0.64 \pm 0.14$ & $0.08 \pm 0.18$ & $0.05 \pm 0.11$ & $28.6\,ms$ & $\mathbf{{<}0.1\,s}$ \\
& WDA & $0.71 \pm 0.17$ & $0.11 \pm 0.25$ & $0.06 \pm 0.11$ & $36.9\,ms$ & $43.3\,s$ \\
& GGML & $0.71 \pm 0.23$ & $0.64 \pm 0.31$ & $0.31 \pm 0.18$ & $28.9\,ms$ & $65.5\,s$ \\
\multicolumn{7}{l}{\textsc{Weighted Centroids}} \\
& EMD ($L_2$) & $0.67 \pm 0.22$ & $0.08 \pm 0.24$ & $0.04 \pm 0.08$ & $\mathbf{0.4\,ms}$ & $-$ \\
& EMD (Cosine) & $0.66 \pm 0.29$ & $0.18 \pm 0.31$ & $0.10 \pm 0.14$ & $\underline{0.4\,ms}$ & $-$ \\
& Ours (Mean only) & $0.77 \pm 0.21$ & $0.57 \pm 0.42$ & $0.33 \pm 0.22$ & $0.5\,ms$ & $\underline{1.7\,s}$ \\
\multicolumn{7}{l}{\textsc{GMMs}} \\
& KL-Divergence & $0.58 \pm 0.16$ & $0.01 \pm 0.02$ & $0.00 \pm 0.27$ & $5.1\,ms$ & $-$ \\
& Bures-Wasserstein & $0.79 \pm 0.12$ & $0.08 \pm 0.09$ & $0.07 \pm 0.13$ & $7.5\,ms$ & $-$ \\
& Bures-Wasserstein (Diag.) & $0.75 \pm 0.14$ & $0.08 \pm 0.10$ & $0.05 \pm 0.15$ & $0.6\,ms$ & $-$ \\
& Ours (Exact) & $\underline{0.93 \pm 0.10}$ & $\underline{0.89 \pm 0.14}$ & $\underline{0.36 \pm 0.12}$ & $1.1\,ms$ & $5.5\,s$ \\
& Ours (Diag.) & $\mathbf{0.94 \pm 0.06}$ & $\mathbf{0.89 \pm 0.14}$ & $\mathbf{0.39 \pm 0.13}$ & $0.8\,ms$ & $3.6\,s$ \\
\bottomrule
\end{tabular}}
\end{table}
  \endgroup

  \end{minipage}\hfill
  \begin{minipage}[t]{0.426\linewidth}
    \vspace{0pt}
    \resizebox{\linewidth}{!}{\footnotesize
\providecommand{\ScMs}[2]{\begin{tabular}[c]{@{}c@{}}$#1$\\[-3pt]{\scriptsize$\pm#2$}\end{tabular}}
\providecommand{\ScMsB}[2]{\begin{tabular}[c]{@{}c@{}}$\mathbf{#1}$\\[-3pt]{\scriptsize$\mathbf{\pm#2}$}\end{tabular}}
\providecommand{\ScMeth}[2]{\begin{tabular}[c]{@{}l@{}}#1\\[-3pt]{\scriptsize\itshape #2}\end{tabular}}
\providecommand{\ScSub}[1]{\hspace*{2\tabcolsep}\smash{\raisebox{-7.6pt}{#1}}}
\setlength{\tabcolsep}{3.5pt}
\renewcommand{\arraystretch}{1.0}
\begin{tabular}{llcccc}
\toprule
\multicolumn{2}{l}{\textbf{Method}} & \textbf{KNN} $\uparrow$ & \textbf{ARI} $\uparrow$ & \textbf{Silh.} $\uparrow$ & \textbf{OT} $t$ $\downarrow$ \\
\midrule
\multicolumn{6}{l}{\textsc{Weighted Centroids}} \\
\addlinespace[2pt]
\ScSub{Cell types} & \ScMeth{PILOT}{EMD (Cosine)} & \ScMs{0.73}{0.09} & \ScMs{0.10}{0.10} & \ScMs{0.06}{0.06} & $0.9\,ms$ \\
 & Ours (Mean only) & \ScMs{0.73}{0.11} & \ScMsB{0.18}{0.17} & \ScMsB{0.14}{0.11} & $\mathbf{0.7\,ms}$ \\
\cmidrule(lr){1-6}
\ScSub{GMM means} & \ScMeth{QOT-Cosine}{EMD (Cosine)} & \ScMs{0.85}{0.10} & \ScMs{0.26}{0.35} & \ScMs{0.15}{0.14} & $\mathbf{0.4\,ms}$ \\
 & Ours (Mean only) & \ScMsB{0.91}{0.07} & \ScMsB{0.85}{0.13} & \ScMsB{0.48}{0.04} & $0.5\,ms$ \\
\cmidrule(lr){1-6}
\addlinespace[4pt]
\multicolumn{6}{l}{\textsc{GMMs}} \\
\ScSub{EM} & \ScMeth{QOT-Full}{Bures-Wasserstein} & \ScMs{0.83}{0.10} & \ScMs{0.12}{0.08} & \ScMs{0.09}{0.15} & $10.2\,ms$ \\
 & Ours (Diag.) & \ScMsB{0.92}{0.06} & \ScMsB{0.84}{0.14} & \ScMsB{0.47}{0.05} & $\mathbf{0.8\,ms}$ \\
\cmidrule(lr){1-6}
\ScSub{GM-VAE} & \ScMeth{PILOT-GM-VAE}{Bures-Wasserstein} & \ScMs{0.83}{0.08} & \ScMs{0.04}{0.04} & \ScMs{0.10}{0.10} & $31.9\,ms$ \\
 & Ours (Diag.) & \ScMsB{0.91}{0.08} & \ScMsB{0.73}{0.28} & \ScMsB{0.34}{0.10} & $\mathbf{1.1\,ms}$ \\
\bottomrule
\end{tabular}
}
  \end{minipage}
\end{table}
In addition, we benchmark existing OT methods for single-cell data on their own patient representations, comparing their fixed ground metric against our learned ground metric on the same representation (\autoref{tab:scrna_baselines}).
PILOT \citep{joodaki2024detection} uses the centroids of expert-annotated cell types, weighted by their proportions, and a cosine ground metric.
QOT \citep{wang2024qot} represents each patient as a GMM, which we fit by EM. It compares either the weighted component means with a cosine cost (QOT-Cosine) or the full components with the Bures-Wasserstein distance (QOT-Full). On our GMMs, these correspond to the EMD (Cosine) baseline on weighted centroids and the Bures-Wasserstein baseline in \autoref{tab:main_results}.
PILOT-GM-VAE \citep{joodaki2025pilotgmvae} fits the GMMs with a Gaussian mixture variational autoencoder and compares them with the Bures-Wasserstein distance, as QOT-Full does.
GloScope \citep{wang2024gloscope} compares patients by the KL divergence between their densities. Our KL-Divergence baseline uses the closed-form KL divergence between Gaussian components as ground metric instead. The original implementations of GloScope and phEMD \citep{chen2020phemd} are available only in R and are not included in our benchmark.
To keep both tables comparable, all methods use our preprocessing instead of their own pipelines (\appref{app:pilot_gmvae}).

\textbf{Evaluation.}
We evaluate each OT distance on five stratified train-test splits with 20\% test patients. For classification, we predict test patient labels by $k$-nearest neighbors (KNN, $k{=}5$) among the training patients. For clustering, we cluster all patients of a split hierarchically with average linkage and compare the clusters with the disease states by the Adjusted Rand Index (ARI). As hierarchical clustering depends on the linkage, we also report complete-linkage ARI (\autoref{tab:complete_linkage}) and the silhouette width of the disease states on the patient distance matrix, a linkage-free measure of class separation.

\begin{figure}[tb]
  \centering
  \subfloat[Accuracy--OT computation time trade-off\label{fig:pareto}]{%
    \begin{minipage}[t]{0.51\linewidth}
      \vspace{0pt}
      \centering
      \includegraphics[trim=0.0cm 0.0cm 0.cm 0.1cm, clip, width=\linewidth]{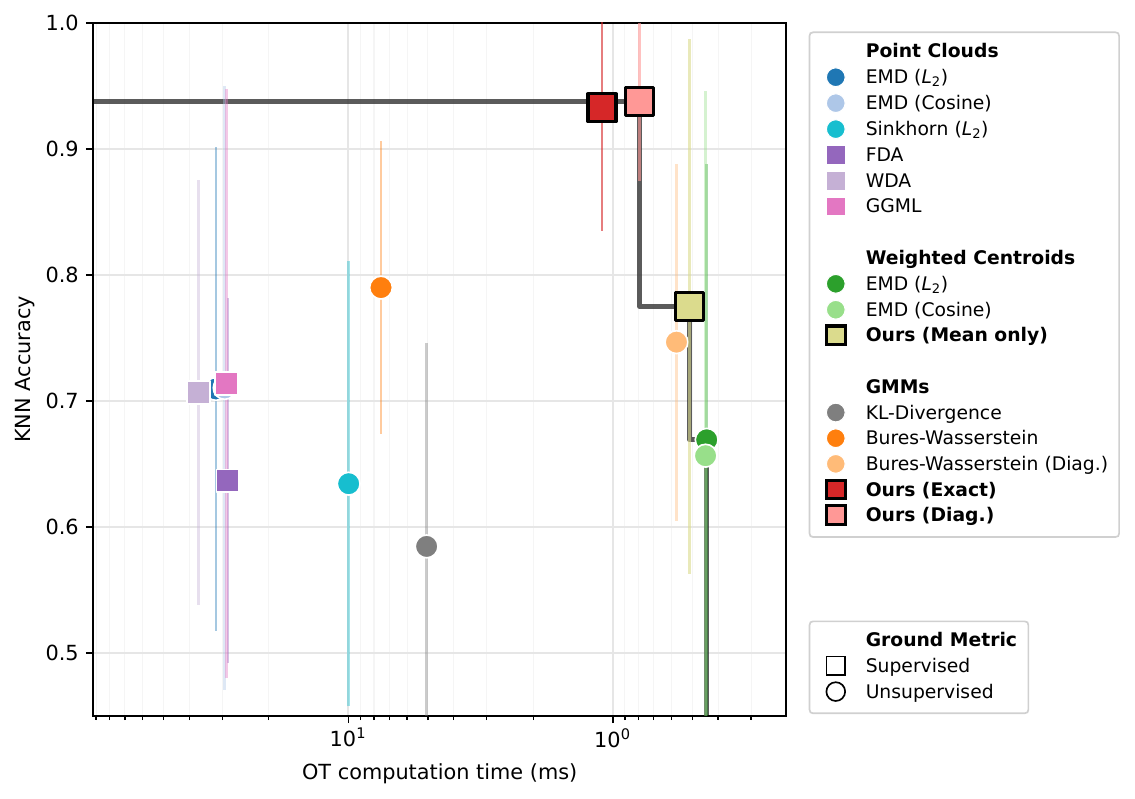}
    \end{minipage}%
  }\hfill
  \subfloat[Patient-level distances on Kidney Injury\label{fig:clustermap}]{%
    \begin{minipage}[t]{0.488\linewidth}
      \vspace{0pt}
      \centering
      \setlength{\tabcolsep}{0pt}
      \renewcommand{\arraystretch}{0}
      \scriptsize
      \begin{tabular}{@{}c c c@{}}
        & \textbf{Clustermap} & \hspace{-6em} \textbf{Embedding} \\
        \TightRotatedRowLabel{Ours (Diagonal)} &
        \includegraphics[trim=0.0cm 0cm 0.cm 1.85cm, clip, height=0.335\linewidth]{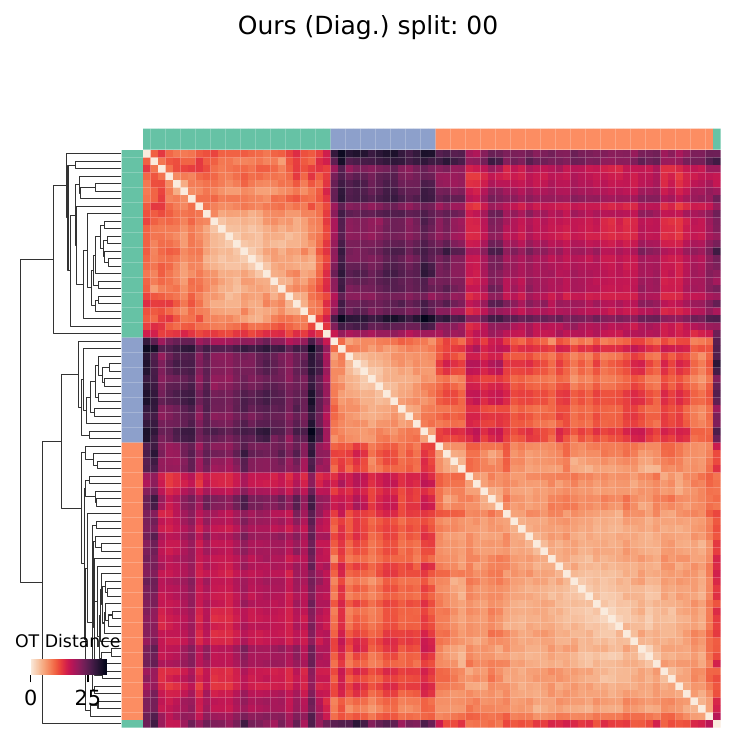} &
        \includegraphics[trim=0.0cm 0.cm 0.cm .75cm, clip, height=0.325\linewidth]{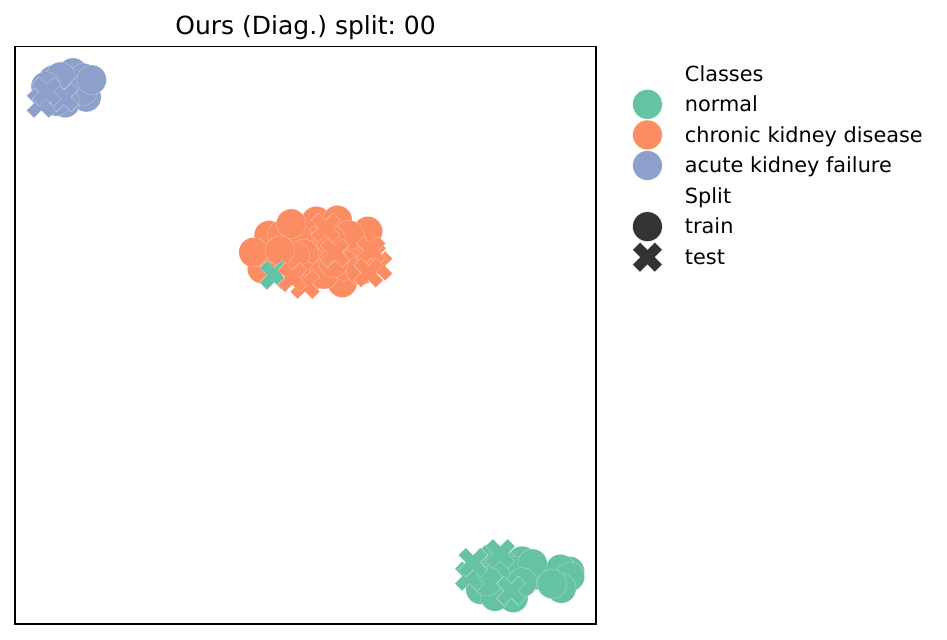} \\
        \TightRotatedRowLabel{Bures-Wasserstein} &
        \includegraphics[trim=0.0cm 0cm 0.cm 1.85cm, clip, height=0.335\linewidth]{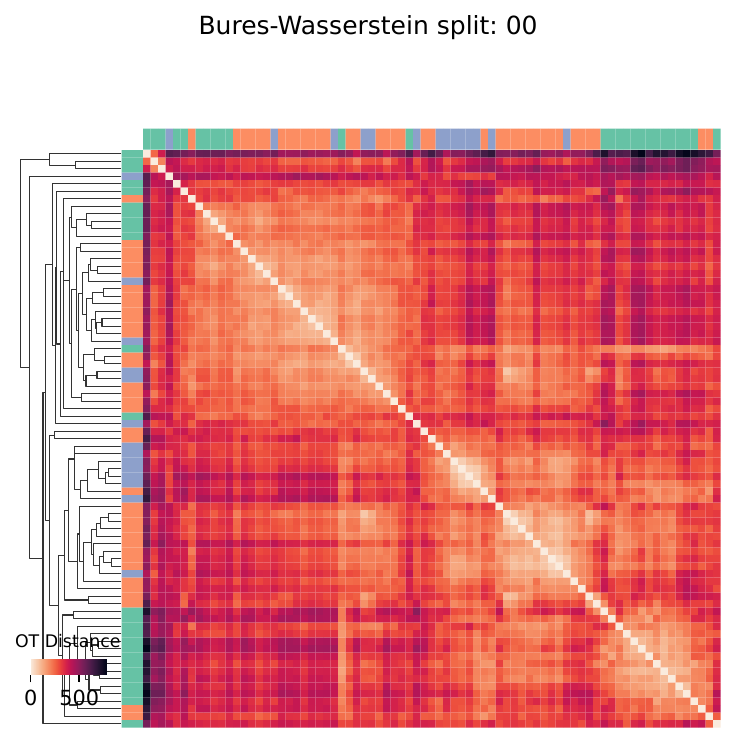} &
        \includegraphics[trim=0.0cm 0.cm 0.cm 0.75cm, clip, height=0.325\linewidth]{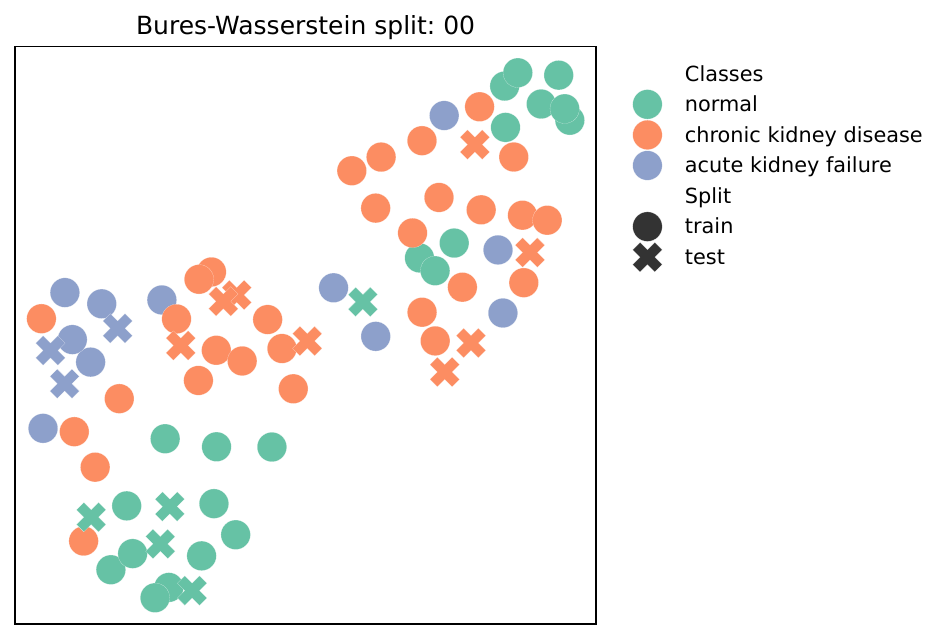} \\
      \end{tabular}
    \end{minipage}%
  }
  \caption{(a) Trade-off between KNN accuracy and OT computation time across six datasets with five train-test splits each. (b) Patient-level distance matrix as hierarchical clustermap (left) and UMAP embedding (right) on the Kidney dataset. Our learned diagonal Bures-Wasserstein ground metric (top) clearly separates disease states, which the fixed Bures-Wasserstein distance (bottom) fails to do.}
  \label{fig:benchmark_diagnostics}
\end{figure}

\textbf{Classification and clustering.}
Our methods achieve the highest aggregated KNN accuracy ($0.94 \pm 0.06$ Diagonal, $0.93 \pm 0.10$ Exact), ARI ($0.89 \pm 0.14$ each), and silhouette width ($0.39$ Diagonal, $0.36$ Exact) in \autoref{tab:main_results} (per dataset in \autoref{tab:appendix_full_results}).
The gains are largest on the synthetic datasets, which by design feature informative covariance shifts embedded in high-dimensional noise. There, our methods reach $0.97$--$1.00$ KNN accuracy and an ARI of $1.00$, while the strongest baselines plateau at $0.70$ KNN accuracy.
On the scRNA-seq cohorts, our diagonal variant matches or exceeds the strongest baseline in KNN accuracy on every dataset, with the largest gain on Kidney Injury ($0.94$ vs.\ $0.91$). The two variants agree within $3$ percentage points except on Myocardial Infarction ($0.93$ vs.\ $0.87$), where the small validation splits of this 29-patient cohort select different hyperparameters. With those of the diagonal variant, the exact variant matches its accuracy.

The strongest baseline by aggregated KNN accuracy, Bures-Wasserstein, ties our diagonal variant on Myocardial Infarction ($0.93$) but falls behind on the other five datasets, e.g. $0.75$ on Kidney Injury, at nine times its OT computation time ($7.5$ vs.\ $0.8\,$ms). In clustering, it reaches only $0.08 \pm 0.09$ ARI. On Kidney Injury, our learned distances separate the disease states into distinct blocks, whereas its fixed distances do not (Figure~\ref{fig:benchmark_diagnostics}\subref{fig:clustermap}).

In paired tests with a linear mixed-effects model and Holm correction (\appref{app:paired_tests}), both variants significantly improve ARI over 10 of the 12 baselines, all except GGML and Ours (Mean only), and KNN accuracy over 6 baselines for Ours (Diag.) and 3 for Ours (Exact). These two baselines are also the only ones that score higher than our diagonal variant on a single dataset and metric, such as GGML in ARI on Kidney Injury ($0.73$ vs.\ $0.63$) and Ours (Mean only) in silhouette width on COVID-19 ($0.50$ vs.\ $0.44$). Silhouette widths are low for all methods because they reward compact classes, not only separated ones. On the synthetic datasets, for example, our methods separate the classes perfectly (ARI $1.00$) at a silhouette width of only about $0.2$.

\textbf{Single-cell OT methods.}
On the representations of existing single-cell OT methods, our learned ground metric improves KNN accuracy or ARI over their fixed ground metric in every case (\autoref{tab:scrna_baselines}, per cohort in \appref{app:scrna_baselines_per_dataset}). The gains are largest on GMMs, where ARI rises from $0.12$ to $0.84$ on EM-fitted GMMs (QOT-Full) and from $0.04$ to $0.73$ on GM-VAE GMMs (PILOT-GM-VAE). On annotated cell-type centroids, our metric matches PILOT's KNN accuracy ($0.73$) with slightly higher ARI ($0.18$ vs.\ $0.10$).

\textbf{Computation Times.} The Pareto plot in Figure~\ref{fig:benchmark_diagnostics}\subref{fig:pareto} shows that our methods lie on the Pareto frontier of OT computation time and discriminative power. Our diagonal variant reaches the highest KNN accuracy ($0.94$) at $0.8\,\mathrm{ms}$ mean OT computation time, close to mean-only baselines in speed but substantially more accurate. Our exact variant reaches $0.93$ at $1.1\,\mathrm{ms}$, an order of magnitude faster than both supervised and unsupervised OT baselines on empirical measures.
Training times of point-cloud methods (WDA, GGML) increase steeply with cohort size, whereas those of our GMM-based approach increase moderately across the benchmark range (\autoref{fig:latent_dim_ablation_fig}\subref{fig:train_time_vs_patients_main}).
End-to-end runtimes including GMM fitting are reported in \appref{app:runtime}.

\begin{figure}[!bp]
  \centering
  \setlength{\tabcolsep}{1pt}
  \begin{tabular}{@{}ccc@{}}
    \subfloat[Original Space (UMAP)]{\includegraphics[width=0.29\linewidth]{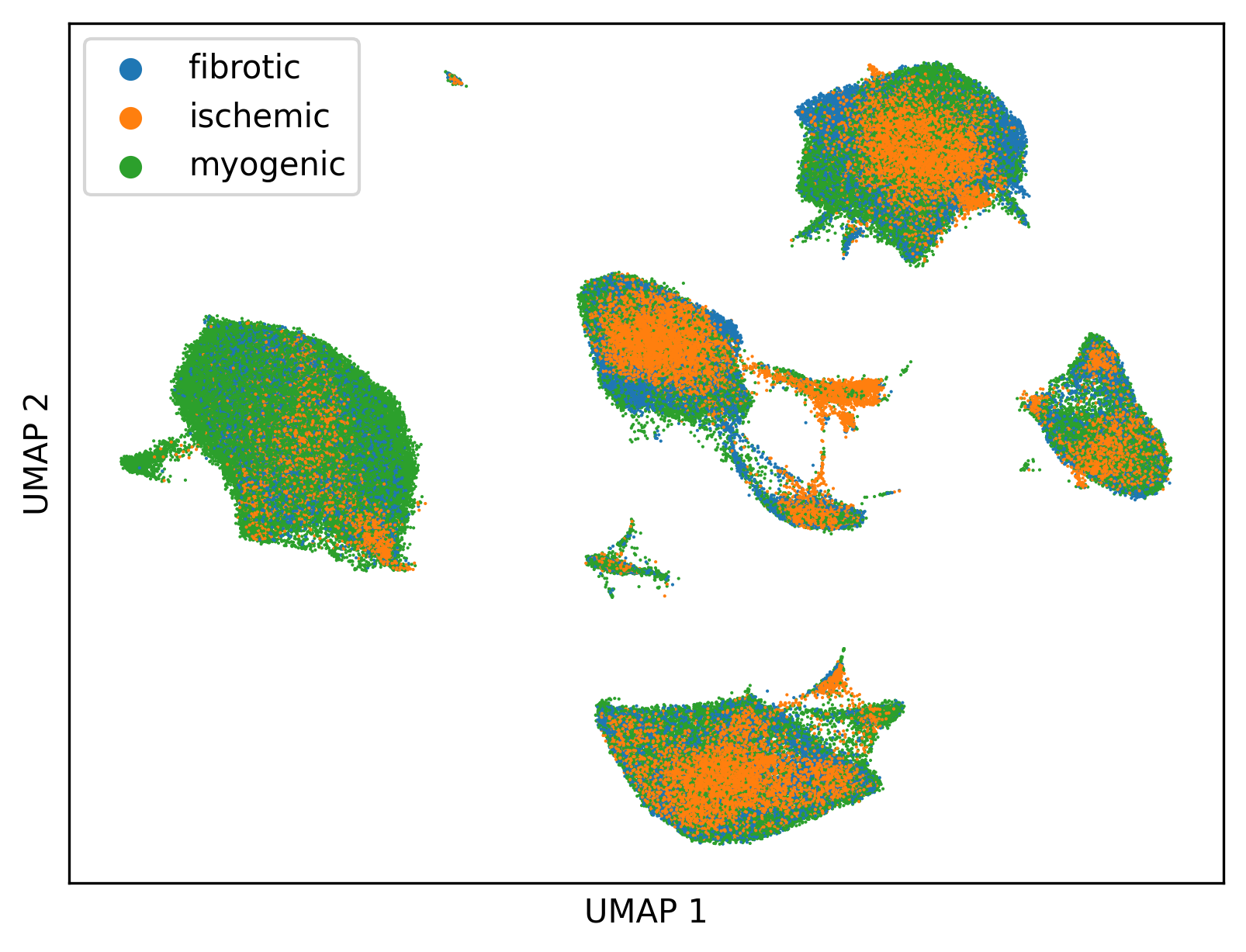} \label{fig:umap}} &
    \subfloat[Latent Space]{\includegraphics[width=0.29\linewidth]{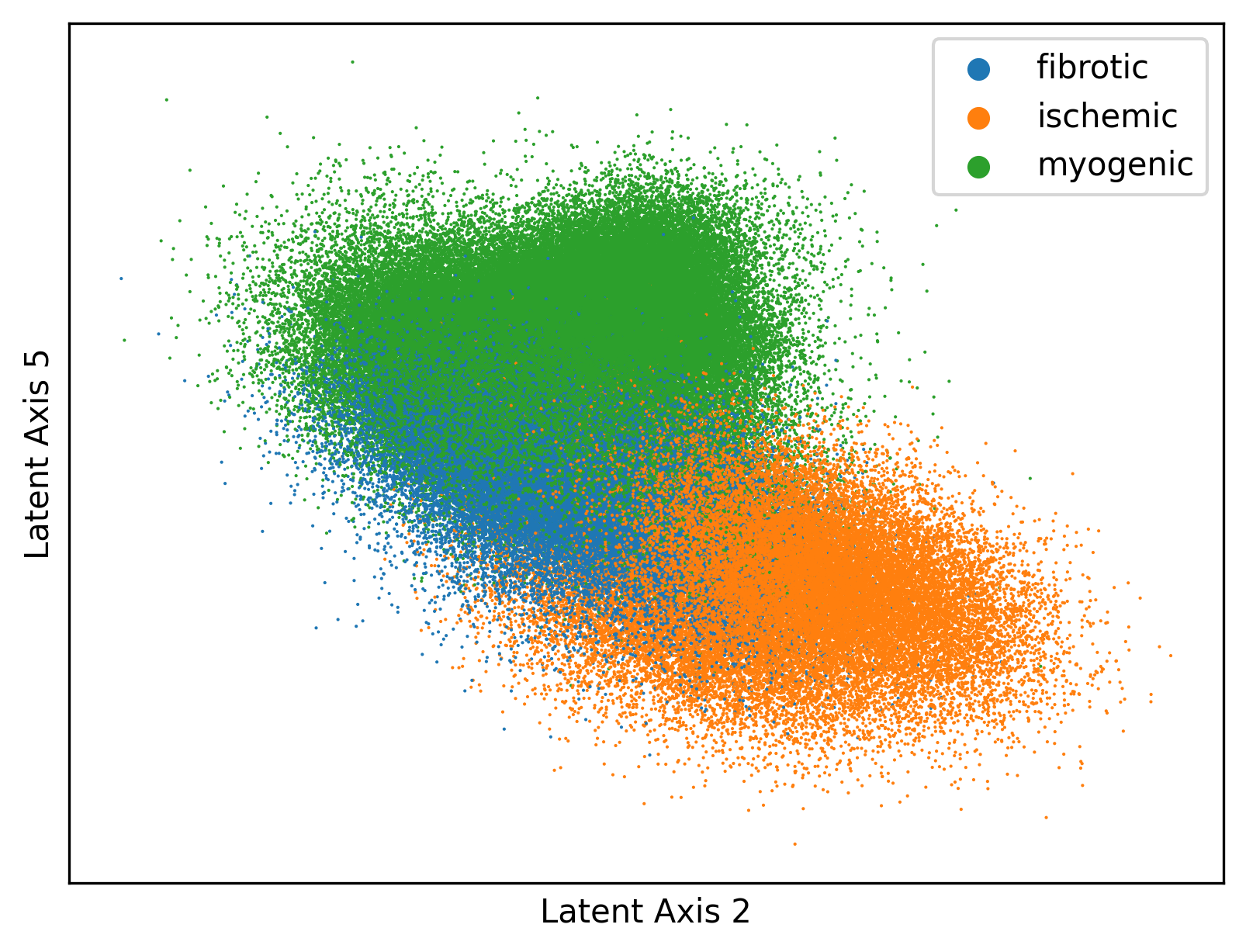} \label{fig:latent}} &
    \subfloat[Gene-Set Enrichment]{\includegraphics[width=0.40\linewidth]{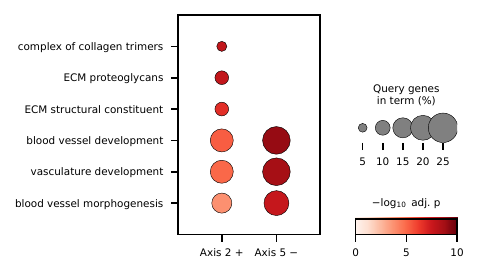} \label{fig:gene_enrichment}}
  \end{tabular}
  \caption{(a) The UMAP of the Myocardial Infarction cohort shows cells in the input space are mixed between disease states, which (b) the learned latent space separates. (c) Gene-set enrichment of genes with the largest loadings toward the ischemic samples on latent axes 2 (positive) and 5 (negative). Color shows the adjusted p-value and dot size the fraction of query genes annotated to the term.}
  \label{fig:latent_interpretability}
\end{figure}
\subsection{Interpretability of Latent Space}
\label{ssec:gene_enrich}
A UMAP of the expression data (Figure~\ref{fig:latent_interpretability}\subref{fig:umap}) groups cells by cell type and mixes the three patient groups, whereas the learned latent space separates them (Figure~\ref{fig:latent_interpretability}\subref{fig:latent}, two of the five latent axes shown).
To assess whether the latent axes, which are linear combinations of genes, correspond to biological processes, we tested the 100 genes with the largest loadings at each end of an axis for gene-set enrichment with g:Profiler \citep{kolberg2023gprofiler} ($\alpha=0.05$, \appref{app:gene_enrichment}).
Latent axis 2 separates ischemic samples from the other two groups, and its positive loadings are enriched for collagen and extracellular-matrix (ECM) terms (e.g., COL1A1, COL3A1, Figure~\ref{fig:latent_interpretability}\subref{fig:gene_enrichment}), consistent with ECM deposition after ischemic injury.
Latent axis 5 orders the samples from myogenic to fibrotic to ischemic. Its negative loadings are enriched for blood vessel development and morphogenesis (Figure~\ref{fig:latent_interpretability}\subref{fig:gene_enrichment}) and its positive loadings for sarcomere terms (\appref{app:gene_enrichment}), so the axis contrasts contractile with vascular genes.
Axis 2 is also enriched for the vascular terms because both axes shift toward the ischemic samples through shared injury-response genes, while most collagen genes are specific to axis 2 and most vascular genes to axis 5.
The two axes thus capture two processes of cardiac remodeling after myocardial infarction, ECM deposition and a shift from contractile to vascular gene programs.

\begin{figure}[t]
  \centering
  \subfloat[Approximation error during training\label{fig:error_over_iter_vs_mi_reg}]{%
    \includegraphics[width=0.49\linewidth]{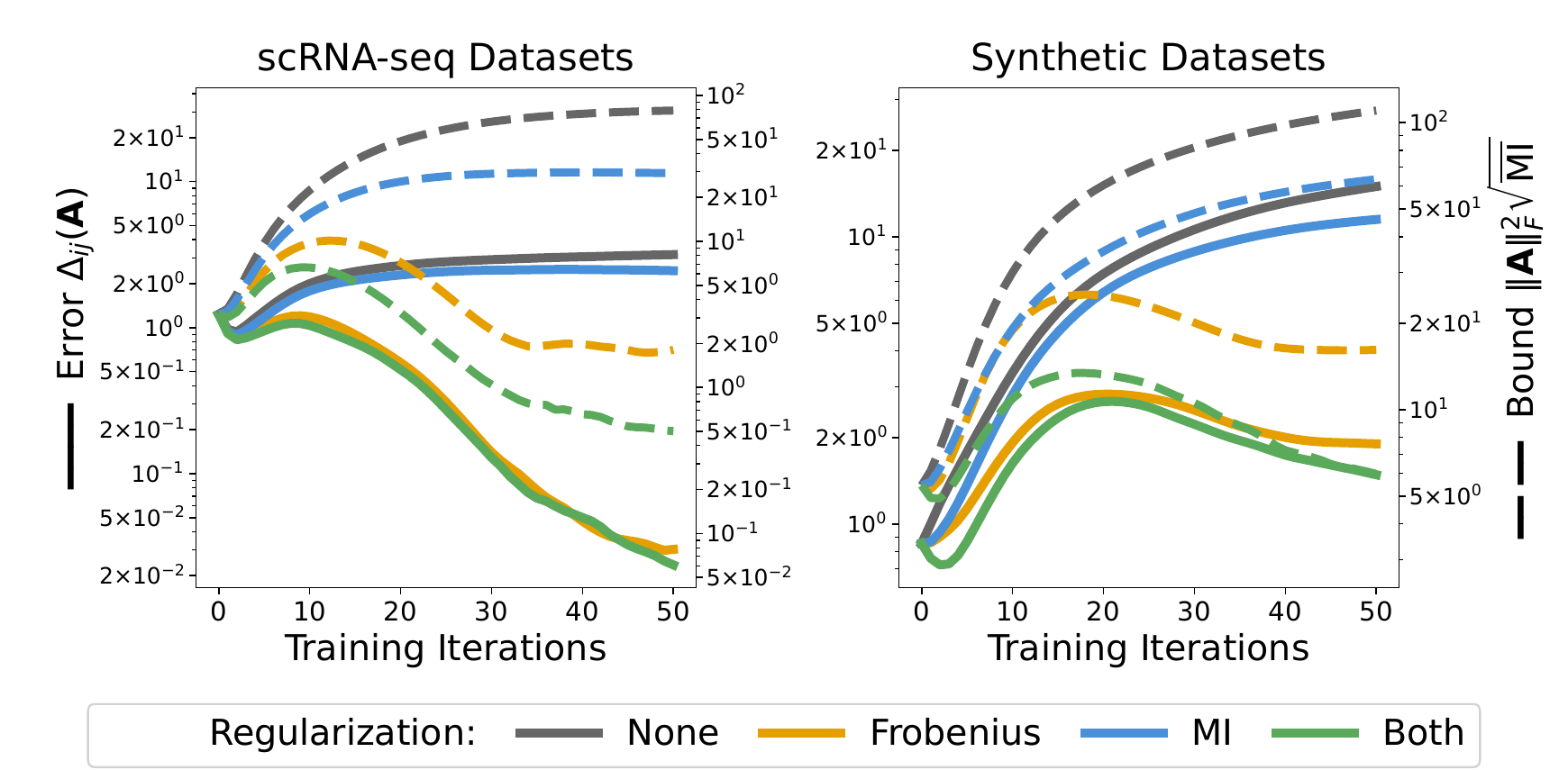}}\hfill
  \subfloat[Effective dimensionality and approximation error\label{fig:reg_redundancy}]{%
    \includegraphics[width=0.49\linewidth]{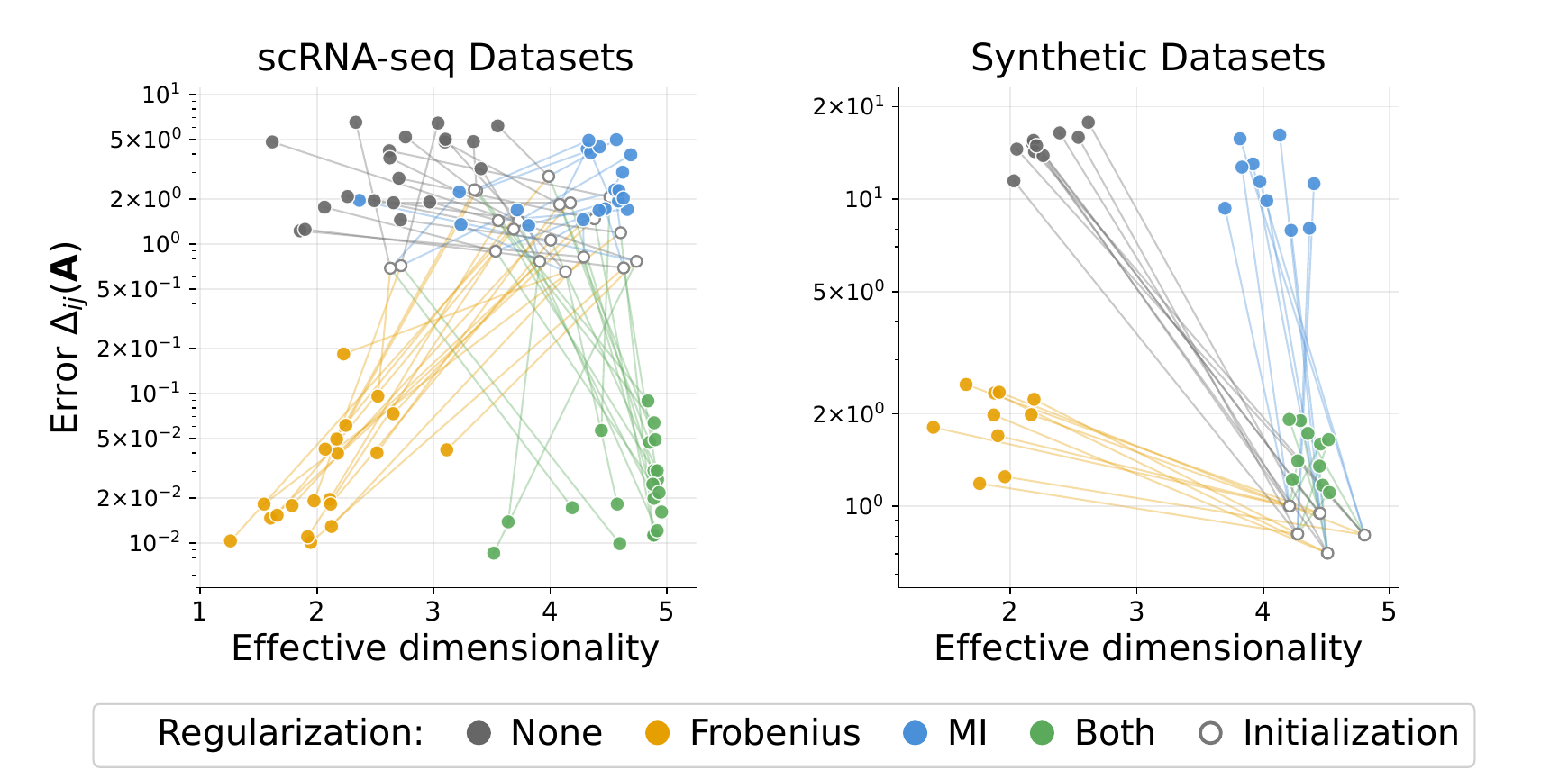}}
  \caption{(a)~The approximation error $\Delta_{ij}(\bA)$ (solid) follows the bound factors $\|\bA\|_F^2 \sqrt{\MI}$ (dashed) and is lowest when Frobenius and MI regularization are combined. (b)~Combining MI with Frobenius regularization keeps a higher effective dimensionality at an equally small error. Points are dataset splits, hollow points their initialization.}
  \label{fig:regularization_ablation}
\end{figure}
\subsection{Regularization Ablation}
The Frobenius and MI regularizers each target one factor of the bound in \autoref{th:diag_mi_bounds}, the scale of the learned map and the latent dependence. To compare their direct effect on the approximation error, we train the diagonal variant with each combination of the two at equal weights $\lambda_F = \lambda_{\MI} = 0.1$ on all datasets. Without regularization, the triplet loss increases $\|\bA\|$ to separate the classes, which keeps the approximation error high (\autoref{fig:regularization_ablation}\subref{fig:error_over_iter_vs_mi_reg}). MI regularization controls the dependence but not the scale of the latent dimensions, and Frobenius regularization the scale but not the dependence. Combining both gives the lowest error on both dataset groups, consistent with the bound (per dataset in \autoref{fig:per_dataset_fig4a}).
Frobenius regularization alone reaches a small error but correlates the latent dimensions (\autoref{fig:regularization_ablation}\subref{fig:reg_redundancy}, effective dimensionality $1.3$--$3.1$ on the scRNA-seq cohorts and $1.4$--$2.2$ on the synthetic datasets). Combined with MI regularization, the latent dimensions are nearly uncorrelated ($3.5$--$5.0$ and $4.2$--$4.5$, out of $d = 5$).

With both regularizers, the learned maps are faithful under both geometries: their diagonal and exact patient distances reach a Spearman correlation of $0.98$, compared with $0.94$ without regularization.
Evaluated with diagonal distances, regularized and unregularized maps reach the same KNN accuracy and ARI ($0.92$ vs.\ $0.91$ and $0.88$ vs.\ $0.87$), but only the regularized maps keep their ARI under exact distances ($0.91$ vs.\ $0.80$, \autoref{tab:regularization_agreement}).
The maps learned in the main benchmark are also faithful under both geometries: for a map learned with one Bures term, the patient distances computed with the other term correlate with those of the training term at $0.97$ (maps learned with the exact term) and $0.96$ (diagonal term, \autoref{tab:distance_agreement}).
We initialize $\bA$ with orthonormal rows ($\|\bA\|_F^2 = d$ instead of $\approx dD$ for a standard normal initialization), so that training starts with a small error bound.

\textbf{Hyperparameters.}
A sweep over all four hyperparameters on Myocardial Infarction shows that KNN accuracy depends mainly on the regularization weights, not on $\alpha$ or $d$ (\autoref{fig:perf_mi_reg_vs_reg}). Accuracy is highest for $\lambda_F, \lambda_{\text{MI}} \leq 10^{-2}$ and lower for $\lambda_F \geq 1$. We therefore fix $\alpha=1$ and the small $d=5$ for interpretable latent axes on all datasets, and tune $\lambda_F$ and $\lambda_{\text{MI}}$ per dataset (\autoref{fig:tuning_contours}).

\FloatBarrier
\section{Related Work}
\label{sec:related_work}
Discriminative OT approaches, such as Wasserstein Discriminant Analysis (WDA) \citep{flamary2018wasserstein} and variants of Ground Metric Learning \citep{cuturi2014ground, pmlr-v258-kuhn25a}, extend Fisher Discriminant Analysis \citep{fisher1936use} and Mahalanobis metric learning to Wasserstein geometry. They operate on discrete empirical measures, where computational cost scales cubically with support size, or quadratically with entropic regularization \citep{cuturi2013sinkhorn}.
Subspace Robust Wasserstein (SRW) \citep{paty2019subspace} and Projection Robust Wasserstein (PRW) \citep{lin2020projection} also learn low-dimensional subspaces but with an adversarial robustness objective that maximizes the transport cost, rather than the supervised discriminative objective we pursue here.
As a scalable alternative, \citet{chen2018optimal} and \citet{delon2020wasserstein} formalized a Wasserstein-type distance for GMMs by lifting transport to mixture components with the closed-form Bures-Wasserstein distance as the fixed ground metric. Our work builds on this framework by making the ground metric learnable to optimize class separation, adopting the closed-form \GBW{} distance introduced by \citet{han2023learning}, and proposing an efficient diagonal approximation. This contrasts with prior Gaussian geometric methods focused on unsupervised embedding \citep{muzellec2018generalizing}, subspace approximation \citep{muzellec2019subspace}, or using the Bures distance as a regularizer for learning a Mahalanobis metric between points \citep{cooper2023applications}.
DeepEMD \citep{zhang2020deepemd} learns a discriminative latent space with a differentiable EMD layer, but only for few-shot image classification. Non OT-based approaches like DeepSets \citep{zaheer2017deep} and Set Transformers \citep{lee2019set} use permutation-invariant set encoders to map a set to a task-specific output rather than to a distance between sets.
While these methods are trained end-to-end for one prediction task, our learned metric directly applies to multiple downstream tasks such as classification, clustering, and embedding.

\section{Limitations}
Our framework depends on representing each input distribution as a GMM, an assumption that may be inappropriate when the considered distributions are strongly non-Gaussian or poorly captured by a finite mixture in the chosen feature space. 
For single-cell data, we mitigated this by normalizing the data, fitting GMMs in PCA space, selecting the number of components by held-out likelihood, and validating the fitted GMMs in \appref{app:gmm_validation}. 
A promising direction is to replace our learned linear map with non-linear models such as Gaussian mixture variational autoencoders \citep{dilokthanakul2016deep}, which have already been applied to single-cell data \citep{xu2023graph}. Trained with our supervised objective, such models would gain expressivity but yield latent dimensions that no longer directly correspond to input features. This differs from PILOT-GM-VAE \citep{joodaki2025pilotgmvae}, where the GM-VAE is trained without labels and only fits the GMMs, on which our learned metric still improves over its fixed metric (\autoref{tab:scrna_baselines}).
A further limitation is that a single global linear map $\bA$ is shared across all components. While interpretable and efficient, it may miss component-specific structure or mix distinct local signals into shared latent axes.
Extending our ground metric to a local metric, where different components admit distinct projections, is a natural direction for future work.

While our methods show strong aggregated gains, performance is non-uniform across the benchmark. Classification and clustering gains are larger on synthetic data than on real cohorts, where our methods perform close to GGML at a substantially lower OT computation and training time. On these cohorts, our full method with component covariances also gives no consistent gain over Ours (Mean only). As GGML and Ours (Mean only) reach scores comparable to ours in several splits of the scRNA-seq cohorts, our improvements in downstream performance over these two baselines are not significant across all datasets (\appref{app:paired_tests}). Clustering performance further depends on the linkage of the hierarchical clustering (\autoref{tab:complete_linkage}).
We limited point-cloud baselines to $N{=}250$ sampled points per patient due to the cubic scaling of exact EMD (quadratic for Sinkhorn), at which their OT computation time already exceeds ours by an order of magnitude. To ensure our gains over these baselines come from the learned ground metric and not from the GMM fit, we sample these points from the fitted GMMs instead of the raw cells, so all methods share the same input. On $250$ raw cells per patient, the point-cloud baselines reach similar scores (\appref{app:raw_cells}). Nonetheless, our methods operate on the GMM parameters directly while point-cloud baselines are limited to finite samples, so comparisons are influenced by the representation of each method.

\section{Conclusion}
We introduced a scalable framework for Supervised Optimal Transport between GMMs that learns a \GBW{} distance as the ground metric between Gaussian components, extending the Mahalanobis distance to the Bures-Wasserstein manifold.
To improve scalability, we proposed a diagonal approximation and proved that its error is bounded by the mutual information of the latent variables and the Frobenius norm of the learned map, motivating a combined regularization that keeps the diagonal distances close to the exact Wasserstein geometry.
In our experiments, the diagonal variant significantly improves classification and clustering over fixed-metric GMM-based OT, performs competitively with point-cloud baselines at substantially lower OT computation time, and yields latent axes that can be interpreted as distinct biological processes.

\newpage

\begin{ack}
This work was funded as part of the Graphs4Patients Consortia by the BMBF (Federal Ministry of Education and Research).
The authors declare no competing interests.
\end{ack}

\begingroup
\small
\bibliographystyle{apalike}
\bibliography{gaussiangml}
\endgroup

\newpage
\appendix

\setcounter{section}{0}
\renewcommand{\thesection}{\Alph{section}}
\counterwithin{figure}{section}
\counterwithin{table}{section}
\setcounter{figure}{0}
\setcounter{table}{0}

%

\section{Experimental Setup}
\label{app:experimental_setup}
\label{app:gmm_details}
\subsection{Datasets}
\begin{table}[h]
\centering
\caption{Summary of the datasets used in the benchmark. Patients / dist. ($n_{\text{dist}}$) reports the number of patient-level distributions. Dim. ($n_{\text{genes}}$) reports the original feature dimension when applicable; Input Dim. ($D$) reports the dimension of the representation the methods use as input. Synthetic datasets do not have an original gene dimension and are shown as ``-''; for them, Cell types reports the total number of generating modes (signal + noise).}
\label{tab:dataset_summary}
\small
\setlength{\tabcolsep}{5pt}
\renewcommand{\arraystretch}{1.15}
\begin{tabular}{@{}l|cccccc@{}}
\toprule
Dataset & \shortstack{Size\\($n_{\text{cells}}$)} & \shortstack{Patients / dist.\\($n_{\text{dist}}$)} & \shortstack{Dim.\\($n_{\text{genes}}$)} & \shortstack{Input Dim.\\($D$)} & \shortstack{Cell\\types} & \shortstack{Disease\\states} \\
\midrule
Kidney Injury & 225177 & 77 & 31332 & 100 & 12 & 3 \\
COVID-19 & 647366 & 120 & 24677 & 100 & 18 & 3 \\
Breast Cancer & 714331 & 126 & 33145 & 100 & 10 & 2 \\
Myocardial Infarction & 191795 & 29 & 28975 & 100 & 11 & 3 \\
Synthetic (Mean+Cov) & 12000 & 40 & - & 20 & 10 & 2 \\
Synthetic (Cov only) & 12000 & 40 & - & 20 & 10 & 2 \\
\bottomrule
\end{tabular}

\end{table}

\subsection{Preprocessing, GMM Fitting and Validation}
\label{app:gmm_fitting}
\label{app:gmm_validation}
\textbf{Preprocessing.}
All scRNA-seq datasets are processed with the same Scanpy~\citep{wolf2018scanpy} pipeline, starting from the expression matrix of each published AnnData object. We normalize each cell to a total count of $10^4$, apply the $\log(1{+}x)$ transform, and compute a $D{=}100$-dimensional PCA representation on all genes. The PCA is fitted jointly on all cells of a dataset so that patients share a common coordinate system. GMMs are fitted in this PCA space. The number of PCA components is the only setting above its Scanpy default. More components retain weaker and potentially noisier signals that may still be informative for the learned ground metric.

Each patient is modeled as an independent GMM with full covariance matrices, fitted via EM in the 100-dimensional PCA space. The number of components is selected per patient from a grid of 5 to 15 components using held-out negative log-likelihood on a 50\%/50\% train-validation split of that patient's cells. This split applies only to GMM component selection and fit validation, not to the downstream patient-level benchmark, which uses separate 80\%/20\% train-test splits. Each patient thus receives its own component means, covariances, and mixture weights---no shared anchors, shrinkage estimators, or post-hoc component pooling are used.

\begin{figure}[h]
  \centering
  \subfloat[Patient-wise Train vs. validation NLL]{\includegraphics[trim=0cm 0cm 0cm 1cm, clip, width=0.95\linewidth]{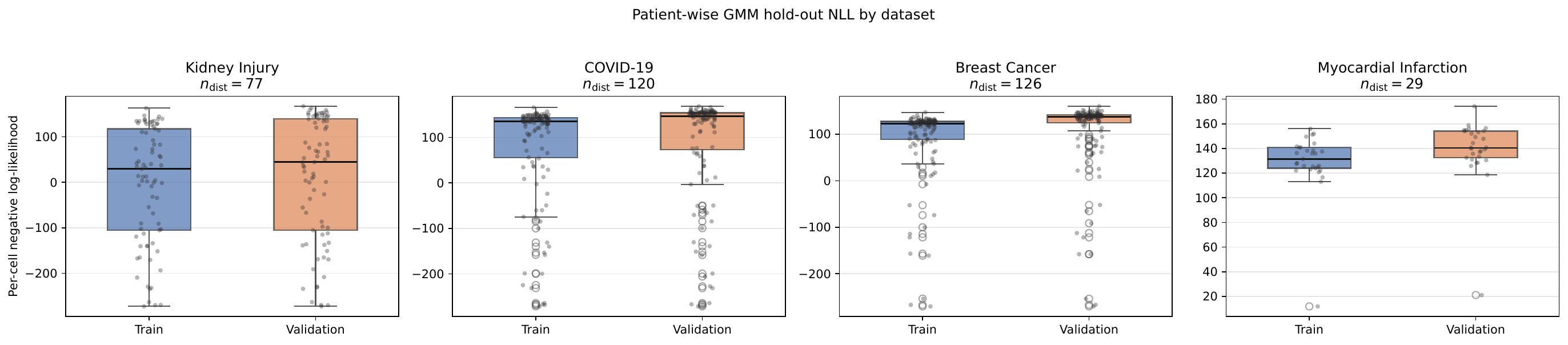}}\\
  \subfloat[Selected components per Patient-specific GMM]{\includegraphics[trim=0cm 0cm 0cm 1cm, clip, width=0.95\linewidth]{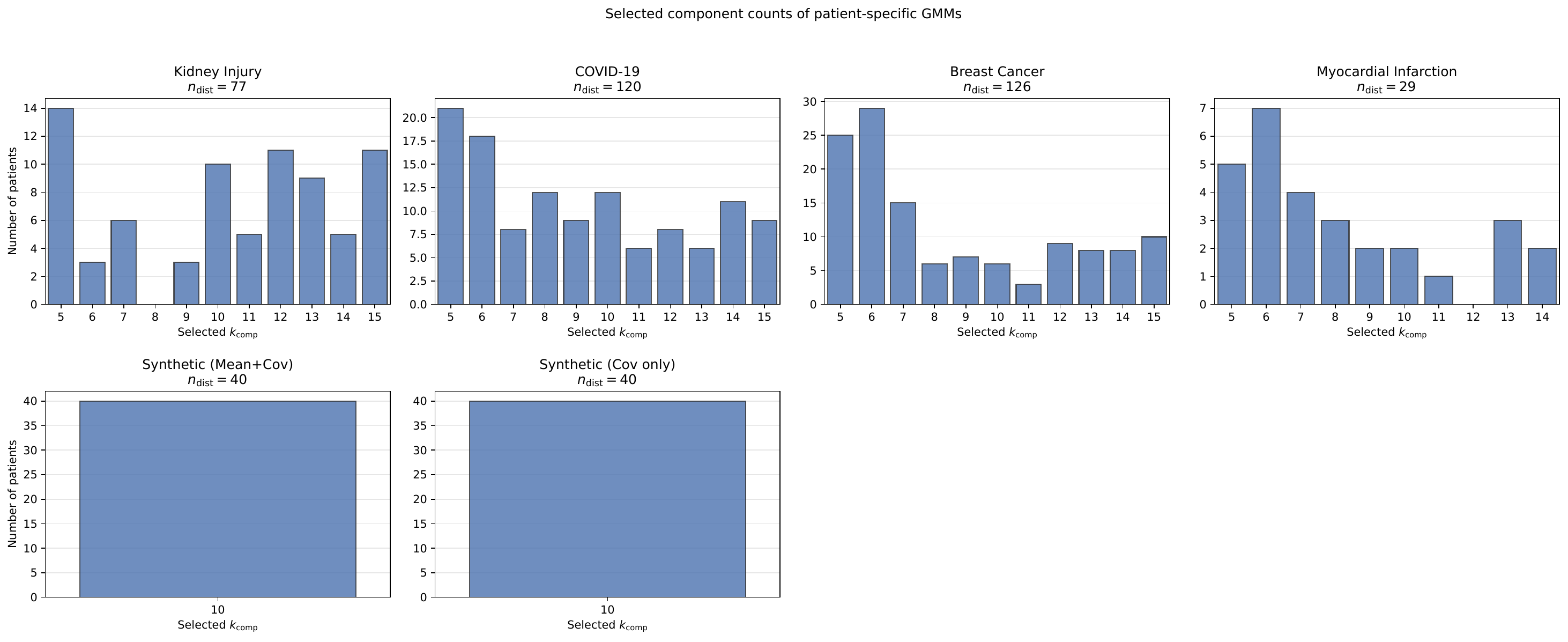}}
  \caption{GMM validation diagnostics across datasets.}
  \label{fig:gmm_holdout_nll}
\end{figure}

To verify that the fitted GMMs generalize beyond the cells used for fitting, we compare the per-cell negative log-likelihood on the training split and the held-out validation split. As shown in \autoref{fig:gmm_holdout_nll}, validation NLL remains close to training NLL across datasets, indicating limited overfitting and supporting the use of these GMMs as patient-level representations.

\textbf{Sensitivity to GMM fitting.}
To test whether the selected number of components biases the results, we regress each patient's held-out KNN accuracy, centered by its cohort mean, on its number of components across the four scRNA-seq cohorts (351 patients, 25 train-test splits). The slope is $+0.001$ per component for both variants (95\% bootstrap CI $[-0.007, 0.010]$, permutation $p = 0.73$ for Ours (Diag.) and $0.76$ for Ours (Exact)).
In a controlled analysis on Myocardial Infarction, the smallest cohort, we refit all GMMs with a fixed number of components $k$, other covariance types, PCA dimensions and covariance floors $\epsilon$, and train our methods with fixed hyperparameters (\autoref{tab:gmm_sensitivity}). The held-out log-likelihood decreases with $k$, while KNN accuracy stays between $0.87$ and $0.93$ and ARI between $0.82$ and $0.96$ across all settings. EM is initialized by k-means with 50 restarts.

\begin{table}[ht]
\centering
\caption{GMM-fitting sensitivity on Myocardial Infarction (KNN accuracy / ARI). Variants change one setting of the reference fit ($k{=}10$, full covariance, $D{=}100$, $\epsilon{=}10^{-4}$). LL: median per-patient held-out log-likelihood.}
\label{tab:gmm_sensitivity}
\footnotesize
\begin{tabular}{lccc}
\toprule
GMM fit & Ours (Exact) & Ours (Diag.) & LL \\
\midrule
$k = 5$ & 0.93 / 0.82 & 0.93 / 0.96 & $-147.5$ \\
$k = 8$ & 0.93 / 0.96 & 0.90 / 0.94 & $-150.7$ \\
$k = 10$ (reference) & 0.93 / 0.96 & 0.90 / 0.94 & $-158.6$ \\
$k = 12$ & 0.90 / 0.88 & 0.90 / 0.95 & $-164.4$ \\
$k = 15$ & 0.93 / 0.95 & 0.90 / 0.90 & $-175.0$ \\
\midrule
Diagonal covariance & 0.93 / 0.90 & 0.93 / 0.95 & \\
Low-rank covariance (rank 20) & 0.93 / 0.92 & 0.93 / 0.91 & \\
PCA dimension $D = 50$ & 0.93 / 0.93 & 0.87 / 0.95 & \\
$\epsilon = 10^{-6}$ & 0.93 / 0.96 & 0.87 / 0.90 & \\
$\epsilon = 10^{-2}$ & 0.93 / 0.96 & 0.93 / 0.95 & \\
\bottomrule
\end{tabular}
\end{table}

\subsection{Training and Hyperparameters}
\label{app:implementation}
For downstream evaluation, patients were split into five stratified random 80\%/20\% train-test splits using disease-state labels. This split is independent of the 50\%/50\% cell-level split used only for patient-specific GMM component selection.

The linear map $\bA$ is randomly initialized with orthonormal rows. We optimize the objective functions with Adam (lr $0.05$, at most 30 iterations, early stopping at gradient norm $< 10^{-6}$). The main benchmark results are for latent dimension $d{=}5$ and $\alpha=1$. Tikhonov regularization ($\epsilon{=}10^{-4}$) ensures positive definiteness of projected covariances (cf.\ \autoref{th:bounded_gradients}). For all methods that expose a random seed, the seed was set to 42.
Hyperparameters $\lambda_F \in \{10^{-4}, \ldots, 10\}$, and $\lambda_{\mathrm{MI}} \in \{10^{-4}, \ldots, 10\}$ (diagonal variant) are selected per dataset via grid search on a 2-split validation set. For each dataset, the benchmark uses the hyperparameter setting that attains the peak validation performance on this grid, shown in \autoref{fig:tuning_contours}.
When several hyperparameter combinations reach the same validation KNN accuracy, we select the one with the highest validation ARI, and remaining ties go to the first grid point, i.e.\ the smallest regularization weights. Validation performance is flat over a wide range of weights (\autoref{fig:tuning_contours}), so this rule mainly determines which of several equally performing weights is selected. All reported results use this rule. An earlier version of this paper selected by validation KNN accuracy alone and resolved ties by grid order. The additional ARI criterion makes the selection less dependent on the order of the grid.

\subsection{PILOT-GM-VAE Reproduction}
\label{app:pilot_gmvae}
We train the GM-VAE with the public implementation (\texttt{pilotgm}~0.1.1) and the hyperparameters reported by \citet{joodaki2025pilotgmvae}. The number of mixture components is set to the number of annotated cell types per cohort (\autoref{tab:dataset_summary}), the latent dimension to 50, the batch size to 32, and the number of training epochs to 50. All other hyperparameters are the package defaults, which match the published values. Following their implementation, the mean and covariance of each component of a patient's GMM are estimated from the patient's cells assigned to that component, and the mixture weights are the patient's mean posterior component probabilities. In the public implementation, the cell assignments come from a separate clustering of these posterior probabilities, so their labels do not follow the order of the components and the weights are paired with the wrong components. We match each assignment label to the component it shares most cells with, so that every component keeps its own weight. Patients are compared with the Bures-Wasserstein distance between their GMMs. Despite a fixed random seed, the GM-VAE results are not exactly reproducible and vary across reruns.

Two steps differ from their pipeline to match our benchmark protocol. We use the PCA embedding shared by all methods instead of Harmony batch correction, which can remove disease-related variation between samples. We cluster patients hierarchically, as for all other methods, instead of with Leiden clustering and its additional resolution parameter.
PILOT relies on cell-type annotations made on the full cohort, and PILOT-GM-VAE learns its components from the cells of all patients. In a supervised train-test setting, such jointly fitted representations can leak information between training and test patients. Our EM fitting uses only the cells of each patient, although the PCA representation shared by all methods is fitted jointly across the cohort.

\subsection{Software and Compute Environment}
\label{ssec:code}
Our proposed method variants are implemented in PyTorch. The processing and benchmark pipeline is implemented in Python using Snakemake for workflow management and Anndata for handling the scRNA-seq data. Baseline implementations are primarily based on scikit-learn and Python Optimal Transport (POT). The main software dependencies are available under public use licenses: PyTorch, anndata and scikit-learn (BSD-3-Clause), Snakemake and Python Optimal Transport (MIT). The method is available in the Python package ggml-ot (\url{https://github.com/DaminK/ggml-ot}), and all results can be reproduced with the Snakemake pipeline (\url{https://github.com/DaminK/Supervised-OT-between-GMMs}).

Experiments were run on a single compute node with 128 cores (AMD EPYC 7763, 3.5\,GHz) and 1\,TB RAM using a Snakemake pipeline with 8 parallel workers limited to 4 threads each. No GPU acceleration was used for any method, including baselines, to ensure a fair comparison of training times. Despite fixed random seeds and an identical software environment, the Scanpy PCA (ARPACK solver) gives slightly different embeddings on an Intel CPU, which slightly shifts the GMM fits and results. For an exact reproduction on Intel CPUs, please contact the authors for the preprocessed AnnData files with the PCA embeddings.

\newpage
\section{Extended Results}
\label{app:extended_results}

\subsection{Per-Dataset Results}
\begin{table}[ht!]
\centering
\caption{\textbf{Detailed benchmark performance per dataset.}}
\label{tab:appendix_full_results}

\newsavebox{\AppendixBenchmarkTableBox}

\newcommand{\AppendixBenchmarkSubtable}[2]{%
  \begingroup
  \let\OriginalCaption\caption
  \let\OriginalTabular\tabular
  \let\EndOriginalTabular\endtabular
  \renewenvironment{table}[1][t]{%
    \begin{subtable}{0.48\textwidth}%
    \centering
    \OriginalCaption{#2}%
  }{%
    \end{subtable}%
  }%
  \renewcommand{\caption}[2][]{}%
  \renewcommand{\label}[1]{}%
  \renewenvironment{tabular}[1]{%
    \begin{lrbox}{\AppendixBenchmarkTableBox}%
    \OriginalTabular{##1}%
  }{%
    \EndOriginalTabular
    \end{lrbox}%
    \resizebox{\linewidth}{!}{\usebox{\AppendixBenchmarkTableBox}}%
  }%
  \input{#1}
  \endgroup
}

\begingroup

\AppendixBenchmarkSubtable{tables/appendix/benchmark_table_COVID}{COVID-19}%
\hfill
\AppendixBenchmarkSubtable{tables/appendix/benchmark_table_kidney}{Kidney Injury}

\vspace{0.3cm}

\AppendixBenchmarkSubtable{tables/appendix/benchmark_table_breastcancer}{Breast Cancer}%
\hfill
\AppendixBenchmarkSubtable{tables/appendix/benchmark_table_myocardial_infarction}{Myocardial Infarction}

\vspace{0.3cm}

\AppendixBenchmarkSubtable{tables/appendix/benchmark_table_synth_recovery2_jitter}{Synthetic (Mean+Cov)}%
\hfill
\AppendixBenchmarkSubtable{tables/appendix/benchmark_table_synth_recovery2_jitter_onlycov}{Synthetic (Cov only)}

\endgroup
\end{table}

\begin{table}[ht!]
\centering
\caption{\textbf{Average- and complete-linkage clustering performance.} ARI, mean $\pm$ SD over 5 train-test splits per dataset. Both linkage criteria are evaluated on the same trained metrics.}
\label{tab:complete_linkage}
\scriptsize
\setlength{\tabcolsep}{3pt}
\renewcommand{\arraystretch}{1.1}
\resizebox{\linewidth}{!}{%
\begin{tabular}{lcccccc}
\toprule
 & \multicolumn{2}{c}{Kidney Injury} & \multicolumn{2}{c}{COVID-19} & \multicolumn{2}{c}{Breast Cancer} \\
\cmidrule(lr){2-3} \cmidrule(lr){4-5} \cmidrule(lr){6-7}
Method & Average & Complete & Average & Complete & Average & Complete \\
\midrule
\multicolumn{7}{l}{\textsc{Point Clouds}} \\
EMD ($L_2$) & $0.02 \pm 0.00$ & $-0.01 \pm 0.00$ & $0.01 \pm 0.00$ & $-0.04 \pm 0.00$ & $-0.05 \pm 0.00$ & $-0.02 \pm 0.00$ \\
EMD (Cosine) & $0.02 \pm 0.00$ & $0.15 \pm 0.00$ & $-0.01 \pm 0.00$ & $-0.03 \pm 0.00$ & $0.09 \pm 0.00$ & $0.12 \pm 0.00$ \\
Sinkhorn ($L_2$) & $0.05 \pm 0.00$ & $0.04 \pm 0.00$ & $0.07 \pm 0.00$ & $0.01 \pm 0.00$ & $-0.01 \pm 0.00$ & $-0.05 \pm 0.00$ \\
FDA & $0.06 \pm 0.13$ & $0.09 \pm 0.05$ & $-0.05 \pm 0.05$ & $-0.03 \pm 0.03$ & $0.15 \pm 0.10$ & $0.08 \pm 0.08$ \\
WDA & $0.02 \pm 0.01$ & $0.02 \pm 0.06$ & $-0.01 \pm 0.02$ & $-0.02 \pm 0.02$ & $0.02 \pm 0.06$ & $0.09 \pm 0.04$ \\
GGML & $0.73 \pm 0.18$ & $0.96 \pm 0.02$ & $0.91 \pm 0.04$ & $0.93 \pm 0.04$ & $0.83 \pm 0.08$ & $0.84 \pm 0.04$ \\
\multicolumn{7}{l}{\textsc{Weighted Centroids}} \\
EMD ($L_2$) & $0.02 \pm 0.00$ & $0.00 \pm 0.00$ & $-0.08 \pm 0.00$ & $0.04 \pm 0.00$ & $-0.05 \pm 0.00$ & $0.11 \pm 0.00$ \\
EMD (Cosine) & $0.06 \pm 0.00$ & $0.10 \pm 0.00$ & $-0.02 \pm 0.00$ & $-0.02 \pm 0.00$ & $0.18 \pm 0.00$ & $0.23 \pm 0.00$ \\
Ours (Mean only) & $0.67 \pm 0.11$ & $0.83 \pm 0.04$ & $0.92 \pm 0.04$ & $0.69 \pm 0.21$ & $0.85 \pm 0.06$ & $0.84 \pm 0.05$ \\
\multicolumn{7}{l}{\textsc{GMMs}} \\
KL-Divergence & $-0.01 \pm 0.00$ & $0.03 \pm 0.00$ & $0.01 \pm 0.00$ & $0.03 \pm 0.00$ & $0.04 \pm 0.00$ & $0.06 \pm 0.00$ \\
Bures-Wasserstein & $0.03 \pm 0.00$ & $0.03 \pm 0.00$ & $0.07 \pm 0.00$ & $0.05 \pm 0.00$ & $0.16 \pm 0.00$ & $0.25 \pm 0.00$ \\
Bures-Wasserstein (Diag.) & $0.01 \pm 0.00$ & $0.00 \pm 0.00$ & $0.02 \pm 0.00$ & $0.01 \pm 0.00$ & $0.19 \pm 0.00$ & $0.23 \pm 0.00$ \\
Ours (Exact) & $0.62 \pm 0.02$ & $0.66 \pm 0.14$ & $0.92 \pm 0.07$ & $0.82 \pm 0.17$ & $0.85 \pm 0.03$ & $0.83 \pm 0.03$ \\
Ours (Diag.) & $0.63 \pm 0.02$ & $0.90 \pm 0.07$ & $0.93 \pm 0.04$ & $0.88 \pm 0.05$ & $0.84 \pm 0.03$ & $0.83 \pm 0.03$ \\
\bottomrule
\end{tabular}}
\par\vspace{0.3cm}
\resizebox{\linewidth}{!}{%
\begin{tabular}{lcccccc}
\toprule
 & \multicolumn{2}{c}{Myocardial Infarction} & \multicolumn{2}{c}{Synthetic (Mean+Cov)} & \multicolumn{2}{c}{Synthetic (Cov only)} \\
\cmidrule(lr){2-3} \cmidrule(lr){4-5} \cmidrule(lr){6-7}
Method & Average & Complete & Average & Complete & Average & Complete \\
\midrule
\multicolumn{7}{l}{\textsc{Point Clouds}} \\
EMD ($L_2$) & $0.61 \pm 0.00$ & $0.49 \pm 0.00$ & $0.00 \pm 0.00$ & $0.00 \pm 0.00$ & $0.00 \pm 0.00$ & $0.00 \pm 0.00$ \\
EMD (Cosine) & $0.84 \pm 0.00$ & $0.48 \pm 0.00$ & $0.01 \pm 0.00$ & $-0.02 \pm 0.00$ & $0.01 \pm 0.00$ & $-0.01 \pm 0.00$ \\
Sinkhorn ($L_2$) & $0.84 \pm 0.00$ & $0.40 \pm 0.00$ & $0.00 \pm 0.00$ & $0.00 \pm 0.00$ & $0.00 \pm 0.00$ & $0.00 \pm 0.00$ \\
FDA & $0.34 \pm 0.29$ & $0.35 \pm 0.30$ & $-0.01 \pm 0.01$ & $0.05 \pm 0.07$ & $-0.01 \pm 0.01$ & $0.00 \pm 0.02$ \\
WDA & $0.65 \pm 0.09$ & $0.55 \pm 0.08$ & $0.00 \pm 0.00$ & $0.04 \pm 0.07$ & $0.00 \pm 0.00$ & $0.00 \pm 0.00$ \\
GGML & $0.83 \pm 0.15$ & $0.80 \pm 0.14$ & $0.37 \pm 0.21$ & $0.22 \pm 0.15$ & $0.16 \pm 0.21$ & $0.21 \pm 0.18$ \\
\multicolumn{7}{l}{\textsc{Weighted Centroids}} \\
EMD ($L_2$) & $0.61 \pm 0.00$ & $0.40 \pm 0.00$ & $0.00 \pm 0.00$ & $-0.02 \pm 0.00$ & $0.00 \pm 0.00$ & $-0.03 \pm 0.00$ \\
EMD (Cosine) & $0.84 \pm 0.00$ & $0.84 \pm 0.00$ & $0.00 \pm 0.00$ & $-0.02 \pm 0.00$ & $0.01 \pm 0.00$ & $0.00 \pm 0.00$ \\
Ours (Mean only) & $0.95 \pm 0.04$ & $0.90 \pm 0.12$ & $0.00 \pm 0.00$ & $0.04 \pm 0.04$ & $0.00 \pm 0.01$ & $0.02 \pm 0.03$ \\
\multicolumn{7}{l}{\textsc{GMMs}} \\
KL-Divergence & $0.04 \pm 0.00$ & $0.40 \pm 0.00$ & $0.00 \pm 0.00$ & $0.00 \pm 0.00$ & $0.00 \pm 0.00$ & $0.01 \pm 0.00$ \\
Bures-Wasserstein & $0.24 \pm 0.00$ & $0.83 \pm 0.00$ & $0.00 \pm 0.00$ & $-0.01 \pm 0.00$ & $0.00 \pm 0.00$ & $0.03 \pm 0.00$ \\
Bures-Wasserstein (Diag.) & $0.25 \pm 0.00$ & $0.32 \pm 0.00$ & $0.00 \pm 0.00$ & $0.11 \pm 0.00$ & $0.00 \pm 0.00$ & $0.08 \pm 0.00$ \\
Ours (Exact) & $0.94 \pm 0.09$ & $0.95 \pm 0.04$ & $1.00 \pm 0.00$ & $0.96 \pm 0.08$ & $1.00 \pm 0.00$ & $1.00 \pm 0.00$ \\
Ours (Diag.) & $0.96 \pm 0.04$ & $0.96 \pm 0.04$ & $1.00 \pm 0.00$ & $1.00 \pm 0.00$ & $1.00 \pm 0.00$ & $0.88 \pm 0.24$ \\
\bottomrule
\end{tabular}}
\end{table}

\subsection{Statistical Comparisons}
\label{app:paired_tests}
We compare Ours (Exact) and Ours (Diag.) with each of the 12 baselines using the 30 paired score differences from six datasets and five splits per dataset. For each metric, we apply a two-sided Wilcoxon signed-rank test to the pooled differences and fit a linear mixed-effects model (LMM) with an intercept and a random intercept per dataset, using restricted maximum likelihood and a two-sided Wald test of the fixed intercept. Holm correction is applied separately for each metric and test across the 24 comparisons. Repeated splits share training and test patients, and ARI and silhouette use all patients in each split; the Wilcoxon $p$-values may therefore be anti-conservative. The LMM accounts for dataset grouping but does not model the remaining dependence from overlapping splits. Hyperparameter tuning is not nested within the evaluation splits, which further limits the interpretation of these tests.
\begin{table}[ht!]
\centering
\caption{\textbf{Paired statistical comparisons} (all datasets). Holm-adjusted $p$-values comparing each baseline with Ours (Exact) and Ours (Diag.). Bold: $p_{\mathrm{Holm}} < 0.05$.}
\label{tab:paired_tests_all}
\subfloat[KNN\label{tab:paired_tests_all_knn}]{%
\begin{minipage}[t]{0.48\textwidth}
\centering
\scriptsize
\setlength{\tabcolsep}{1.2pt}
\renewcommand{\arraystretch}{1.1}
\resizebox{\linewidth}{!}{%
\begin{tabular}{lcccc}
\toprule
 & \multicolumn{2}{c}{Wilcoxon} & \multicolumn{2}{c}{LMM} \\
\cmidrule(lr){2-3} \cmidrule(lr){4-5}
Method & Ours (Exact) & Ours (Diag.) & Ours (Exact) & Ours (Diag.) \\
\midrule
Significant / total & 12/12 & 12/12 & 3/12 & 6/12 \\
\midrule
EMD ($L_2$) (point clouds) & \textbf{5.0e-04} & \textbf{1.2e-04} & 0.165 & 0.123 \\
EMD (Cosine) (point clouds) & \textbf{7.5e-04} & \textbf{5.0e-04} & 0.265 & 0.265 \\
Sinkhorn ($L_2$) & \textbf{2.4e-04} & \textbf{7.0e-05} & \textbf{0.029} & \textbf{0.009} \\
FDA & \textbf{1.4e-04} & \textbf{1.1e-04} & \textbf{1.7e-05} & \textbf{1.4e-06} \\
WDA & \textbf{3.9e-04} & \textbf{1.5e-04} & 0.088 & \textbf{0.030} \\
GGML & \textbf{7.5e-04} & \textbf{5.0e-04} & 0.265 & 0.250 \\
EMD ($L_2$) (weighted centroids) & \textbf{3.9e-04} & \textbf{1.5e-04} & 0.165 & 0.123 \\
EMD (Cosine) (weighted centroids) & \textbf{7.5e-04} & \textbf{5.0e-04} & 0.265 & 0.265 \\
Ours (Mean only) & \textbf{0.002} & \textbf{0.001} & 0.265 & 0.265 \\
KL-Divergence & \textbf{9.5e-05} & \textbf{5.9e-05} & \textbf{0.001} & \textbf{9.3e-05} \\
Bures-Wasserstein & \textbf{7.9e-04} & \textbf{5.0e-04} & 0.165 & \textbf{0.037} \\
Bures-Wasserstein (Diag.) & \textbf{6.9e-04} & \textbf{3.9e-04} & 0.127 & \textbf{0.039} \\
\bottomrule
\end{tabular}}
\end{minipage}}%
\hfill
\subfloat[ARI (average linkage)\label{tab:paired_tests_all_ari}]{%
\begin{minipage}[t]{0.48\textwidth}
\centering
\scriptsize
\setlength{\tabcolsep}{1.2pt}
\renewcommand{\arraystretch}{1.1}
\resizebox{\linewidth}{!}{%
\begin{tabular}{lcccc}
\toprule
 & \multicolumn{2}{c}{Wilcoxon} & \multicolumn{2}{c}{LMM} \\
\cmidrule(lr){2-3} \cmidrule(lr){4-5}
Method & Ours (Exact) & Ours (Diag.) & Ours (Exact) & Ours (Diag.) \\
\midrule
Significant / total & 12/12 & 12/12 & 10/12 & 10/12 \\
\midrule
EMD ($L_2$) (point clouds) & \textbf{3.7e-05} & \textbf{3.7e-05} & \textbf{1.6e-11} & \textbf{1.3e-12} \\
EMD (Cosine) (point clouds) & \textbf{3.7e-05} & \textbf{3.7e-05} & \textbf{1.9e-06} & \textbf{7.8e-07} \\
Sinkhorn ($L_2$) & \textbf{3.7e-05} & \textbf{3.7e-05} & \textbf{1.9e-06} & \textbf{7.8e-07} \\
FDA & \textbf{3.7e-05} & \textbf{3.7e-05} & \textbf{2.0e-19} & \textbf{1.2e-20} \\
WDA & \textbf{3.7e-05} & \textbf{3.7e-05} & \textbf{2.2e-10} & \textbf{2.8e-11} \\
GGML & \textbf{0.007} & \textbf{0.007} & 0.434 & 0.434 \\
EMD ($L_2$) (weighted centroids) & \textbf{3.7e-05} & \textbf{3.7e-05} & \textbf{2.6e-11} & \textbf{2.6e-12} \\
EMD (Cosine) (weighted centroids) & \textbf{3.7e-05} & \textbf{3.7e-05} & \textbf{3.9e-06} & \textbf{1.9e-06} \\
Ours (Mean only) & \textbf{0.014} & \textbf{0.014} & 0.434 & 0.434 \\
KL-Divergence & \textbf{3.7e-05} & \textbf{3.7e-05} & \textbf{3.0e-50} & \textbf{2.4e-51} \\
Bures-Wasserstein & \textbf{3.7e-05} & \textbf{3.7e-05} & \textbf{8.9e-29} & \textbf{2.4e-30} \\
Bures-Wasserstein (Diag.) & \textbf{3.7e-05} & \textbf{3.7e-05} & \textbf{1.6e-27} & \textbf{9.1e-29} \\
\bottomrule
\end{tabular}}
\end{minipage}}%
\par\vspace{0.3cm}
\subfloat[ARI (complete linkage)\label{tab:paired_tests_all_ari_complete}]{%
\begin{minipage}[t]{0.48\textwidth}
\centering
\scriptsize
\setlength{\tabcolsep}{1.2pt}
\renewcommand{\arraystretch}{1.1}
\resizebox{\linewidth}{!}{%
\begin{tabular}{lcccc}
\toprule
 & \multicolumn{2}{c}{Wilcoxon} & \multicolumn{2}{c}{LMM} \\
\cmidrule(lr){2-3} \cmidrule(lr){4-5}
Method & Ours (Exact) & Ours (Diag.) & Ours (Exact) & Ours (Diag.) \\
\midrule
Significant / total & 11/12 & 12/12 & 10/12 & 10/12 \\
\midrule
EMD ($L_2$) (point clouds) & \textbf{3.8e-05} & \textbf{3.8e-05} & \textbf{2.9e-21} & \textbf{1.7e-27} \\
EMD (Cosine) (point clouds) & \textbf{3.8e-05} & \textbf{3.8e-05} & \textbf{1.3e-14} & \textbf{6.0e-24} \\
Sinkhorn ($L_2$) & \textbf{3.8e-05} & \textbf{3.8e-05} & \textbf{2.7e-25} & \textbf{1.1e-43} \\
FDA & \textbf{3.8e-05} & \textbf{3.8e-05} & \textbf{1.3e-27} & \textbf{1.1e-59} \\
WDA & \textbf{3.8e-05} & \textbf{3.8e-05} & \textbf{2.0e-16} & \textbf{3.8e-21} \\
GGML & 0.056 & \textbf{0.016} & 0.314 & 0.314 \\
EMD ($L_2$) (weighted centroids) & \textbf{3.8e-05} & \textbf{3.8e-05} & \textbf{7.1e-24} & \textbf{4.3e-35} \\
EMD (Cosine) (weighted centroids) & \textbf{3.8e-05} & \textbf{3.8e-05} & \textbf{3.4e-06} & \textbf{3.1e-07} \\
Ours (Mean only) & \textbf{0.020} & \textbf{0.001} & 0.314 & 0.180 \\
KL-Divergence & \textbf{3.8e-05} & \textbf{3.8e-05} & \textbf{2.6e-26} & \textbf{8.5e-42} \\
Bures-Wasserstein & \textbf{3.8e-05} & \textbf{3.8e-05} & \textbf{1.4e-06} & \textbf{3.0e-07} \\
Bures-Wasserstein (Diag.) & \textbf{3.8e-05} & \textbf{3.8e-05} & \textbf{6.4e-42} & \textbf{4.1e-49} \\
\bottomrule
\end{tabular}}
\end{minipage}}%
\hfill
\subfloat[silhouette width\label{tab:paired_tests_all_silhouette}]{%
\begin{minipage}[t]{0.48\textwidth}
\centering
\scriptsize
\setlength{\tabcolsep}{1.2pt}
\renewcommand{\arraystretch}{1.1}
\resizebox{\linewidth}{!}{%
\begin{tabular}{lcccc}
\toprule
 & \multicolumn{2}{c}{Wilcoxon} & \multicolumn{2}{c}{LMM} \\
\cmidrule(lr){2-3} \cmidrule(lr){4-5}
Method & Ours (Exact) & Ours (Diag.) & Ours (Exact) & Ours (Diag.) \\
\midrule
Significant / total & 11/12 & 12/12 & 10/12 & 11/12 \\
\midrule
EMD ($L_2$) (point clouds) & \textbf{4.5e-08} & \textbf{4.5e-08} & \textbf{8.6e-15} & \textbf{1.4e-13} \\
EMD (Cosine) (point clouds) & \textbf{4.5e-08} & \textbf{4.5e-08} & \textbf{2.3e-16} & \textbf{1.9e-14} \\
Sinkhorn ($L_2$) & \textbf{4.5e-08} & \textbf{4.5e-08} & \textbf{5.2e-13} & \textbf{4.7e-12} \\
FDA & \textbf{4.5e-08} & \textbf{4.5e-08} & \textbf{5.5e-06} & \textbf{7.0e-07} \\
WDA & \textbf{4.5e-08} & \textbf{4.5e-08} & \textbf{1.3e-11} & \textbf{1.8e-10} \\
GGML & \textbf{0.041} & \textbf{8.2e-07} & 0.494 & \textbf{0.008} \\
EMD ($L_2$) (weighted centroids) & \textbf{4.5e-08} & \textbf{4.5e-08} & \textbf{5.4e-13} & \textbf{7.1e-13} \\
EMD (Cosine) (weighted centroids) & \textbf{4.5e-08} & \textbf{4.5e-08} & \textbf{3.3e-10} & \textbf{9.1e-11} \\
Ours (Mean only) & 0.339 & \textbf{0.041} & 0.583 & 0.494 \\
KL-Divergence & \textbf{4.5e-08} & \textbf{4.5e-08} & \textbf{0.020} & \textbf{0.008} \\
Bures-Wasserstein & \textbf{4.5e-08} & \textbf{4.5e-08} & \textbf{1.3e-05} & \textbf{1.9e-06} \\
Bures-Wasserstein (Diag.) & \textbf{4.5e-08} & \textbf{4.5e-08} & \textbf{5.3e-05} & \textbf{1.2e-05} \\
\bottomrule
\end{tabular}}
\end{minipage}}%
\end{table}

\FloatBarrier

\subsection{Single-Cell OT Methods per Cohort}
\label{app:scrna_baselines_per_dataset}
\begin{table}[h]
\centering
\caption{\textbf{scRNA-specific baselines vs.\ our learned metric per cohort.} Rows as in \autoref{tab:scrna_baselines}. Mean $\pm$ SD over the 5 train-test splits of each cohort. The ARI and silhouette width of the baselines do not vary across splits, because their fixed ground metric gives the same distances in every split and both scores use all patients of a split. OT $t$: mean OT computation time per patient pair. Bold: the better of baseline and ours.}
\label{tab:scrna_baselines_per_dataset}
\resizebox{\linewidth}{!}{
\footnotesize
\begin{tabular}{lcccccccc}
\toprule
 & \multicolumn{4}{c}{Baseline} & \multicolumn{4}{c}{Ours} \\
\cmidrule(lr){2-5} \cmidrule(lr){6-9}
Representation & KNN & ARI & Silh. & OT $t$ & KNN & ARI & Silh. & OT $t$ \\
\midrule
\multicolumn{9}{l}{\textit{COVID-19}} \\
Cell-type centroids (PILOT) & $0.77 \pm 0.06$ & $0.12 \pm 0.00$ & $-0.00 \pm 0.00$ & $1.3\,ms$ & $0.77 \pm 0.06$ & $\mathbf{0.20 \pm 0.03}$ & $\mathbf{0.07 \pm 0.01}$ & $\mathbf{1.1\,ms}$ \\
GMM means, EM (QOT-Cosine) & $0.88 \pm 0.07$ & $-0.02 \pm 0.00$ & $-0.01 \pm 0.00$ & $0.4\,ms$ & $\mathbf{0.93 \pm 0.05}$ & $\mathbf{0.92 \pm 0.04}$ & $\mathbf{0.50 \pm 0.01}$ & $0.4\,ms$ \\
GMMs, EM (QOT-Full) & $0.83 \pm 0.04$ & $0.07 \pm 0.00$ & $-0.11 \pm 0.00$ & $8.5\,ms$ & $\mathbf{0.94 \pm 0.04}$ & $\mathbf{0.93 \pm 0.04}$ & $\mathbf{0.44 \pm 0.01}$ & $\mathbf{0.8\,ms}$ \\
GMMs, GM-VAE (PILOT-GM-VAE) & $0.87 \pm 0.07$ & $0.10 \pm 0.00$ & $-0.02 \pm 0.00$ & $46.0\,ms$ & $\mathbf{0.95 \pm 0.04}$ & $\mathbf{0.95 \pm 0.04}$ & $\mathbf{0.40 \pm 0.01}$ & $\mathbf{1.1\,ms}$ \\
\midrule
\multicolumn{9}{l}{\textit{Kidney Injury}} \\
Cell-type centroids (PILOT) & $\mathbf{0.70 \pm 0.11}$ & $0.01 \pm 0.00$ & $\mathbf{0.02 \pm 0.00}$ & $0.7\,ms$ & $0.62 \pm 0.08$ & $\mathbf{0.04 \pm 0.04}$ & $0.01 \pm 0.01$ & $\mathbf{0.5\,ms}$ \\
GMM means, EM (QOT-Cosine) & $0.75 \pm 0.08$ & $0.06 \pm 0.00$ & $0.08 \pm 0.00$ & $0.5\,ms$ & $\mathbf{0.91 \pm 0.06}$ & $\mathbf{0.67 \pm 0.11}$ & $\mathbf{0.46 \pm 0.04}$ & $0.5\,ms$ \\
GMMs, EM (QOT-Full) & $0.75 \pm 0.12$ & $0.03 \pm 0.00$ & $0.02 \pm 0.00$ & $10.0\,ms$ & $\mathbf{0.94 \pm 0.04}$ & $\mathbf{0.63 \pm 0.02}$ & $\mathbf{0.45 \pm 0.01}$ & $\mathbf{0.7\,ms}$ \\
GMMs, GM-VAE (PILOT-GM-VAE) & $0.79 \pm 0.10$ & $0.02 \pm 0.00$ & $0.05 \pm 0.00$ & $35.0\,ms$ & $\mathbf{0.93 \pm 0.02}$ & $\mathbf{0.68 \pm 0.09}$ & $\mathbf{0.26 \pm 0.01}$ & $\mathbf{1.0\,ms}$ \\
\midrule
\multicolumn{9}{l}{\textit{Breast Cancer}} \\
Cell-type centroids (PILOT) & $0.79 \pm 0.05$ & $0.01 \pm 0.00$ & $0.14 \pm 0.00$ & $0.7\,ms$ & $\mathbf{0.82 \pm 0.05}$ & $\mathbf{0.04 \pm 0.00}$ & $\mathbf{0.26 \pm 0.01}$ & $\mathbf{0.5\,ms}$ \\
GMM means, EM (QOT-Cosine) & $0.83 \pm 0.05$ & $0.18 \pm 0.00$ & $0.14 \pm 0.00$ & $0.5\,ms$ & $\mathbf{0.85 \pm 0.06}$ & $\mathbf{0.85 \pm 0.06}$ & $\mathbf{0.42 \pm 0.01}$ & $0.5\,ms$ \\
GMMs, EM (QOT-Full) & $0.82 \pm 0.05$ & $0.16 \pm 0.00$ & $0.16 \pm 0.00$ & $13.4\,ms$ & $\mathbf{0.86 \pm 0.05}$ & $\mathbf{0.84 \pm 0.03}$ & $\mathbf{0.47 \pm 0.01}$ & $\mathbf{0.9\,ms}$ \\
GMMs, GM-VAE (PILOT-GM-VAE) & $0.84 \pm 0.03$ & $-0.01 \pm 0.00$ & $0.13 \pm 0.00$ & $24.6\,ms$ & $\mathbf{0.85 \pm 0.06}$ & $\mathbf{0.37 \pm 0.30}$ & $\mathbf{0.23 \pm 0.01}$ & $\mathbf{1.4\,ms}$ \\
\midrule
\multicolumn{9}{l}{\textit{Myocardial Infarction}} \\
Cell-type centroids (PILOT) & $0.67 \pm 0.11$ & $0.25 \pm 0.00$ & $0.10 \pm 0.00$ & $1.0\,ms$ & $\mathbf{0.70 \pm 0.12}$ & $\mathbf{0.44 \pm 0.03}$ & $\mathbf{0.25 \pm 0.02}$ & $\mathbf{0.5\,ms}$ \\
GMM means, EM (QOT-Cosine) & $0.93 \pm 0.08$ & $0.84 \pm 0.00$ & $0.37 \pm 0.00$ & $0.4\,ms$ & $0.93 \pm 0.08$ & $\mathbf{0.95 \pm 0.04}$ & $\mathbf{0.52 \pm 0.02}$ & $0.4\,ms$ \\
GMMs, EM (QOT-Full) & $0.93 \pm 0.08$ & $0.24 \pm 0.00$ & $0.29 \pm 0.00$ & $9.0\,ms$ & $0.93 \pm 0.08$ & $\mathbf{0.96 \pm 0.04}$ & $\mathbf{0.54 \pm 0.02}$ & $\mathbf{0.7\,ms}$ \\
GMMs, GM-VAE (PILOT-GM-VAE) & $0.83 \pm 0.11$ & $0.04 \pm 0.00$ & $0.25 \pm 0.00$ & $22.1\,ms$ & $\mathbf{0.90 \pm 0.13}$ & $\mathbf{0.92 \pm 0.08}$ & $\mathbf{0.46 \pm 0.03}$ & $\mathbf{0.9\,ms}$ \\
\bottomrule
\end{tabular}

}
\end{table}

\subsection{Computation Time}
\label{app:latent_dim_ablation}

\begin{figure}[H]
  \centering
  \subfloat[Training time vs cohort size]{\includegraphics[trim=0.0cm 0cm 0.cm 0cm, clip, height=0.25\linewidth]{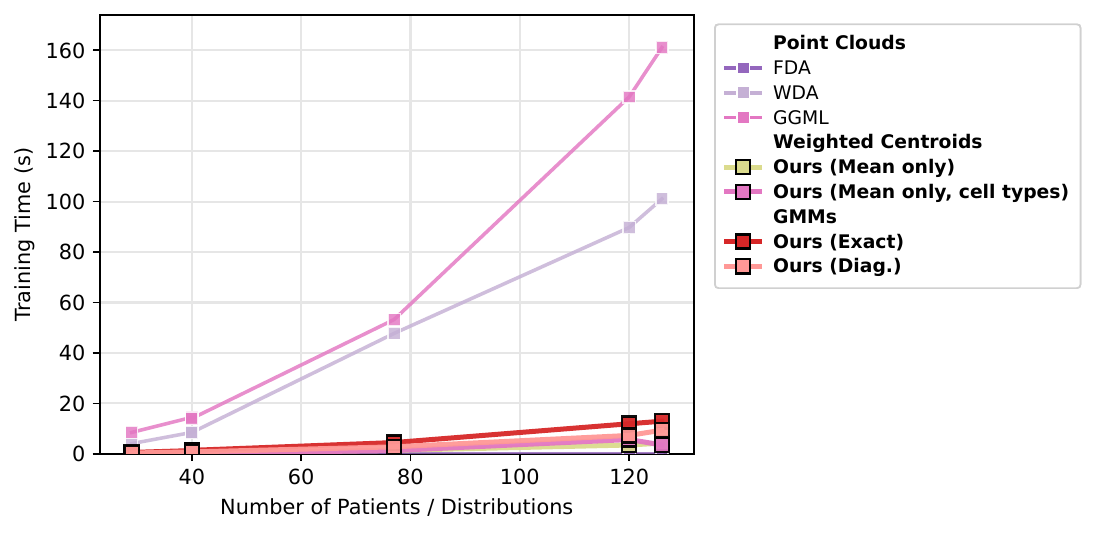}\label{fig:train_time_vs_patients_main}}\hfill
  \subfloat[Training time vs $d$]{\includegraphics[trim=0.0cm 0cm 0.cm 0cm, clip, height=0.25\linewidth]{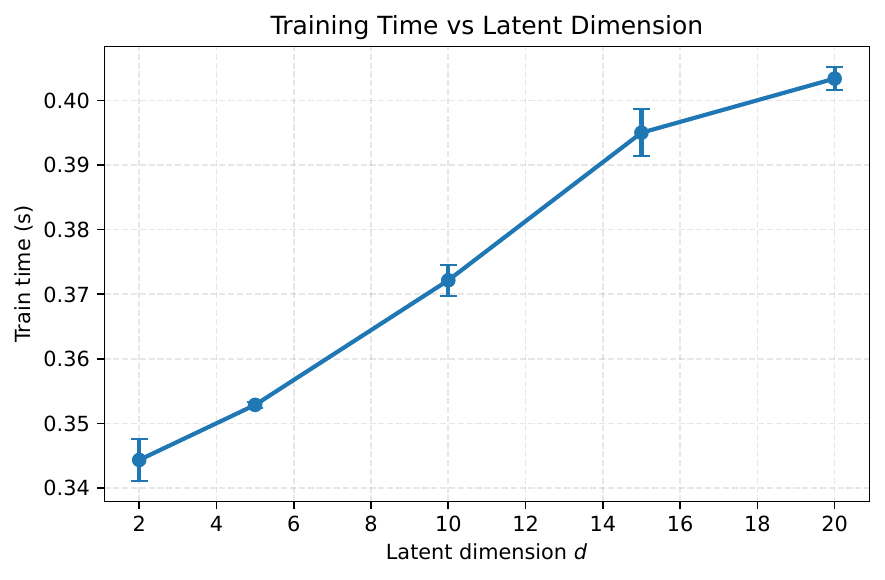}}%
  \caption{(a) Across methods, training time as a function of cohort size shows the steep scaling of empirical OT baselines (WDA, GGML) compared with our GMM-based approach. (b) On Myocardial Infarction, training time per epoch of the best configuration for each latent dimension $d \in \{2,5,10,15,20\}$ rises from $0.34$ to $0.40$\,s.}
  \label{fig:latent_dim_ablation_fig}
\end{figure}

\paragraph{End-to-end runtime.}
\label{app:runtime}
\autoref{tab:runtime} reports wall-clock times on the four scRNA-seq cohorts. We charge point-cloud methods only for PCA, and GMM methods for PCA and GMM fitting. Ours (Diag.) is $2.9$--$3.2\times$ faster end to end than point-cloud GGML on the three larger cohorts and about twice as slow on Myocardial Infarction, where GMM fitting dominates.

\begin{table}[ht]
\centering
\caption{Wall-clock time (h:mm) of the pipeline jobs of the main benchmark. Training and evaluation cover all five train-test splits.}
\label{tab:runtime}
\footnotesize
\begin{tabular}{lcccc}
\toprule
 & Myocardial Inf. & Kidney Injury & COVID-19 & Breast Cancer \\
\midrule
PCA (all methods) & 0:06 & 0:06 & 0:19 & 0:18 \\
GMM fitting (GMM methods) & 0:46 & 0:33 & 1:32 & 1:51 \\
\midrule
\multicolumn{5}{l}{\textit{Training and evaluation}} \\
GGML (point clouds) & 0:23 & 2:21 & 6:09 & 7:07 \\
Ours (Exact) & 0:02 & 0:12 & 0:31 & 0:34 \\
Ours (Diag.) & 0:01 & 0:08 & 0:19 & 0:25 \\
\midrule
\multicolumn{5}{l}{\textit{End to end}} \\
GGML (point clouds) & 0:28 & 2:26 & 6:28 & 7:25 \\
Ours (Exact) & 0:54 & 0:51 & 2:22 & 2:44 \\
Ours (Diag.) & 0:53 & 0:46 & 2:10 & 2:34 \\
\bottomrule
\end{tabular}
\end{table}

\subsection{Point-Cloud Baselines on Raw Cells}
\label{app:raw_cells}
In the main benchmark, the point clouds of the point-cloud baselines are $N{=}250$ points sampled from each patient's fitted GMM. \autoref{tab:raw_cells} repeats these methods on $250$ randomly sampled cells per patient, with the same train-test splits and settings. Mean KNN accuracy changes by at most $0.03$ per method. GGML, the strongest point-cloud baseline, reaches $0.89$ KNN accuracy on raw cells instead of $0.86$, and its ARI and silhouette width remain unchanged within $0.01$.
\begin{table}[h]
\centering
\caption{\textbf{Point-cloud baselines on GMM-sampled points and on raw cells.} $N{=}250$ points per patient, sampled from the patient's fitted GMM as in the main benchmark or from the patient's cells. Mean $\pm$ SD over four scRNA-seq cohorts with five train-test splits.}
\label{tab:raw_cells}
\footnotesize
\begin{tabular}{lcccccc}
\toprule
 & \multicolumn{3}{c}{GMM-sampled points} & \multicolumn{3}{c}{Raw cells} \\
\cmidrule(lr){2-4} \cmidrule(lr){5-7}
Method & KNN & ARI & Silh. & KNN & ARI & Silh. \\
\midrule
EMD ($L_2$) & $0.83 \pm 0.07$ & $0.15 \pm 0.28$ & $0.06 \pm 0.07$ & $0.83 \pm 0.09$ & $0.14 \pm 0.27$ & $0.06 \pm 0.06$ \\
EMD (Cosine) & $0.87 \pm 0.08$ & $0.24 \pm 0.36$ & $0.10 \pm 0.10$ & $0.85 \pm 0.09$ & $0.15 \pm 0.29$ & $0.10 \pm 0.10$ \\
Sinkhorn ($L_2$) & $0.74 \pm 0.09$ & $0.24 \pm 0.36$ & $0.02 \pm 0.05$ & $0.75 \pm 0.10$ & $0.16 \pm 0.25$ & $0.02 \pm 0.05$ \\
FDA & $0.67 \pm 0.14$ & $0.12 \pm 0.21$ & $0.05 \pm 0.14$ & $0.69 \pm 0.09$ & $0.07 \pm 0.19$ & $0.05 \pm 0.14$ \\
WDA & $0.78 \pm 0.13$ & $0.17 \pm 0.29$ & $0.09 \pm 0.12$ & $0.81 \pm 0.12$ & $0.16 \pm 0.27$ & $0.09 \pm 0.12$ \\
GGML & $0.86 \pm 0.10$ & $0.83 \pm 0.13$ & $0.43 \pm 0.06$ & $0.89 \pm 0.07$ & $0.84 \pm 0.13$ & $0.43 \pm 0.05$ \\
\bottomrule
\end{tabular}

\end{table}
\FloatBarrier

\newlength{\qualcellht}
\setlength{\qualcellht}{0.065\textheight}
\newcommand{\QualCluster}[1]{\includegraphics[trim=0cm 0cm 0cm 1cm, clip, height=\qualcellht]{#1}}
\newcommand{\QualEmbed}[1]{\includegraphics[trim=0cm 0.2cm 0cm 0.4cm, clip, height=\qualcellht]{#1}}
\newcommand{\QualCell}[2]{
  \QualCluster{figures/clustermaps/#1/#2/split_00/clustermap.pdf}\,%
  \QualEmbed{figures/clustermaps/#1/#2/split_00/embedding.pdf}%
}

\newcommand{\QualGroup}[2]{
  \smash{\raisebox{#1}{\rotatebox[origin=c]{90}{\textsc{#2}}}}%
}
\newcommand{\QualPage}[8]{%
\begin{figure*}[p]
  \centering
  \setlength{\tabcolsep}{1pt}
  \renewcommand{\arraystretch}{0.6}
  \scriptsize
  \begin{tabular}{@{}c r|c|c|c@{}}
    & & \textbf{#4} & \textbf{#5} & \textbf{#6} \\
    \midrule
    \QualGroup{-1.5\qualcellht}{Anisotropic (GMMs)}
    & \textbf{Ours (Diag.)} & \QualCell{#1}{GMM_DiagBures} & \QualCell{#2}{GMM_DiagBures} & \QualCell{#3}{GMM_DiagBures} \\[1pt]
    & \textbf{Ours (Exact)} & \QualCell{#1}{GMM_FullBures} & \QualCell{#2}{GMM_FullBures} & \QualCell{#3}{GMM_FullBures} \\[1pt]
    & Bures-Wasserstein & \QualCell{#1}{GMM_euclidean} & \QualCell{#2}{GMM_euclidean} & \QualCell{#3}{GMM_euclidean} \\[1pt]
    & KL-Divergence & \QualCell{#1}{GMM_KL_divergence} & \QualCell{#2}{GMM_KL_divergence} & \QualCell{#3}{GMM_KL_divergence} \\
    \midrule
    \QualGroup{-1.0\qualcellht}{Isotropic (Weighted)}
    & \textbf{Ours (Mean only)} & \QualCell{#1}{GMM_means_only} & \QualCell{#2}{GMM_means_only} & \QualCell{#3}{GMM_means_only} \\[1pt]
    & EMD ($L_2$) & \QualCell{#1}{Centroid_euclidean} & \QualCell{#2}{Centroid_euclidean} & \QualCell{#3}{Centroid_euclidean} \\[1pt]
    & EMD (Cosine) & \QualCell{#1}{Centroid_cosine} & \QualCell{#2}{Centroid_cosine} & \QualCell{#3}{Centroid_cosine} \\
    \midrule
    \QualGroup{-2.0\qualcellht}{Isotropic (Uniform)}
    & EMD ($L_2$) & \QualCell{#1}{Empirical_euclidean} & \QualCell{#2}{Empirical_euclidean} & \QualCell{#3}{Empirical_euclidean} \\[1pt]
    & EMD (Cosine) & \QualCell{#1}{Empirical_cosine} & \QualCell{#2}{Empirical_cosine} & \QualCell{#3}{Empirical_cosine} \\[1pt]
    & WDA & \QualCell{#1}{WDA} & \QualCell{#2}{WDA} & \QualCell{#3}{WDA} \\[1pt]
    & FDA & \QualCell{#1}{FDA} & \QualCell{#2}{FDA} & \QualCell{#3}{FDA} \\[1pt]
    & GGML & \QualCell{#1}{Empirical_GML} & \QualCell{#2}{Empirical_GML} & \QualCell{#3}{Empirical_GML} \\
  \end{tabular}
  \caption{Extended clustermaps and embeddings across all methods on #8. Each cell shows the hierarchical clustermap (left) and UMAP embedding (right) of patient-level distances for split~00. Methods are grouped as in \autoref{tab:main_results}; our methods (\textbf{bold}) appear first.}
  \label{fig:appendix_qualitative_#7}
\end{figure*}
}

\FloatBarrier
\subsection{Extended Clustermaps and Embeddings}
\label{app:qualitative_comparisons}
\QualPage{COVID}{kidney}{breastcancer}{COVID-19}{Kidney Injury}{Breast Cancer}{page1}{datasets 1--3}
\QualPage{myocardial_infarction}{synth_recovery2_jitter}{synth_recovery2_jitter_onlycov}{Myocardial Infarction}{Synthetic (Mean+Cov)}{Synthetic (Cov only)}{page2}{datasets 4--6 (continued)}
\FloatBarrier

\subsection{Gene-Set Enrichment}
\label{app:gene_enrichment}
\begin{figure}[h]
  \centering
  \includegraphics[width=0.8\linewidth]{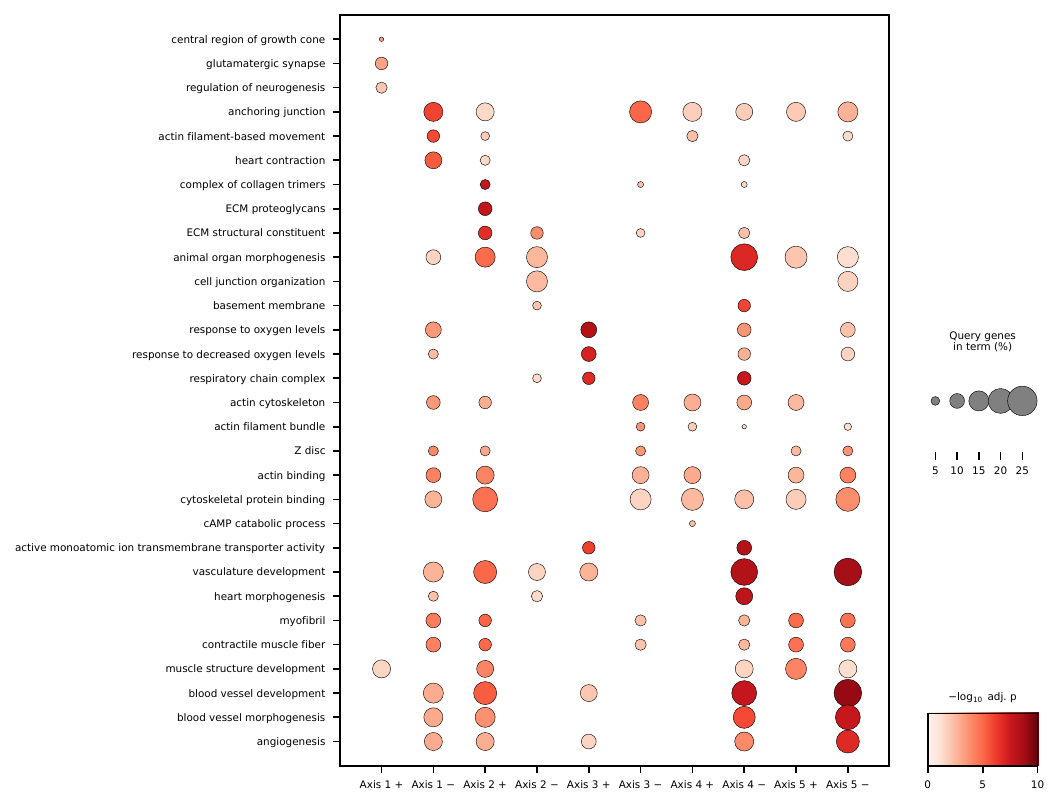}
  \caption{Gene-set enrichment for both ends of all five latent axes on the Myocardial Infarction cohort. Each axis end shows its three terms with the smallest p-values that are not already shown for an earlier end. Color shows the adjusted p-value and dot size the fraction of query genes annotated to the term.}
  \label{fig:enrichment_all_axes}
\end{figure}

We analyse the Ours (Diag.) map of split 0 ($d=5$, $\lambda_F=\lambda_{\MI}=10^{-4}$, trained on 23 of the 29 patients), the first split with the highest test KNN accuracy. The plots include cells from all 29 patients. The gene loadings of a latent axis are the corresponding row of $\bA$, mapped from the PCA embedding back to gene space with the PCA loadings. For each axis, we rank genes separately by their positive and by their negative loadings, since a ranking by absolute loading mixes genes that shift the axis in opposite directions. The 100 genes with the largest positive and the 100 genes with the largest negative loadings are tested as ordered queries with g:Profiler \citep{kolberg2023gprofiler} against GO (biological process, cellular component, molecular function), Reactome, and WikiPathways for \textit{Homo sapiens}, with g:SCS multiple-testing correction at $\alpha=0.05$. Broad terms such as ``developmental process'' rank first for most axes, so terms annotated to more than 1000 genes are removed after testing. This does not change the p-values of the remaining terms. We show latent axes 2 and 5 in the main text because the patient groups separate most clearly along them. \autoref{fig:latent_interpretability} shows the three remaining terms with the smallest p-values for the axis ends toward the ischemic samples. The positive loadings of latent axis 5 are enriched for myofibril and sarcomere terms (TCAP, NRAP, MYL2, CRYAB). The negative loadings of latent axis 2 are enriched for extracellular-matrix structural constituents and basement membrane (ELN, FBN1, LAMA2, TNXB, DCN), in contrast to the fibrillar collagens of its positive loadings. \autoref{fig:enrichment_all_axes} shows the three terms with the smallest p-values for both ends of all five latent axes.

\clearpage

\section{Extended Ablations}
\label{app:extended_ablations}

\subsection{Hyperparameter Sensitivity and Tuning}
\label{app:hyperparameter_sensitivity}

\begin{figure}[H]
\center
\includegraphics[trim=0cm 0.4cm 0.cm 0.cm, clip, width=0.6\linewidth]{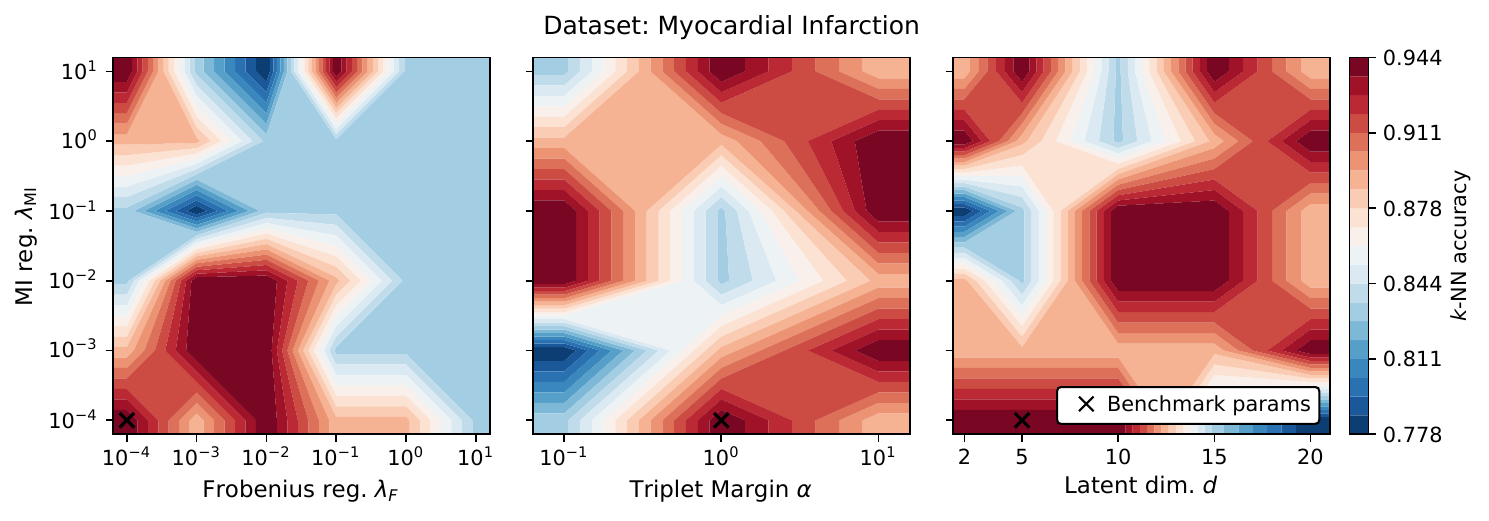}
\caption{Hyperparameter sensitivity of $k$-NN accuracy on Myocardial Infarction. Each panel varies two hyperparameters, with the others at the benchmark values ($\times$). Accuracy is highest for $\lambda_F, \lambda_{\text{MI}} \leq 10^{-2}$, lower for $\lambda_F \geq 1$, and shows no consistent trend with $\alpha$ or $d$. With 18 test predictions (3 splits of 6 patients), one misclassified patient changes the accuracy by $0.056$.}
\label{fig:perf_mi_reg_vs_reg}
\end{figure}
\begin{figure}[H]
  \centering
  \subfloat[COVID-19]{\includegraphics[trim=0.0cm 0cm 0.cm 0cm, clip, width=0.199\linewidth]{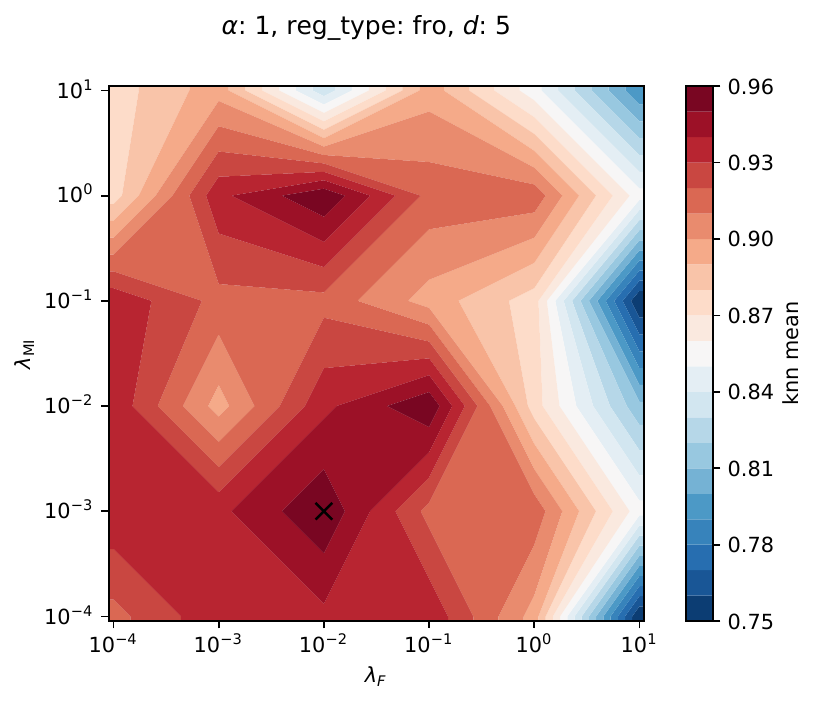}}%
  \subfloat[Kidney Injury]{\includegraphics[trim=0.0cm 0cm 0.cm 0cm, clip, width=0.199\linewidth]{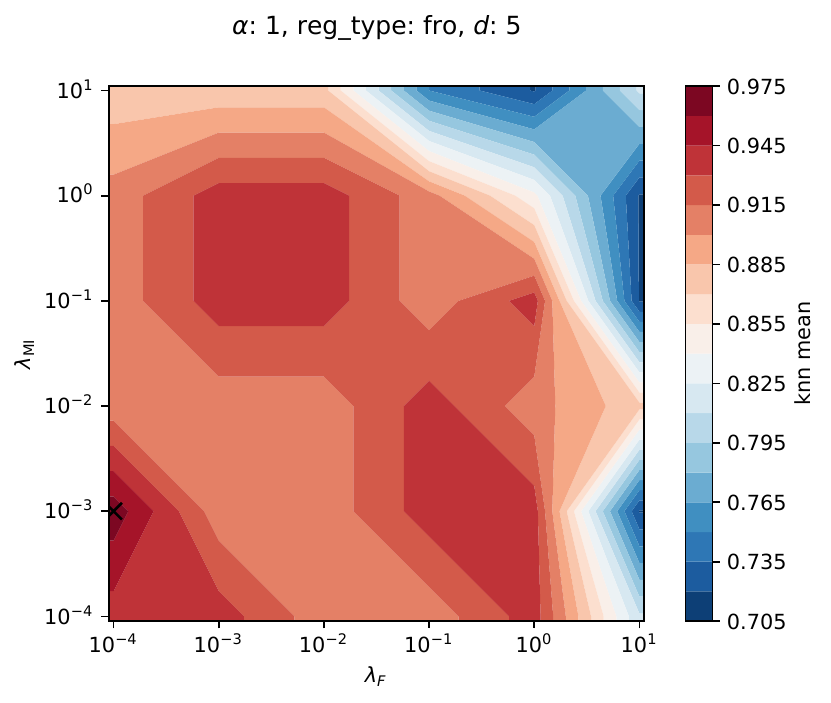}}%
  \subfloat[Breast Cancer]{\includegraphics[trim=0.0cm 0cm 0.cm 0cm, clip, width=0.199\linewidth]{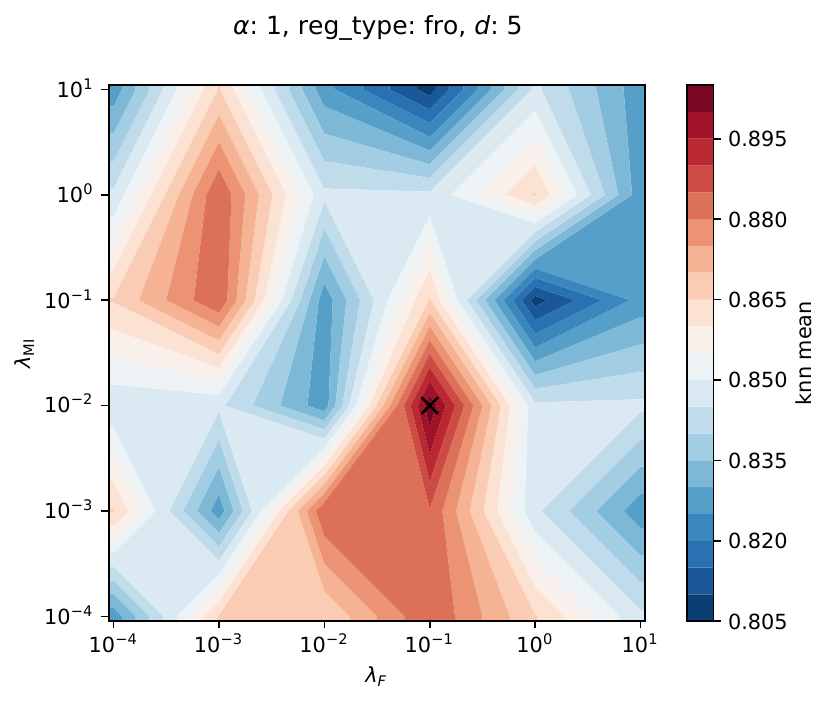}}%
  \subfloat[Synthetic (Mean \& Cov)]{\includegraphics[trim=0.0cm 0cm 0.cm 0cm, clip, width=0.199\linewidth]{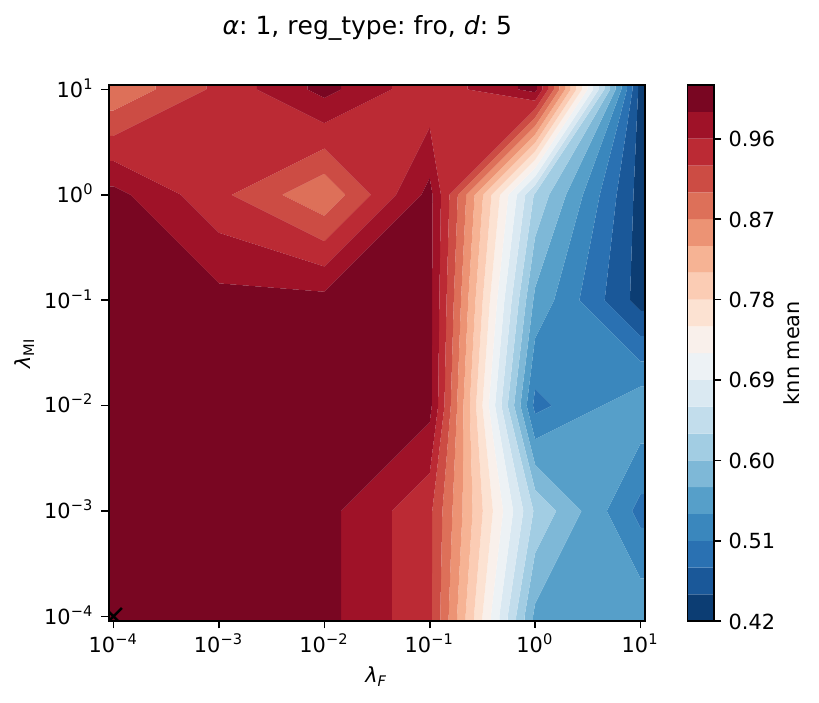}}%
  \subfloat[Synthetic (Cov only)]{\includegraphics[trim=0.0cm 0cm 0.cm 0cm, clip, width=0.199\linewidth]{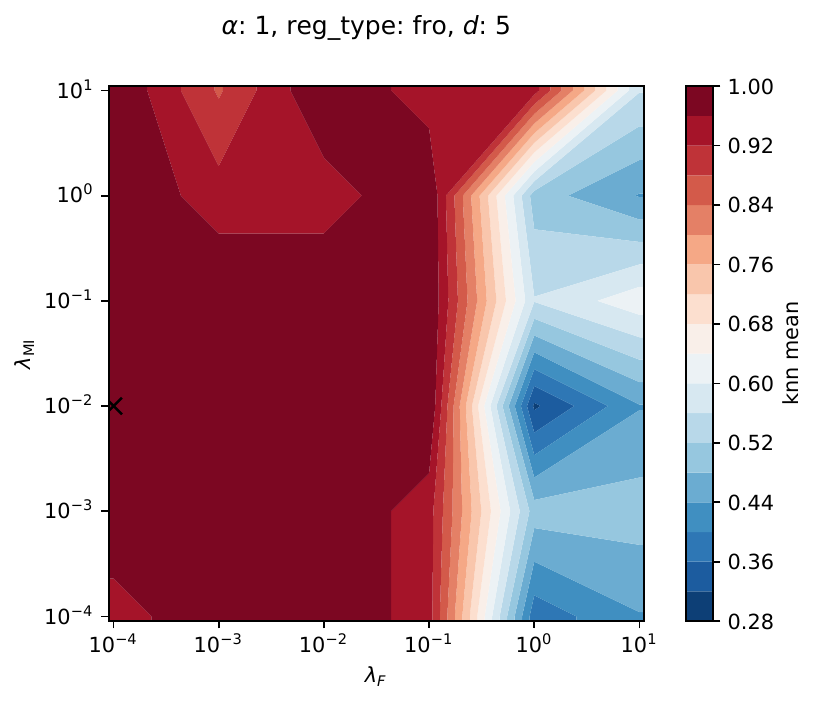}}
  \caption{Per-dataset $k$-NN accuracy vs $\lambda_F$ ($x$) and $\lambda_{\mathrm{MI}}$ ($y$), with $\alpha = 1$ and $d = 5$ fixed for all datasets. Broad high-accuracy regions indicate robustness.}
  \label{fig:tuning_contours}
\end{figure}

\subsection{Per-Dataset Approximation Error}
\label{app:per_dataset_fig4a}

\begin{figure}[H]
  \centering
  \includegraphics[trim=0.0cm 0cm 0.0cm 0.0cm, clip, width=\linewidth]{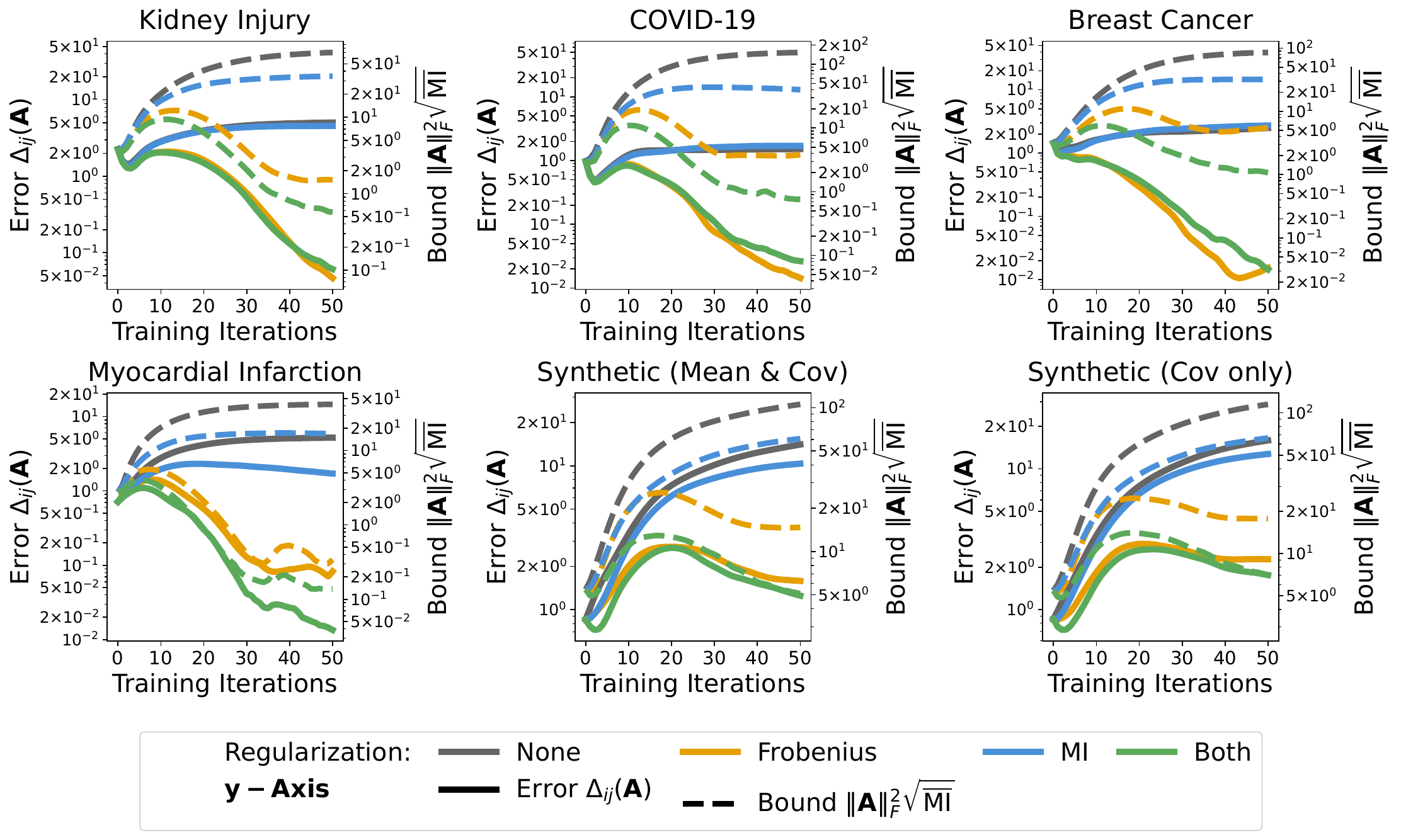}
  \caption{Per-dataset diagonal-approximation error $\Delta_{ij}(\bA)$ during training across the six datasets and four regularization settings (None, Frobenius, MI, Both). Solid curves (left axis): error; dashed curves (right axis): the $\|\bA\|_F^2 \sqrt{\overline{\MI}}$ bound proxy on a proportional log scale. The geometry-dependent constant is absorbed into the axis scaling.}
  \label{fig:per_dataset_fig4a}
\end{figure}

All maps in \autoref{fig:regularization_ablation} use the diagonal Bures term, an orthonormal initialization, margin $\alpha = 1$, and the weights $\lambda_F = \lambda_{\MI} = 0.1$ on all datasets. They are trained for 50 epochs without early stopping on the five benchmark splits. The benchmark instead uses the tuned weights and stops early after at most 30 iterations.
\autoref{fig:per_dataset_fig4a} decomposes the trajectories of \autoref{fig:error_over_iter_vs_mi_reg} by dataset.
Each panel reports the diagonal-approximation error $\Delta_{ij}(\bA)$ (solid, left axis) and the bound proxy $\|\bA\|_F^2 \sqrt{\overline{\MI}}$ from \autoref{th:diag_mi_bounds} (dashed, right axis) over training, for all four regularization variants (None, Frobenius, MI, Both).

\paragraph{Dual-axis scaling.}
The two y-axes are aligned by a single multiplicative constant~$c$ per panel, defined as the smallest scalar with $\Delta \le c \cdot \|\bA\|_F^2 \sqrt{\overline{\MI}}$ over all variants and epochs.
This constant absorbs the data-dependent factor $C = 4\sqrt{2}\max\{\tr(\bSigma_i),\tr(\bSigma_j)\}$ from the theorem together with the looseness inherent in the proof's upper-bounding steps (\autoref{sec:proof}).
As the proxy is used as a minimization surrogate rather than a numerical bound, its practical utility depends on co-variation with the error during training, not on the absolute value of the fixed constant ~$C$.
Because the scaling is purely multiplicative, parallel solid and dashed trajectories visually correspond to the proportionality predicted by the bound.

Across all datasets and regularization settings, error and bound proxy track each other on the proportional log scale, consistent with \autoref{th:diag_mi_bounds}.
The empirical constant~$c$ stays of order~$\mathcal{O}(1)$ across datasets despite differences in input dimensionality ($D{\in}\{20,100\}$) and covariance scale, which justifies the geometric-mean aggregation used in the main-paper figure (\autoref{fig:error_over_iter_vs_mi_reg}).

Most panels exhibit a brief dip in the error during the first few iterations, after which each variant follows its own approximately monotone trajectory.
Starting from an orthonormal initialization, early gradient steps rotate~$\bA$ toward high-variance, near-axis-aligned directions, which lowers the off-diagonal mass of $\bA^\top \bSigma\, \bA$ and~$\overline{\MI}$; subsequent iterations then move~$\bA$ toward discriminative directions with persistent off-diagonal structure.
The dip is more pronounced in the error than in the proxy because the simultaneous growth of $\|\bA\|_F^2$ off the orthonormal initialization offsets the early drop in~$\overline{\MI}$.

\subsection{Effective Dimensionality}
\label{app:effective_dimensionality}

\autoref{fig:regularization_ablation}\subref{fig:reg_redundancy} measures how redundant the latent dimensions of a map $\bA$ are by their effective dimensionality \citep{bretherton1999effective,delgiudice2021effective}.
We pool the components $\mathcal{X}_k = \mathcal{N}(\bmu_k, \bSigma_k)$ of all patient GMMs with their mixture weights $w_k$, normalized to sum to one.
The latent covariance of this mixture is $\bC = \bA \bigl(\sum_k w_k (\bSigma_k + \bmu_k \bmu_k^\top) - \bar{\bmu} \bar{\bmu}^\top\bigr) \bA^\top$ with $\bar{\bmu} = \sum_k w_k \bmu_k$.
Let $\bR = \bD^{-1/2} \bC \bD^{-1/2}$ be the latent correlation matrix, with $\bD$ the diagonal of $\bC$, and $\rho_1, \dots, \rho_d$ its eigenvalues. The effective dimensionality is
\begin{equation*}
  d_{\mathrm{eff}}(\bA) = \frac{\bigl(\sum_{l=1}^d \rho_l\bigr)^2}{\sum_{l=1}^d \rho_l^2} = \frac{d}{1 + (d-1)\,\overline{r^2}},
\end{equation*}
where $\overline{r^2}$ is the mean squared off-diagonal entry of $\bR$.
It equals $d$ for uncorrelated and $1$ for fully correlated latent dimensions.
As it is computed from correlations, it does not depend on the scale of the latent dimensions, which the Frobenius term changes.

\subsection{Exact vs.\ Diagonal Patient Distances}
\label{app:distance_agreement}

\begingroup
\let\OriginalTable\table
\let\endOriginalTable\endtable
\renewenvironment{table}[1][]{\OriginalTable[H]}{\endOriginalTable}
\begin{table}[t]
\centering
\caption{Spearman correlation between patient distance matrices, each given as the Bures term used in training / in evaluation, reported as mean$\pm$SD over 6 datasets with 5 train-test splits.}
\label{tab:distance_agreement}
\footnotesize
\begin{tabular}{lccc}
\toprule
Trained / evaluated & exact/exact & exact/diag & diag/diag \\
\midrule
exact/diag & $0.97 \pm 0.02$ &  &  \\
diag/diag & $0.89 \pm 0.07$ & $0.89 \pm 0.08$ &  \\
diag/exact & $0.90 \pm 0.07$ & $0.87 \pm 0.07$ & $0.96 \pm 0.04$ \\
\bottomrule
\end{tabular}
\end{table}

\begin{table}[t]
\centering
\caption{\textbf{Exact vs.\ diagonal Bures patient distances per dataset.} Spearman correlation between patient distance matrices over all patient pairs, each matrix given as the Bures term the metric was trained with / the term the distances were evaluated with. The first two columns compare the two terms under one learned map, the others compare the maps of Ours (Exact) and Ours (Diag.). Mean $\pm$ SD over 5 train-test splits.}
\label{tab:distance_agreement_per_dataset}
\resizebox{\linewidth}{!}{
\begin{tabular}{lcccccc}
\toprule
Trained / evaluated & exact/exact & diag/diag & exact/exact & exact/exact & exact/diag & exact/diag \\
compared against & exact/diag & diag/exact & diag/diag & diag/exact & diag/diag & diag/exact \\
\midrule
COVID-19 & $0.99 \pm 0.00$ & $0.98 \pm 0.01$ & $0.97 \pm 0.01$ & $0.97 \pm 0.01$ & $0.97 \pm 0.01$ & $0.95 \pm 0.01$ \\
Kidney Injury & $0.98 \pm 0.00$ & $0.97 \pm 0.01$ & $0.95 \pm 0.01$ & $0.94 \pm 0.01$ & $0.96 \pm 0.01$ & $0.92 \pm 0.01$ \\
Breast Cancer & $0.99 \pm 0.00$ & $1.00 \pm 0.00$ & $0.90 \pm 0.01$ & $0.90 \pm 0.01$ & $0.90 \pm 0.02$ & $0.90 \pm 0.02$ \\
Myocardial Infarction & $1.00 \pm 0.00$ & $0.99 \pm 0.01$ & $0.77 \pm 0.06$ & $0.76 \pm 0.06$ & $0.77 \pm 0.06$ & $0.75 \pm 0.06$ \\
Synthetic (Mean+Cov) & $0.96 \pm 0.01$ & $0.93 \pm 0.04$ & $0.90 \pm 0.01$ & $0.93 \pm 0.02$ & $0.89 \pm 0.02$ & $0.88 \pm 0.02$ \\
Synthetic (Cov only) & $0.93 \pm 0.02$ & $0.92 \pm 0.03$ & $0.86 \pm 0.02$ & $0.90 \pm 0.03$ & $0.83 \pm 0.05$ & $0.81 \pm 0.03$ \\
\bottomrule
\end{tabular}}
\end{table}

\begin{table}[t]
\centering
\caption{Maps learned with the diagonal Bures term (\autoref{fig:regularization_ablation}, weight 0.1 for each regularizer, 50 epochs), evaluated with diagonal (Diag.) and exact (Exact) patient distances. $\rho$ is the Spearman correlation between the two patient distance matrices, Rel. error the relative approximation error. Reported as mean$\pm$SD over 6 datasets with 5 train-test splits.}
\label{tab:regularization_agreement}
\resizebox{\linewidth}{!}{
\begin{tabular}{llcccccc}
\toprule
 & & & & \multicolumn{2}{c}{KNN} & \multicolumn{2}{c}{ARI} \\
\cmidrule(lr){5-6} \cmidrule(lr){7-8}
Init. & Regularization & $\rho$ & Rel. error (\%) & Diag. & Exact & Diag. & Exact \\
\midrule
orthonormal & None & $0.94 \pm 0.04$ & $2.2 \pm 1.3$ & $0.91 \pm 0.10$ & $0.92 \pm 0.10$ & $0.87 \pm 0.19$ & $0.80 \pm 0.28$ \\
 & Frobenius & $0.98 \pm 0.03$ & $0.9 \pm 0.4$ & $0.93 \pm 0.06$ & $0.93 \pm 0.06$ & $0.88 \pm 0.17$ & $0.93 \pm 0.08$ \\
 & Mutual Information & $0.94 \pm 0.05$ & $2.2 \pm 1.6$ & $0.91 \pm 0.08$ & $0.93 \pm 0.08$ & $0.83 \pm 0.25$ & $0.74 \pm 0.35$ \\
 & Both & $0.98 \pm 0.04$ & $0.7 \pm 0.5$ & $0.92 \pm 0.10$ & $0.92 \pm 0.10$ & $0.88 \pm 0.17$ & $0.91 \pm 0.10$ \\
\midrule
standard normal & None & $0.88 \pm 0.05$ & $3.2 \pm 2.0$ & $0.91 \pm 0.09$ & $0.91 \pm 0.08$ & $0.60 \pm 0.40$ & $0.43 \pm 0.44$ \\
 & Frobenius & $0.90 \pm 0.05$ & $3.1 \pm 2.1$ & $0.90 \pm 0.10$ & $0.90 \pm 0.09$ & $0.64 \pm 0.38$ & $0.46 \pm 0.44$ \\
 & Mutual Information & $0.88 \pm 0.05$ & $3.1 \pm 2.0$ & $0.91 \pm 0.10$ & $0.91 \pm 0.09$ & $0.63 \pm 0.40$ & $0.42 \pm 0.44$ \\
 & Both & $0.90 \pm 0.05$ & $3.0 \pm 2.1$ & $0.90 \pm 0.09$ & $0.91 \pm 0.08$ & $0.63 \pm 0.38$ & $0.44 \pm 0.42$ \\
\bottomrule
\end{tabular}}
\end{table}

\endgroup

\section{Diagonal Approximation and Rotation Analysis}
\label{sec:appendix_figures}
The following figures illustrate the relationship between the diagonal approximation error and the mutual information of the latent Gaussian variables.
\captionsetup{skip=2pt}
\begin{figure}[H]
  \centering
    \setlength{\tabcolsep}{2pt}
    \begin{tabular}[t]{ccc}
    \subfloat[Orthogonal ($1/2\pi$ Angle)]{\includegraphics[trim=0.0cm 0.4cm 0.cm 0.4cm, clip, width=0.31\linewidth]{figures/rotation_bound/0.5pi/rotation_influence_2D_bounds.pdf}} &
    \subfloat[Non-orthogonal ($1/3\pi$ Angle)]{\includegraphics[trim=0.0cm 0.4cm 0.cm 0.4cm, clip, width=0.31\linewidth]{figures/rotation_bound/0.33pi/rotation_influence_2D_bounds.pdf}} &
    \subfloat[Worst Case ($1/4\pi$ Angle)]{\includegraphics[trim=0.0cm 0.4cm 0.cm 0.4cm, clip, width=0.31\linewidth]{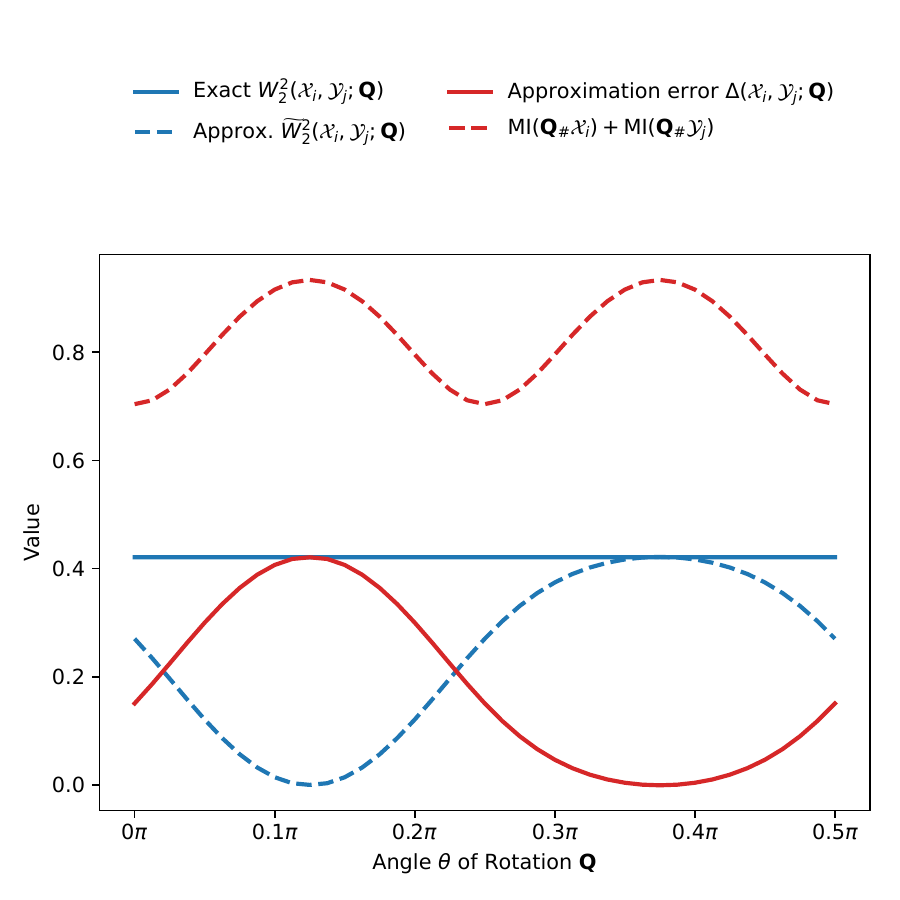}} \\
  \end{tabular}
  \caption{The Generalized Bures-Wasserstein distance $W^2$ between two Gaussians $\mathcal{X}_i,\mathcal{Y}_j$ can be efficiently approximated by its diagonal restriction $\Wdiag^2$. The approximation error $\Delta$ depends on the mutual information (MI) of the Gaussian variables, which can be minimized by learning a rotation $\bQ$ that maximizes their independence. For orthogonal Gaussians, there exists a rotation such that the Gaussians are independent, and the approximation becomes exact.}
  \label{fig:rota_influence_2D_app}
\end{figure}
\vspace{-0.4em}
\begin{figure}[H]
    \centering
    \setlength{\tabcolsep}{0.5pt}
    \begin{tabular}[t]{@{}>{\centering\arraybackslash}m{0.06\linewidth}@{\hspace{0.5pt}}ccccc@{}}
    & \scriptsize \textbf{Gaussian pair} &
    \scriptsize \textbf{Exact $W^2$} &
    \scriptsize \textbf{Approx. $\Wdiag^2$} &
    \scriptsize \textbf{Mutual Information} &
    \scriptsize \textbf{Approximation error $\Delta$} \\
    \parbox[c][0.17\linewidth][c]{0.06\linewidth}{\centering\rotatebox[origin=c]{90}{\parbox[c]{0.19\linewidth}{\centering\scriptsize \mbox{Orthogonal}\\[-1pt]\mbox{($1/2\pi$ Angle)}}}} &
    \includegraphics[trim=0.0cm 0.0cm 0.cm 0.cm, clip, height=0.165\linewidth]{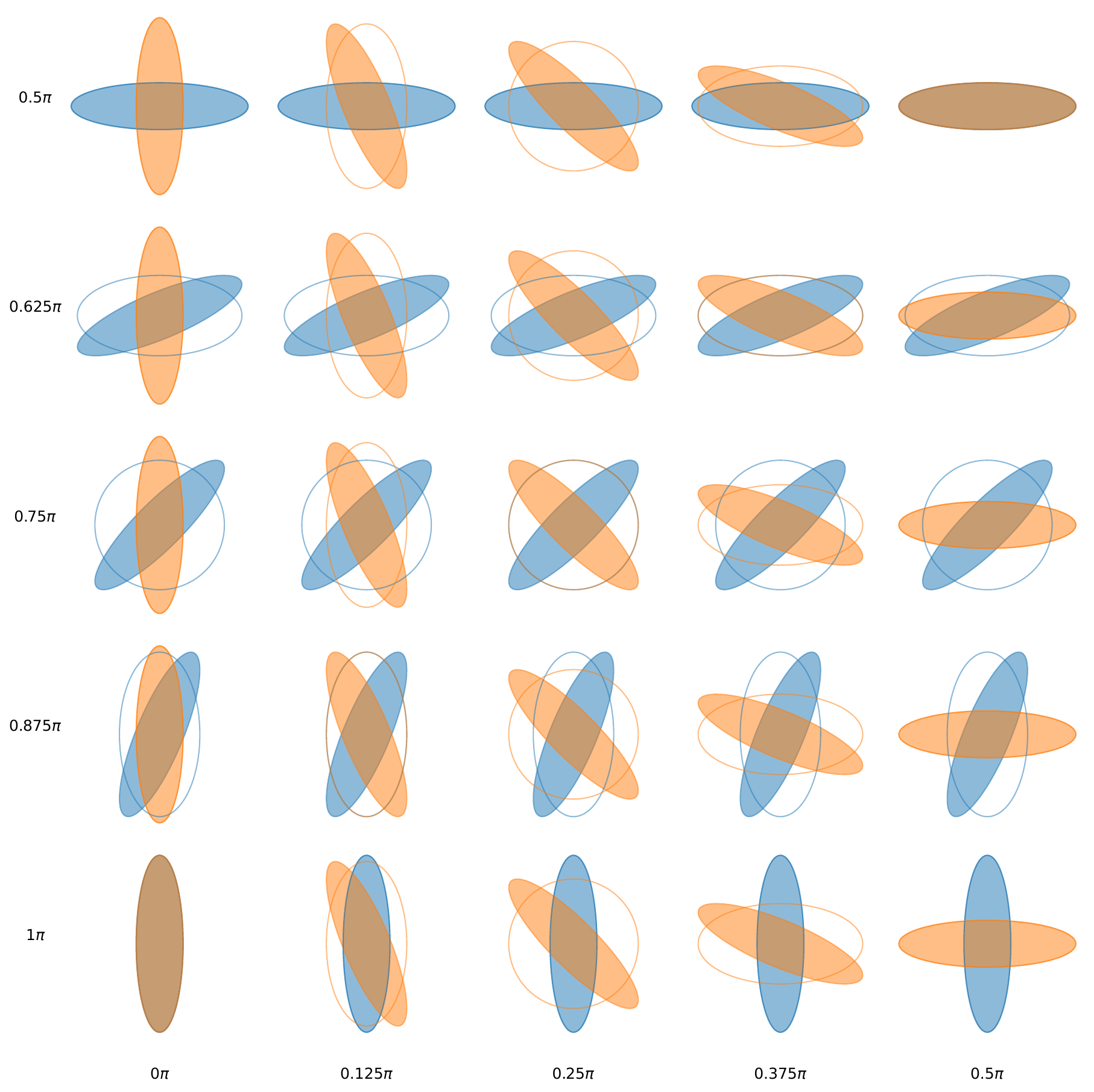} &
    \includegraphics[trim=0.0cm 0.0cm 0.cm 0.cm, clip, width=0.17\linewidth]{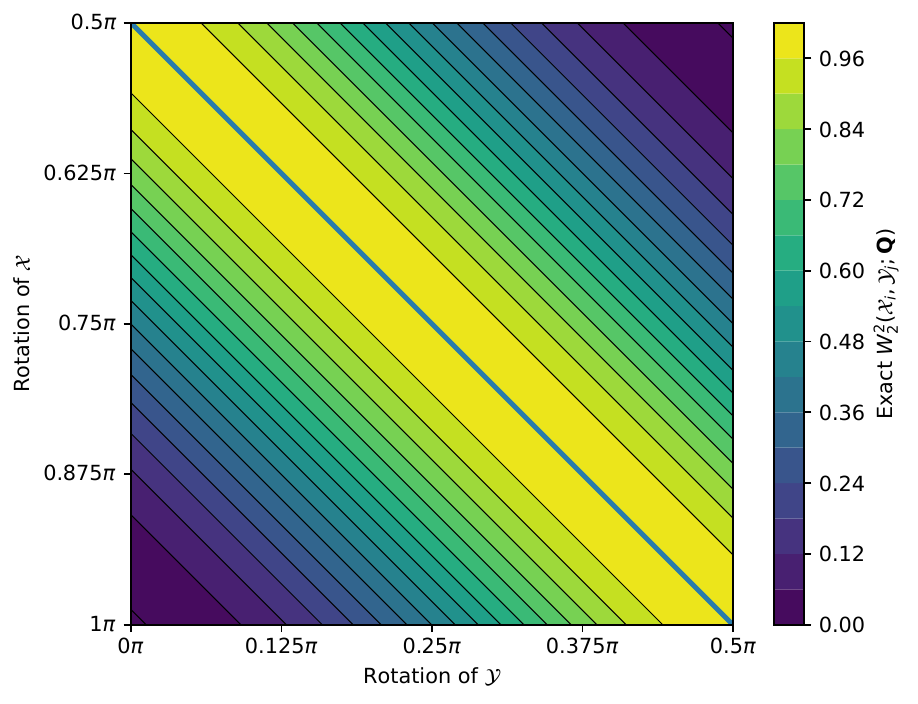} &
    \includegraphics[trim=0.0cm 0.0cm 0.cm 0.cm, clip, width=0.17\linewidth]{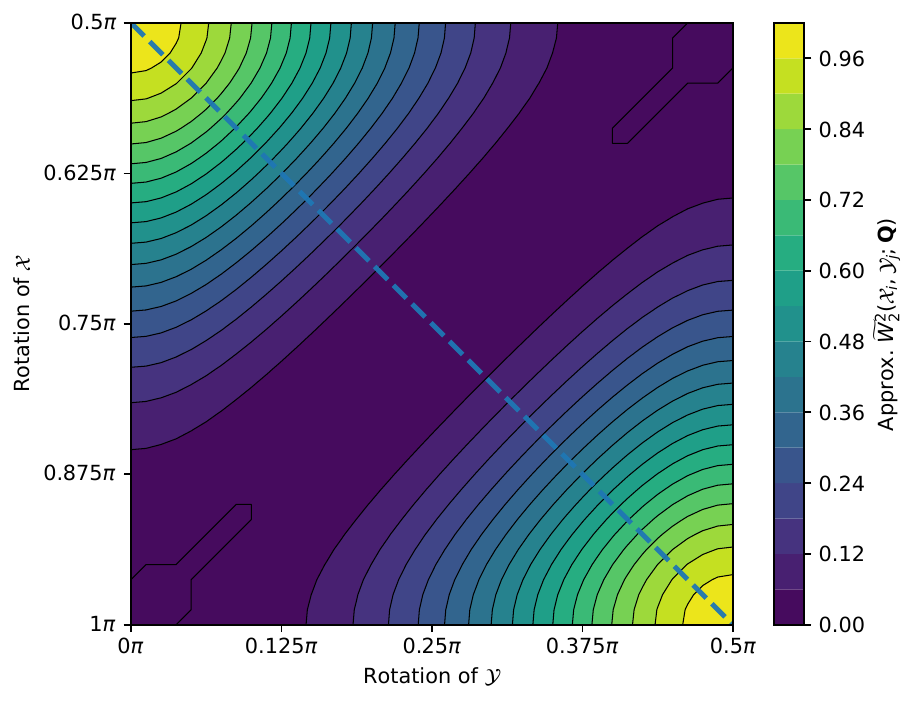} &
    \includegraphics[trim=0.0cm 0.0cm 0.cm 0.cm, clip, width=0.17\linewidth]{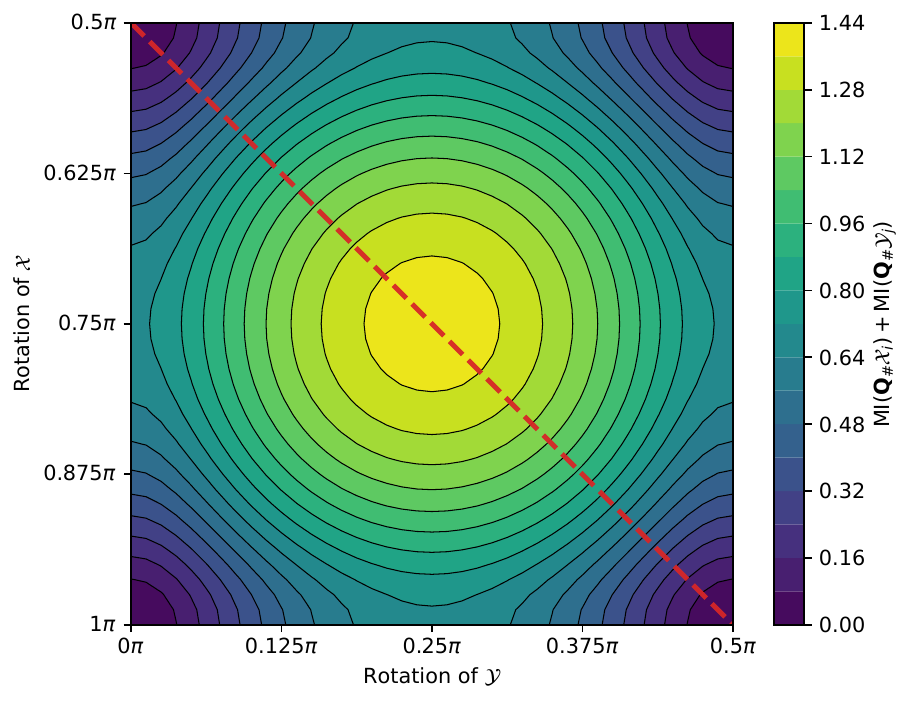} &
    \includegraphics[trim=0.0cm 0.0cm 0.cm 0.cm, clip, width=0.17\linewidth]{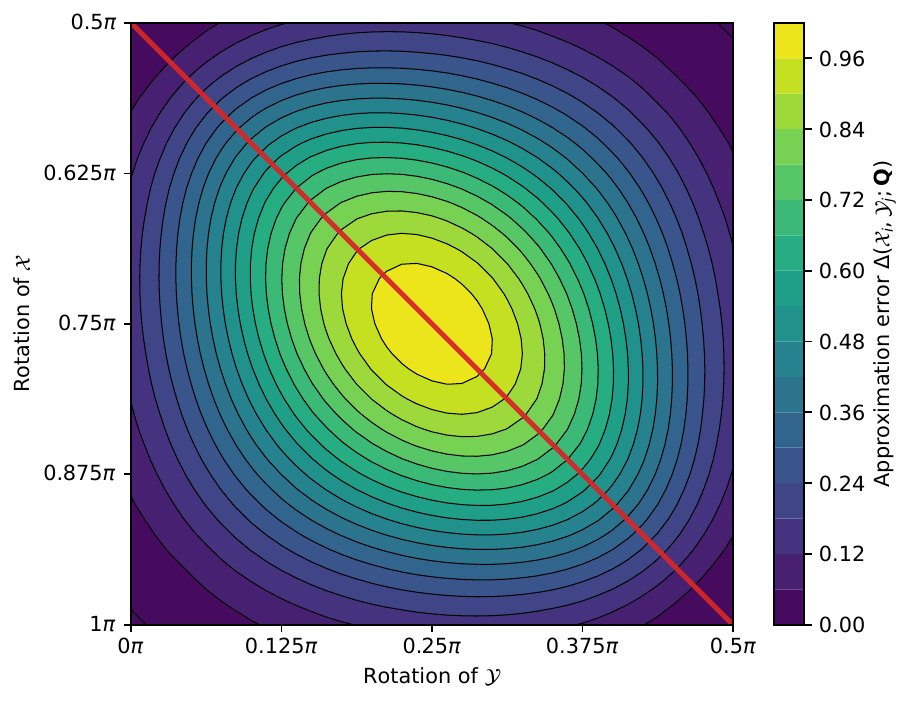} \\
    \parbox[c][0.17\linewidth][c]{0.06\linewidth}{\centering\rotatebox[origin=c]{90}{\parbox[c]{0.19\linewidth}{\centering\scriptsize \mbox{Non-orthogonal}\\[-1pt]\mbox{($1/3\pi$ Angle)}}}} &
    \includegraphics[trim=0.0cm 0.0cm 0.cm 0.cm, clip, height=0.165\linewidth]{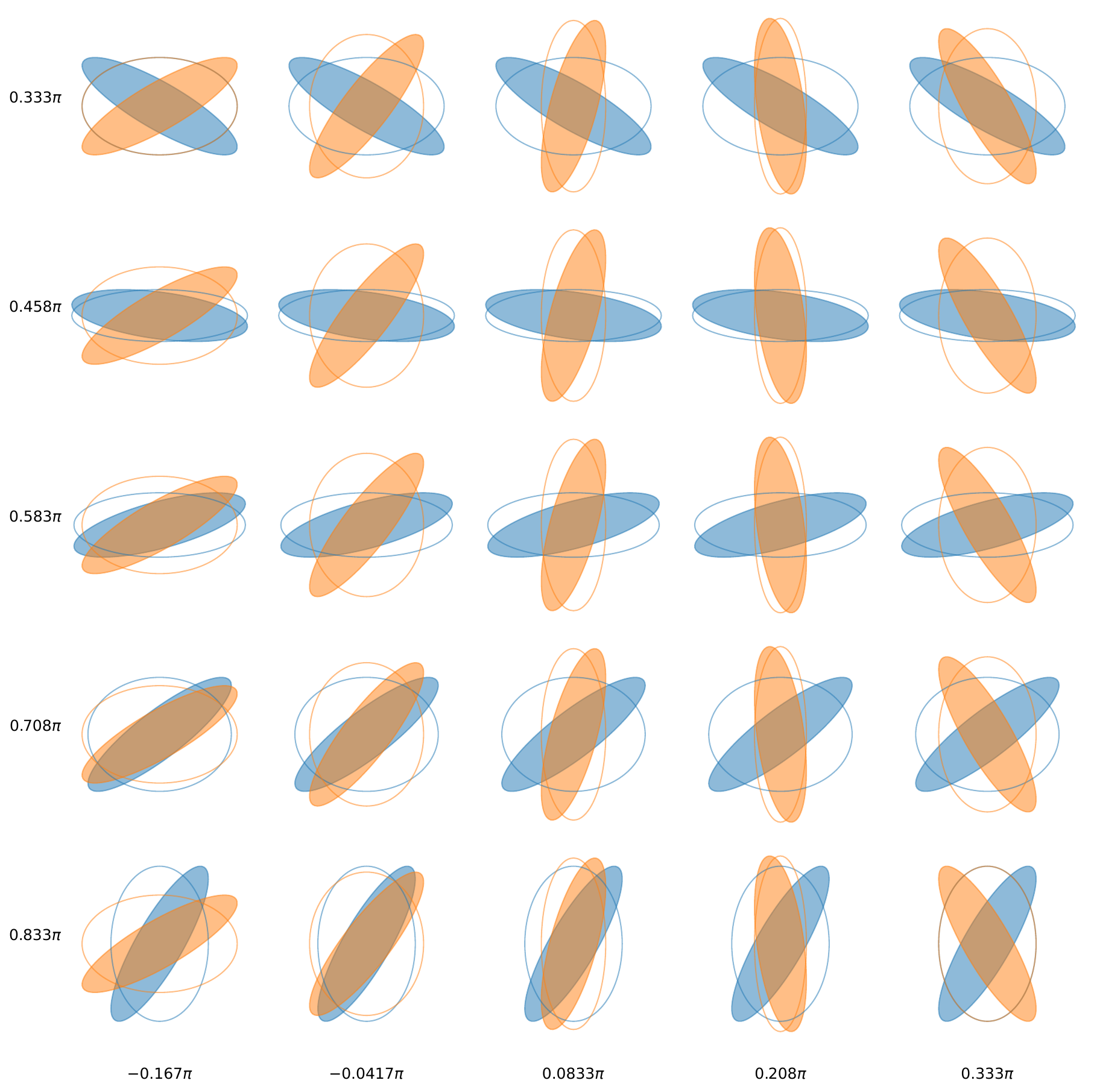} &
    \includegraphics[trim=0.0cm 0.0cm 0.cm 0.cm, clip, width=0.17\linewidth]{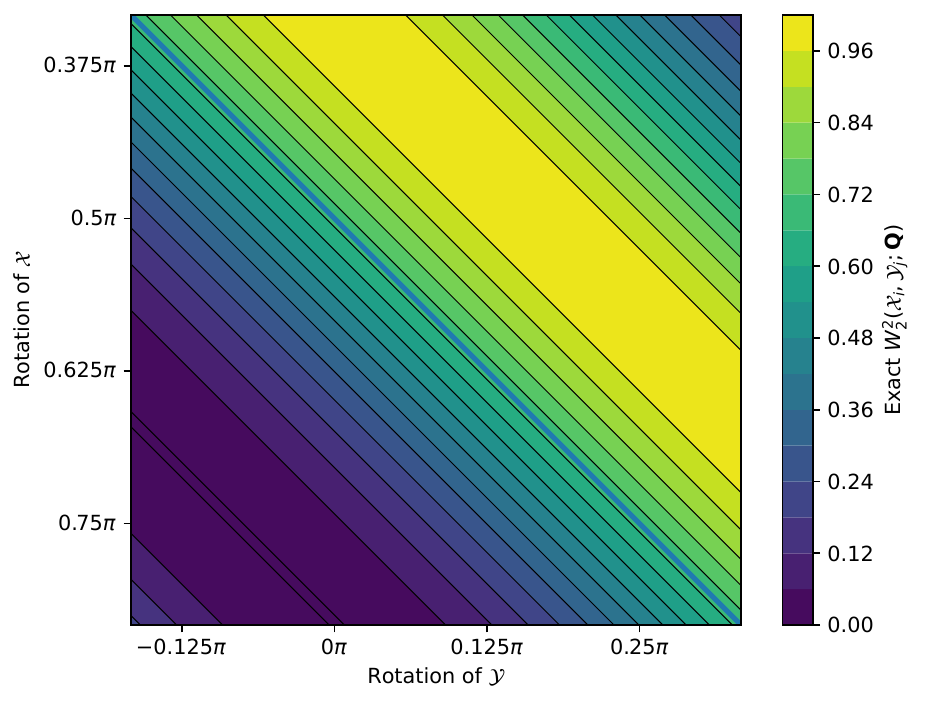} &
    \includegraphics[trim=0.0cm 0.0cm 0.cm 0.cm, clip, width=0.17\linewidth]{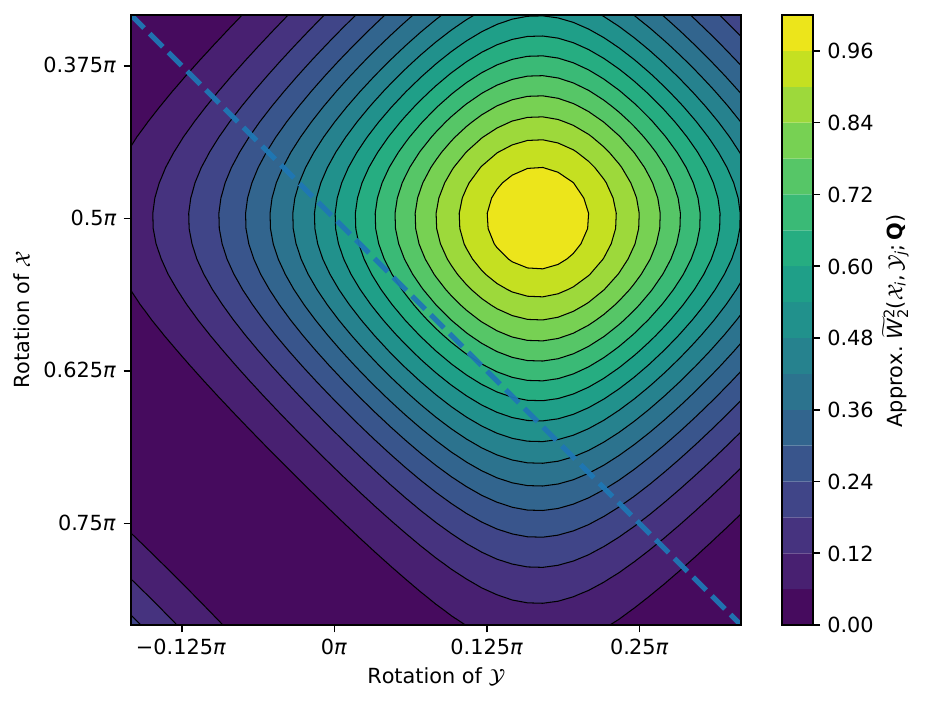} &
    \includegraphics[trim=0.0cm 0.0cm 0.cm 0.cm, clip, width=0.17\linewidth]{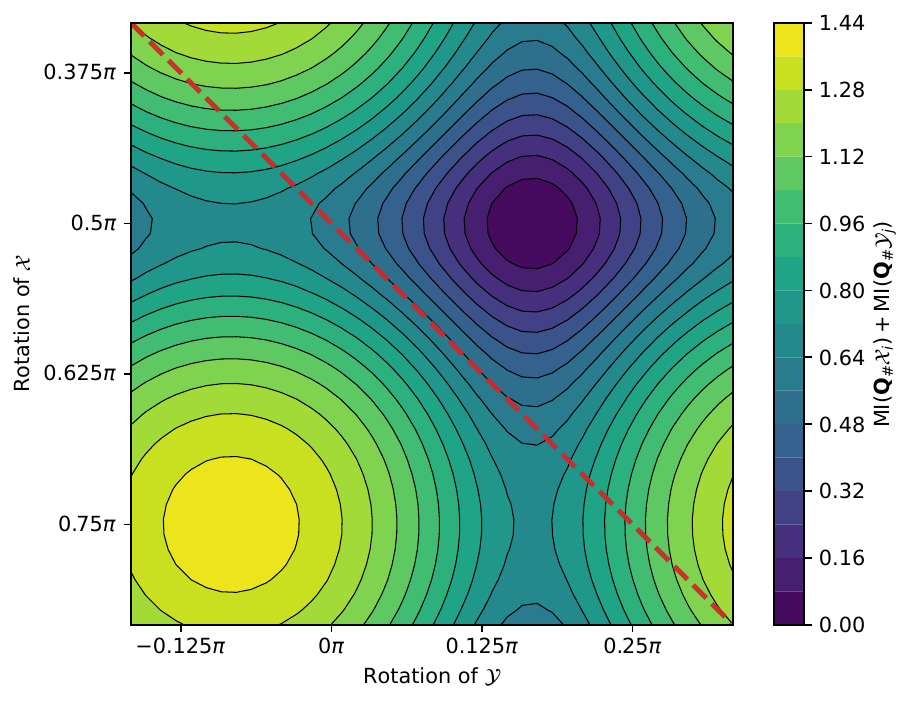} &
    \includegraphics[trim=0.0cm 0.0cm 0.cm 0.cm, clip, width=0.17\linewidth]{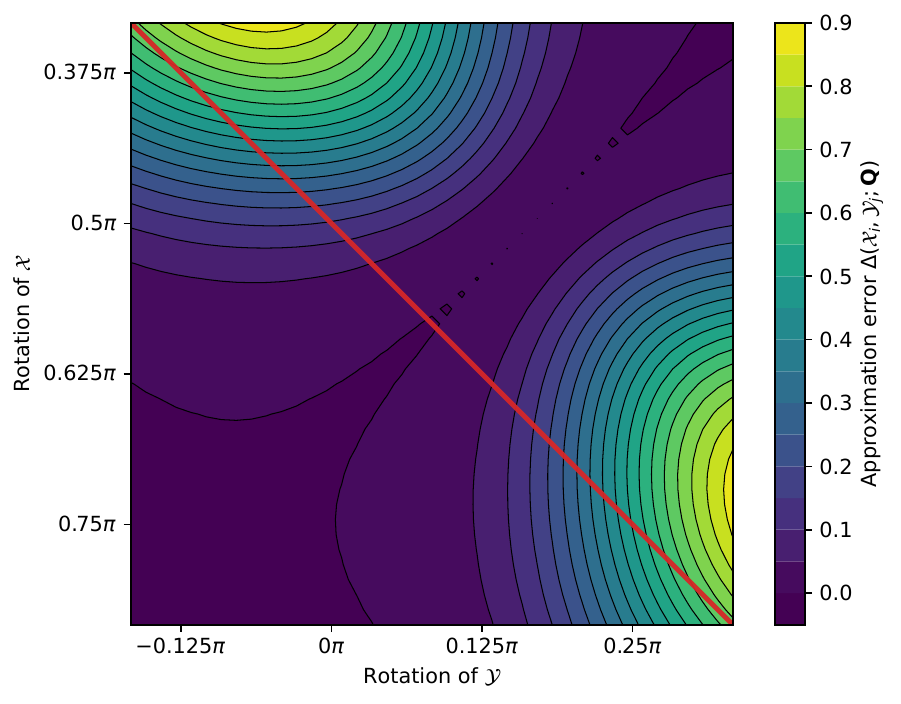} \\
    \parbox[c][0.17\linewidth][c]{0.06\linewidth}{\centering\rotatebox[origin=c]{90}{\parbox[c]{0.19\linewidth}{\centering\scriptsize \mbox{Worst Case}\\[-1pt]\mbox{($1/4\pi$ Angle)}}}} &
    \includegraphics[trim=0.0cm 0.0cm 0.cm 0.cm, clip, height=0.165\linewidth]{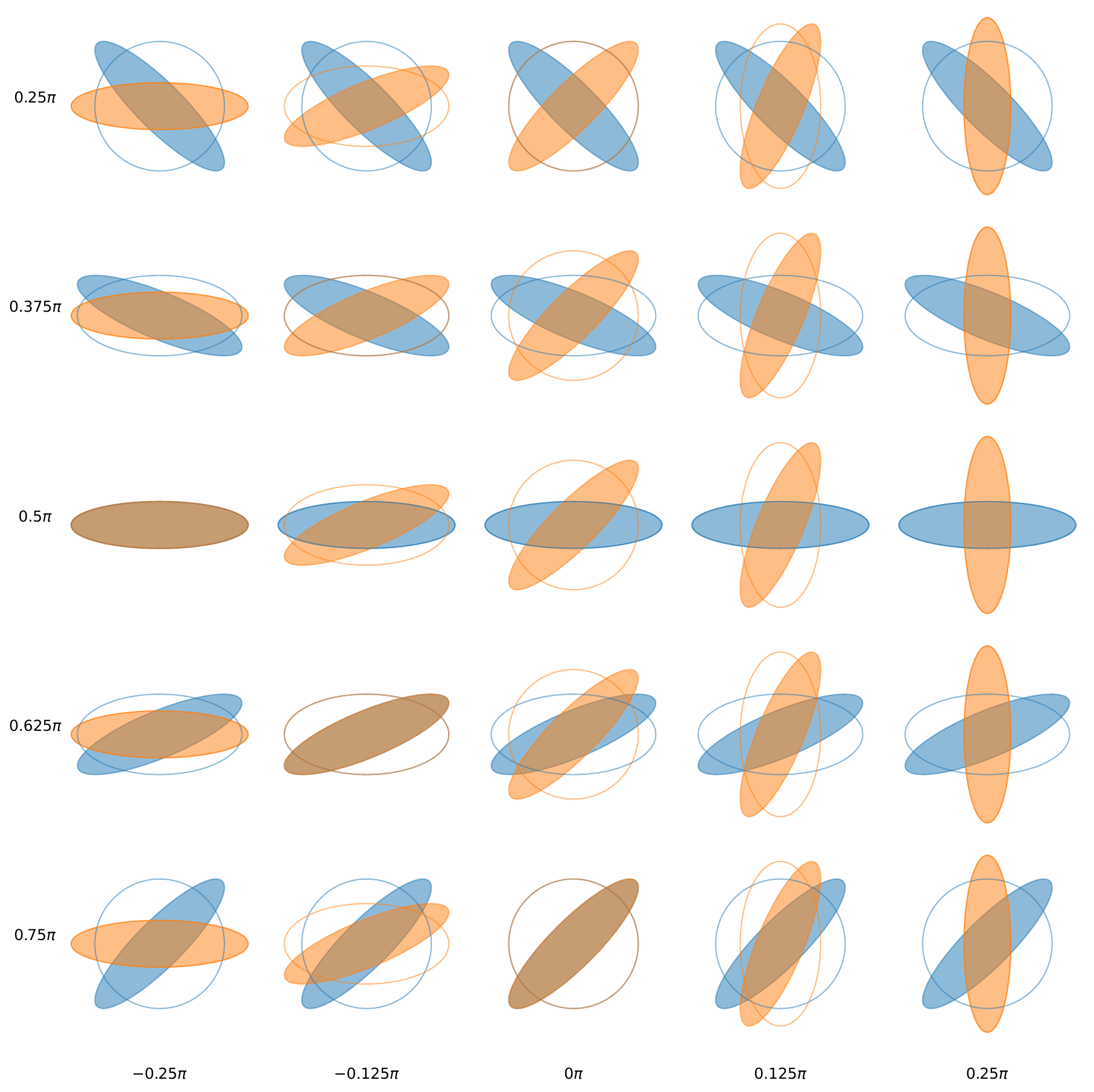} &
    \includegraphics[trim=0.0cm 0.0cm 0.cm 0.cm, clip, width=0.17\linewidth]{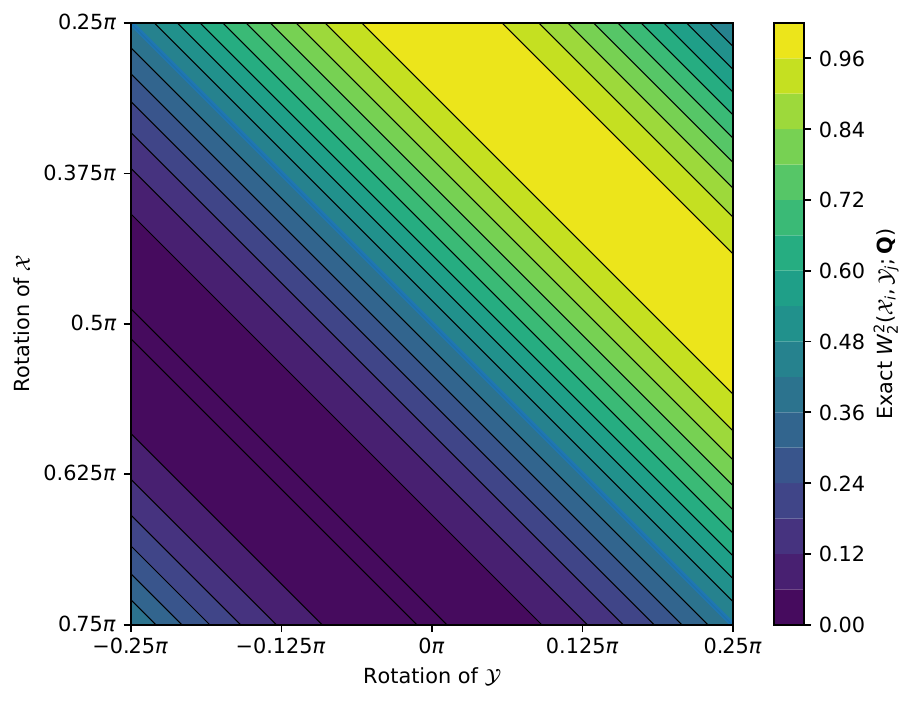} &
    \includegraphics[trim=0.0cm 0.0cm 0.cm 0.cm, clip, width=0.17\linewidth]{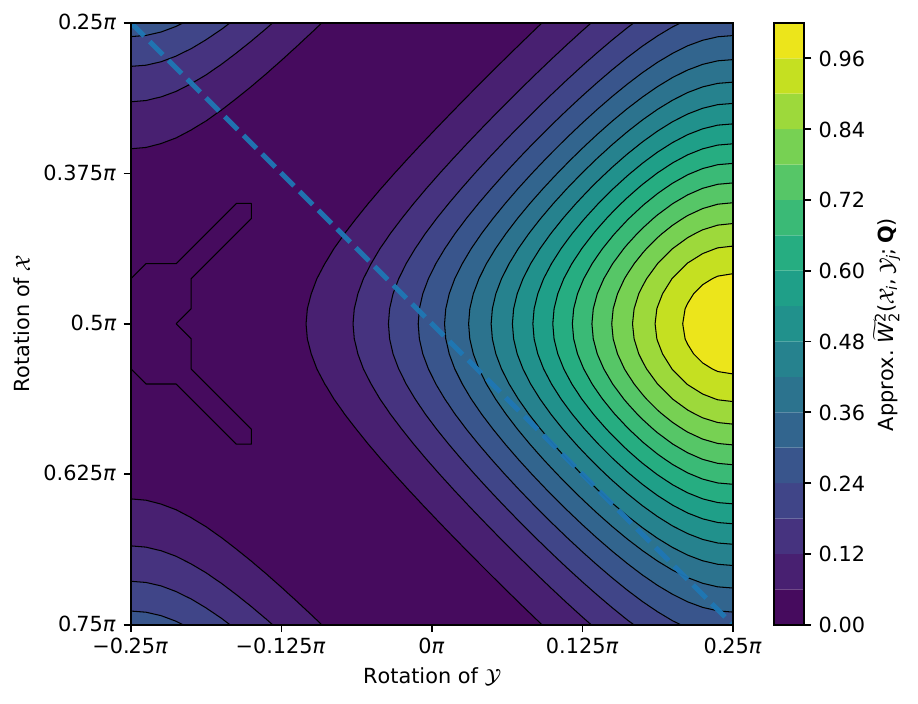} &
    \includegraphics[trim=0.0cm 0.0cm 0.cm 0.cm, clip, width=0.17\linewidth]{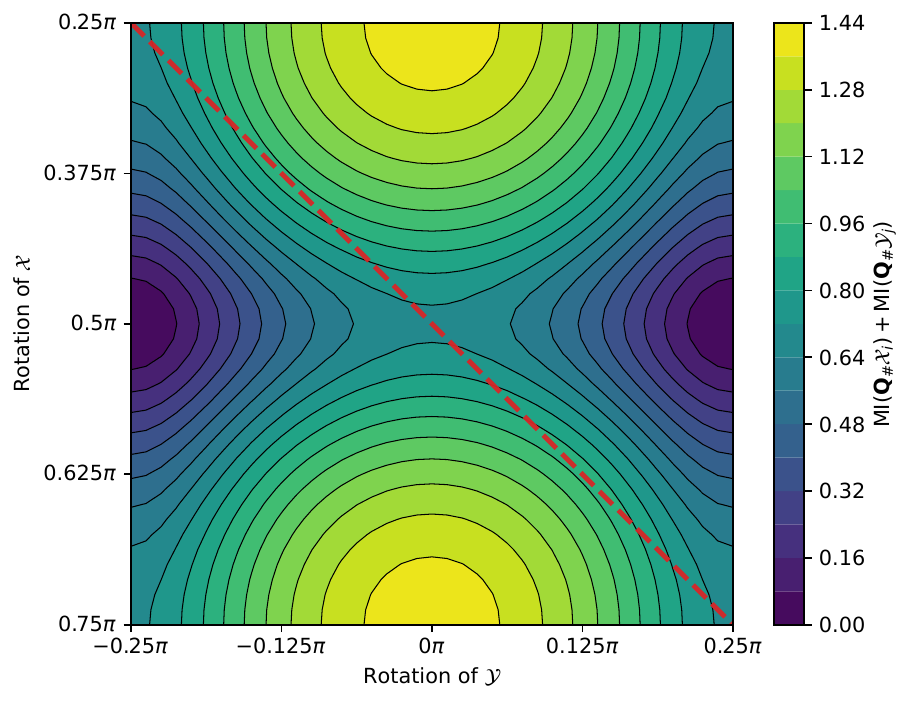} &
    \includegraphics[trim=0.0cm 0.0cm 0.cm 0.cm, clip, width=0.17\linewidth]{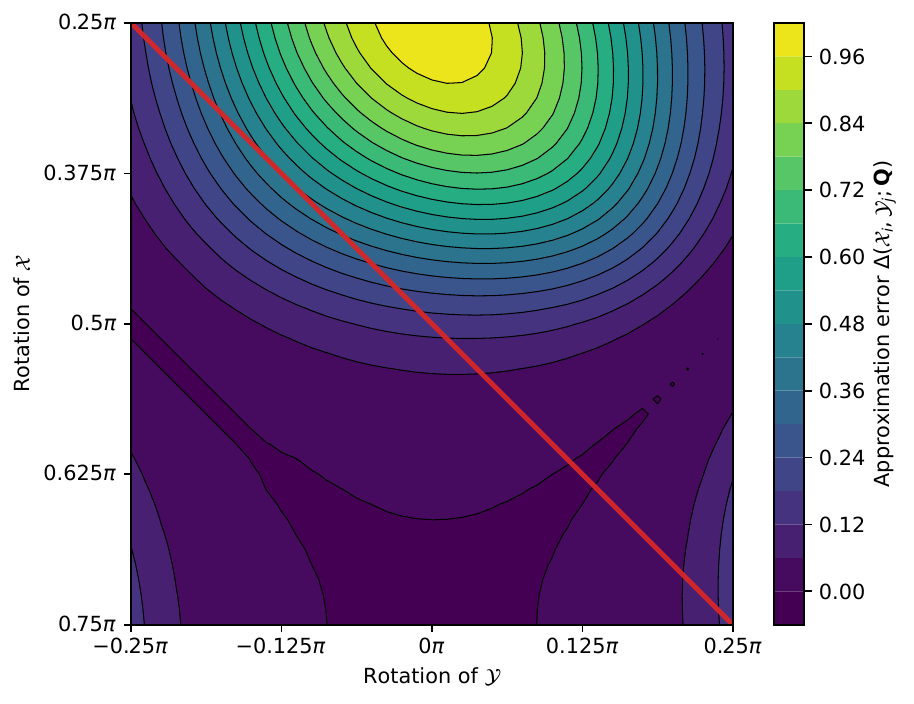}
    \end{tabular}
    \caption{Rotation analysis for the three Gaussian pairs shown in Figure~\ref{fig:rota_influence_2D_app}. The dashed diagonal in each contour plot is exactly the 2D slice visualized in the corresponding Gaussian-pair panel and summarized in Figure~\ref{fig:rota_influence_2D_app}. \textbf{Top row:} orthogonal principal axes ($\frac{1}{2}\pi$), where a rotation exists that simultaneously diagonalizes both covariances and drives MI and the approximation error $\Delta$ to zero. \textbf{Middle row:} non-orthogonal axes ($\frac{1}{3}\pi$), where this alignment is only partial. \textbf{Bottom row:} worst-case non-orthogonal axes ($\frac{1}{4}\pi$), where no single rotation can diagonalize both covariances, so MI and the approximation error $\Delta$ remain nonzero. Columns from left to right: Gaussian pair at varying rotation angles; exact $W^2$; diagonal approximation $\Wdiag^2$; sum of MI; diagonal approximation error $\Delta$.}
    \label{fig:kl_w_approx_rotation}
\end{figure}
\captionsetup{skip=6pt}


\newcommand{\AppendixProofRotationInvariance}{%
\begin{proof}[Proof of \Cref{th:rota_inv}]
\label{proof:rotation_invariance}
We show that both terms of $W_2^2$ between Gaussians are invariant under orthogonal $\bQ$ ($\bQ^\top\bQ = \eye$).

\textit{Mean term.}
$\lVert \bQ\bmu_i - \bQ\bmu_j \rVert^2
= (\bmu_i-\bmu_j)^\top \bQ^\top\bQ\, (\bmu_i-\bmu_j)
= \lVert \bmu_i - \bmu_j \rVert^2.$

\textit{Bures--Wasserstein term.}
Using the cyclic property of the trace and the identity
$(\bQ\bSigma\bQ^\top)^{1/2} = \bQ\bSigma^{1/2}\bQ^\top$
(which follows from uniqueness of the PSD square root), every trace term in
$\mathcal{B}^2(\bQ\bSigma_i\bQ^\top, \bQ\bSigma_j\bQ^\top)$
reduces to its unrotated counterpart:
\begin{align}
\tr(\bQ\bSigma_k\bQ^\top) &= \tr(\bSigma_k), \label{eq:wb_1}\\[4pt]
\tr\!\bigl((\bQ\bSigma_i^{1/2}\bSigma_j\bSigma_i^{1/2}\bQ^\top)^{1/2}\bigr)
&= \tr\!\bigl((\bSigma_i^{1/2}\bSigma_j\bSigma_i^{1/2})^{1/2}\bigr). \label{eq:wb_2}
\end{align}
Hence $\mathcal{B}^2(\bSigma_i,\bSigma_j;\bQ) = \mathcal{B}^2(\bSigma_i,\bSigma_j)$, and therefore
\begin{equation}\label{eq:proof_rota_inv}
W_2^2(\push{\bQ}{\mathcal{X}},\push{\bQ}{\mathcal{Y}})
= \lVert\bmu_i-\bmu_j\rVert^2 + \mathcal{B}^2(\bSigma_i,\bSigma_j)
= W_2^2(\mathcal{X},\mathcal{Y}).
\end{equation}

\textit{Composition with $\bA$.}
Writing $\mathcal{X}'=\push{\bA}{\mathcal{X}}$, $\mathcal{Y}'=\push{\bA}{\mathcal{Y}}$ and applying \eqref{eq:proof_rota_inv}:
\[
W_2^2(\mathcal{X},\mathcal{Y};\bQ\bA)
= W_2^2(\mathcal{X}',\mathcal{Y}';\bQ)
= W_2^2(\mathcal{X}',\mathcal{Y}')
= W_2^2(\mathcal{X},\mathcal{Y};\bA).
\]

\textit{Extension to GMMs.}
Since $W_2^2(\mathcal{X}_i,\mathcal{Y}_j;\bQ\bA)=W_2^2(\mathcal{X}_i,\mathcal{Y}_j;\bA)$ for each component pair, and the transport polytope $\Pi(w,v)$ depends only on the marginal weights, the GMM-level objective (\autoref{eq:gmm_ground}) is unchanged term-by-term.
\end{proof}
}

\newcommand{\AppendixProofBoundedGradients}{%
\begin{proof}[Proof of \Cref{th:bounded_gradients}]
\label{proof:regularity}
Write
\[
F_\epsilon(\bA)
=
\|\bA(\bmu_i-\bmu_j)\|^2
+
\mathcal{B}^2(\bA\bSigma_i\bA^\top + \epsilon \eye_d,\,
\bA\bSigma_j\bA^\top + \epsilon \eye_d).
\]
The mean term is a quadratic polynomial in $\bA$, hence smooth.
For the covariance term, define
$X_\epsilon(\bA) := \bA\bSigma_i\bA^\top + \epsilon \eye_d$ and
$Y_\epsilon(\bA) := \bA\bSigma_j\bA^\top + \epsilon \eye_d$.
Because $\epsilon > 0$, both matrices are positive definite for every $\bA$,
with eigenvalues bounded below by $\epsilon$.
On the cone of positive definite matrices the principal matrix square root is
analytic \citep{bhatia2013matrix},
so composition with trace, multiplication, and the smooth map
$\bA \mapsto \bA\bSigma\bA^\top$
yields a smooth $F_\epsilon$.

On the compact set $\{\bA : \|\bA\|_F \le R\}$, the continuous gradient
$\nabla_{\!\bA} F_\epsilon$ attains a finite maximum (extreme value theorem),
giving uniform boundedness and, via the mean value inequality, Lipschitz continuity.
\end{proof}
}

\newcommand{\AppendixProofMIGaussians}{%
\begin{proof}[Proof of the Mutual Information formula for Gaussians]
\label{proof:mi_gaussians}
Let $\mathcal{X} = \mathcal{N}(\mu,\Sigma)$ with $\Sigma\succ 0$, and let
$D = \diag(\diag(\Sigma))$.
The mutual information (total correlation) among $X^1,\ldots,X^d$ equals
$\MI = \KL\!\bigl(\mathcal{N}(\mu,\Sigma)\,\|\,\mathcal{N}(\mu,D)\bigr)$.
Since both distributions share the same mean, the Gaussian KL formula gives
\[
\KL(\mathcal{X}\|\overline{\mathcal{X}})
= \tfrac{1}{2}\!\left[\log\tfrac{\det D}{\det\Sigma}
   - d + \tr(D^{-1}\Sigma)\right].
\]
Because $D$ is diagonal with $D_{kk}=\Sigma_{kk}$, we have
$(D^{-1}\Sigma)_{kk}=1$, so $\tr(D^{-1}\Sigma)=d$,
and the trace and dimension terms cancel:
$\MI(\Sigma) = \tfrac{1}{2}\log\!\bigl(\det D / \det\Sigma\bigr)$.
For the transformed Gaussian $\push{\bA}{\mathcal{X}} = \mathcal{N}(\bA\mu,\covA{\bA}{\Sigma})$:
\[
\MI(\push{\bA}{\mathcal{X}})
= \tfrac{1}{2}\log\frac{\det\!\bigl(\diag(\diag(\covA{\bA}{\Sigma}))\bigr)}
                        {\det(\covA{\bA}{\Sigma})}.
\]
\end{proof}
}

\newcommand{\AppendixProofDiagonalApproxErrorMI}{%
\begin{proof}[Proof of \Cref{th:diag_mi_bounds}]
\label{app:proof_delta_bound}
We first establish the bound for the identity map ($\bA=\eye$) and then extend to general $\bA$.
We assume throughout that the covariances $\bSigma_i,\bSigma_j$ and their projections $\covA{\bA}{\bSigma_i},\covA{\bA}{\bSigma_j}$ are positive definite, which holds for positive definite $\bSigma_k$ and $\bA$ of rank $d$.
Let $D_k := \diag(\bSigma_k)$.
Since the mean terms cancel, the approximation error reduces to
$\Delta_{ij} = \mathcal{B}^2(\bSigma_i,\bSigma_j) - \mathcal{B}^2(D_i,D_j)$.

\paragraph{Factorization and triangle bound.}
Writing $|\Delta_{ij}| = |\mathcal{B}(\bSigma_i,\bSigma_j) - \mathcal{B}(D_i,D_j)|\cdot(\mathcal{B}(\bSigma_i,\bSigma_j)+\mathcal{B}(D_i,D_j))$
and applying the reverse triangle inequality (via the paths $\bSigma_i\!\to\!D_i\!\to\!D_j\!\to\!\bSigma_j$ and its reverse), the first factor satisfies
\begin{equation}\label{eq:triangle_bound}
  |\mathcal{B}(\bSigma_i,\bSigma_j) - \mathcal{B}(D_i,D_j)|
  \;\le\; \mathcal{B}(\bSigma_i,D_i) + \mathcal{B}(\bSigma_j,D_j).
\end{equation}

\paragraph{Bounding $\mathcal{B}(\bSigma,D)$ via Talagrand.}
Define $T = D^{1/2}$, pushing $\gamma=\mathcal{N}(0,\eye)$ to $\nu=\mathcal{N}(0,D)$, and let $\rho = (T^{-1})_\# \mathcal{N}(0,\bSigma)$.
The optimal coupling of $(\rho,\gamma)$ induces, via $T$, a coupling of $(\mathcal{N}(0,\bSigma),\nu)$ with cost scaled by $\|T\|_{\mathrm{op}}^2 = \lambda_{\max}(D)$:
\begin{equation}\label{eq:pushforward_scaling}
  W_2^2\!\bigl(\mathcal{N}(0,\bSigma),\,\mathcal{N}(0,D)\bigr)
  \;\le\; \lambda_{\max}(D)\; W_2^2(\rho,\gamma).
\end{equation}
Talagrand's transport inequality \citep{talagrand1996transportation} gives $W_2^2(\rho,\gamma) \le 2\,\KL(\rho\|\gamma)$.
Since KL divergence is invariant under invertible transformations,
\[
\KL(\rho\|\gamma) = \KL\!\bigl(\mathcal{N}(0,\bSigma)\,\|\,\mathcal{N}(0,D)\bigr) = \MI(\bSigma),
\]
where the last equality uses $D = \diag(\bSigma)$ so that $\tr(D^{-1}\bSigma) = d$ (cf.\ the MI proof above). Combining:
\begin{equation}\label{eq:mi_bound}
  \mathcal{B}(\bSigma_k, D_k)
  \;\le\; \sqrt{2\,\lambda_{\max}(D_k)\,\MI(\bSigma_k)}.
\end{equation}

\paragraph{Bounding the sum term.}
By the triangle inequality through $\mathbf{0}$ and using $\mathcal{B}(A,\mathbf{0})=\sqrt{\tr(A)}$ together with $\tr(D_k)=\tr(\bSigma_k)$:
\begin{equation}\label{eq:sum_bound}
  \mathcal{B}(\bSigma_i,\bSigma_j) + \mathcal{B}(D_i,D_j)
  \;\le\; 2\bigl(\sqrt{\tr(\bSigma_i)}+\sqrt{\tr(\bSigma_j)}\bigr).
\end{equation}

\paragraph{Assembling the identity-map bound.}
Let $\tau := \max\!\bigl(\tr(\bSigma_i),\tr(\bSigma_j)\bigr)$.
Since $\lambda_{\max}(D_k) \le \tr(D_k) = \tr(\bSigma_k) \le \tau$,
Eqs.~\eqref{eq:triangle_bound}--\eqref{eq:sum_bound} yield
\begin{equation}\label{eq:identity_bound}
  |\Delta_{ij}|
  \;\le\;
  \underbrace{\sqrt{2\tau}\bigl(\sqrt{\MI(\bSigma_i)}+\sqrt{\MI(\bSigma_j)}\bigr)}_{\text{Eq.~\eqref{eq:triangle_bound} + \eqref{eq:mi_bound}}}
  \;\cdot\;
  \underbrace{4\sqrt{\tau}}_{\text{Eq.~\eqref{eq:sum_bound}}}
  \;=\;
  4\sqrt{2}\,\tau\,
  \bigl(\sqrt{\MI(\bSigma_i)}+\sqrt{\MI(\bSigma_j)}\bigr).
\end{equation}

\paragraph{Extension to general $\bA$.}
Since $\push{\bA}{\mathcal{X}_k}$ is Gaussian with covariance $\bSigma'_k = \covA{\bA}{\bSigma_k}$,
the bound \eqref{eq:identity_bound} applies with $\tau' = \max_k \tr(\bSigma'_k)$ in place of $\tau$.
Using $\tr(\covA{\bA}{\bSigma}) \le \|\bA\|_{\mathrm{op}}^2 \tr(\bSigma) \le \|\bA\|_{\mathrm{F}}^2\, \tau$,
we obtain
\[
  |\Delta_{ij}(\bA)|
  \;\le\;
  \underbrace{4\sqrt{2}\,\tau}_{=:\,C}
  \;\|\bA\|_{\mathrm{F}}^2
  \;\bigl(\sqrt{\MI(\covA{\bA}{\bSigma_i})}+\sqrt{\MI(\covA{\bA}{\bSigma_j})}\bigr),
\]
where $C = 4\sqrt{2}\max\!\bigl(\tr(\bSigma_i),\tr(\bSigma_j)\bigr)$ depends only on the input covariances.
\end{proof}
}

\newpage
\section{Proofs}\label{sec:proof}
In this appendix section, we provide detailed proofs for all theoretical results stated in \autoref{sec:main}. For convenience, we restate the respective theorems, corollaries and remarks.

\providecommand{\AppendixRestateNoLabel}[1]{%
  \begingroup\renewcommand{\label}[1]{}#1\endgroup%
}

\AppendixRestateNoLabel{\thmBoundedGradients*}
\AppendixProofBoundedGradients

\AppendixRestateNoLabel{\thmRotationInvariance*}
\AppendixProofRotationInvariance

\begin{remark}
For a Gaussian $\mathcal{X}_i$ and linear map $\bA$, the mutual information takes the closed form:
\begin{equation}
\mathrm{MI}(\push{\bA}{\mathcal{X}_i})
:=
\frac12 \log\!
\frac{\det(\operatorname{diag}(\covA{\bA}{\bSigma_i}))}{\det(\covA{\bA}{\bSigma_i})}
\end{equation}
where $\operatorname{diag}(\cdot)$ constructs a diagonal matrix from the diagonal entries of the input. This term vanishes if and only if the covariance matrix is diagonal.
\end{remark}
\AppendixProofMIGaussians

\AppendixRestateNoLabel{\thmDiagonalApproxErrorMI*}
\AppendixProofDiagonalApproxErrorMI

\newpage
\section*{NeurIPS Paper Checklist}

\begin{enumerate}

\item {\bf Claims}
    \item[] Question: Do the main claims made in the abstract and introduction accurately reflect the paper's contributions and scope?
    \item[] Answer: \answerYes{} 
    \item[] Justification: The supervised OT distance between GMMs is proposed in \autoref{sec:main} with the \GBW{} ground metric defined in \autoref{ssec:gbw_ground_metric}. Its diagonal approximation, error bound, and associated regularization strategy are covered in \autoref{ssec:diagonal_approximation} and examined empirically in \autoref{fig:error_over_iter_vs_mi_reg}. The reported classification, clustering, interpretability, and runtime results are presented in the corresponding paragraphs of \autoref{sec:experiments}, with per-dataset results in \autoref{app:extended_results}.

\item {\bf Limitations}
    \item[] Question: Does the paper discuss the limitations of the work performed by the authors?
    \item[] Answer: \answerYes{} 
    \item[] Justification: The paper includes a dedicated Limitations section discussing modeling assumptions, empirical scope, and the tradeoff between expressiveness and interpretability. Additional details relevant to these limitations, including GMM fitting, validation, hyperparameter sensitivity, and scaling behavior, are provided in \autoref{app:experimental_setup} and \autoref{app:extended_ablations}.

\item {\bf Theory assumptions and proofs}
    \item[] Question: For each theoretical result, does the paper provide the full set of assumptions and a complete (and correct) proof?
    \item[] Answer: \answerYes{} 
    \item[] Justification: Assumptions are clearly stated and complete proofs of the theorems and supporting remarks are provided in \autoref{sec:proof}: bounded gradients under Tikhonov-regularized projected covariances (\Cref{th:bounded_gradients}), rotation invariance of the \GBW{} and GMM-level OT distances (\Cref{th:rota_inv}), the approximation error bound of the Generalized Diagonal Bures-Wasserstein metric (\Cref{th:diag_mi_bounds}), and the Gaussian mutual-information formula used in the regularization strategy (\Cref{eq:mi_definition}).

    \item {\bf Experimental result reproducibility}
    \item[] Question: Does the paper fully disclose all the information needed to reproduce the main experimental results of the paper to the extent that it affects the main claims and/or conclusions of the paper (regardless of whether the code and data are provided or not)?
    \item[] Answer: \answerYes{} 
    \item[] Justification: The main text and appendix describe the datasets, preprocessing and GMM fitting, train-test protocol, evaluation metrics, hyperparameter selection, baseline methods, software packages, and compute setup needed to reproduce the main experimental results. Details are provided in \autoref{sec:experiments} and \autoref{app:experimental_setup}, including random seed and per-dataset hyperparameters.

\item {\bf Open access to data and code}
    \item[] Question: Does the paper provide open access to the data and code, with sufficient instructions to faithfully reproduce the main experimental results, as described in supplemental material?
    \item[] Answer: \answerYes{} 
    \item[] Justification: All datasets are publicly available and referenced in \autoref{sec:experiments}. The proposed method is implemented in the open-source Python package ggml-ot (\url{https://github.com/DaminK/ggml-ot}). All paper results can be reproduced with the Snakemake pipeline at \url{https://github.com/DaminK/Supervised-OT-between-GMMs}, which uses this package and provides the configurations, the pinned Python environment and the commands to run.

\item {\bf Experimental setting/details}
    \item[] Question: Does the paper specify all the training and test details (e.g., data splits, hyperparameters, how they were chosen, type of optimizer) necessary to understand the results?
    \item[] Answer: \answerYes{} 
    \item[] Justification: The experimental protocol is specified in \autoref{sec:experiments} and detailed in \autoref{app:experimental_setup}, including PCA preprocessing, per-patient GMM fitting and component selection, stratified train-test splits, KNN classification and clustering evaluation, optimizer settings, stopping criterion, random seed, and hyperparameter tuning.

\item {\bf Experiment statistical significance}
    \item[] Question: Does the paper report error bars suitably and correctly defined or other appropriate information about the statistical significance of the experiments?
    \item[] Answer: \answerYes{} 
    \item[] Justification: \autoref{tab:main_results} reports KNN accuracy, ARI and silhouette width as mean$\pm$SD over six datasets with five train-test splits each, with per-dataset results in \autoref{app:extended_results}. Paired comparisons of our two variants with each baseline, using a two-sided Wilcoxon signed-rank test and a linear mixed-effects model with a random intercept per dataset and Holm correction, are reported in \autoref{app:paired_tests} together with their limitations. The gene-set enrichment analysis in \autoref{ssec:gene_enrich} reports p-values computed by g:Profiler.

\item {\bf Experiments compute resources}
    \item[] Question: For each experiment, does the paper provide sufficient information on the computer resources (type of compute workers, memory, time of execution) needed to reproduce the experiments?
    \item[] Answer: \answerYes{} 
    \item[] Justification: The paper reports empirical runtimes of training per epoch and OT distance computations for all methods in \autoref{sec:experiments}. The hardware and execution environment, including CPU type, memory, parallel execution with Snakemake, and absence of GPU acceleration for a fair comparison of benchmarked methods, are described in \autoref{ssec:code}. End-to-end runtimes including preprocessing and GMM fitting are reported in \autoref{app:runtime}.
    
\item {\bf Code of ethics}
    \item[] Question: Does the research conducted in the paper conform, in every respect, with the NeurIPS Code of Ethics \url{https://neurips.cc/public/EthicsGuidelines}?
    \item[] Answer: \answerYes{} 
    \item[] Justification: We have reviewed the NeurIPS Code of Ethics and confirm that our research conforms to it in every respect.

\item {\bf Broader impacts}
    \item[] Question: Does the paper discuss both potential positive societal impacts and negative societal impacts of the work performed?
    \item[] Answer: \answerNA{} 
    \item[] Justification: Our work is foundational research in optimal transport metric learning. We use the classification of disease states in public scRNA-seq cohorts only as a benchmark, and the method is neither intended nor validated for clinical decision-making.
    
\item {\bf Safeguards}
    \item[] Question: Does the paper describe safeguards that have been put in place for responsible release of data or models that have a high risk for misuse (e.g., pre-trained language models, image generators, or scraped datasets)?
    \item[] Answer: \answerNA{} 
    \item[] Justification: No pre-trained models or datasets will be released as part of this paper. Experimental results are based on publicly available datasets and can be reproduced with the methods code without any pretrained models or parameters.

\item {\bf Licenses for existing assets}
    \item[] Question: Are the creators or original owners of assets (e.g., code, data, models), used in the paper, properly credited and are the license and terms of use explicitly mentioned and properly respected?
    \item[] Answer: \answerYes{} 
    \item[] Justification: The used publicly available scRNA-seq datasets are cited in the paper in \autoref{sec:experiments}. They are obtained from CZ CELLxGENE, which distributes them under CC BY 4.0. The main code packages are credited and respective licenses listed in appendix \autoref{ssec:code}.

\item {\bf New assets}
    \item[] Question: Are new assets introduced in the paper well documented and is the documentation provided alongside the assets?
    \item[] Answer: \answerYes{} 
    \item[] Justification: The new assets are the implementation of our method in the Python package ggml-ot (\url{https://github.com/DaminK/ggml-ot}), including its online documentation, and the Snakemake pipeline that reproduces our results with this package (\url{https://github.com/DaminK/Supervised-OT-between-GMMs}), with instructions in its README. Both are released under the MIT license.

\item {\bf Crowdsourcing and research with human subjects}
    \item[] Question: For crowdsourcing experiments and research with human subjects, does the paper include the full text of instructions given to participants and screenshots, if applicable, as well as details about compensation (if any)? 
    \item[] Answer: \answerNA{} 
    \item[] Justification: The paper involves no crowdsourcing and no new data collection from human subjects. We only reanalyze publicly available, de-identified single-cell datasets from prior studies cited in \autoref{sec:experiments}.

\item {\bf Institutional review board (IRB) approvals or equivalent for research with human subjects}
    \item[] Question: Does the paper describe potential risks incurred by study participants, whether such risks were disclosed to the subjects, and whether Institutional Review Board (IRB) approvals (or an equivalent approval/review based on the requirements of your country or institution) were obtained?
    \item[] Answer: \answerNA{} 
    \item[] Justification: No new data were collected from human subjects for this work. The publicly available, de-identified datasets we reanalyze were collected with informed consent and ethics approval in the original studies cited in \autoref{sec:experiments}.

\item {\bf Declaration of LLM usage}
    \item[] Question: Does the paper describe the usage of LLMs if it is an important, original, or non-standard component of the core methods in this research? Note that if the LLM is used only for writing, editing, or formatting purposes and does \emph{not} impact the core methodology, scientific rigor, or originality of the research, declaration is not required.
    \item[] Answer: \answerNA{} 
    \item[] Justification: No usage of LLMs in the proposed method.

\end{enumerate}

\end{document}